\documentclass{article}
\usepackage{arxiv}

\usepackage[T1]{fontenc}
\usepackage[utf8]{inputenc}
\usepackage{microtype}

\usepackage{amsmath,amssymb,amsthm,mathtools,bm}
\numberwithin{equation}{section}

\usepackage{graphicx}
\usepackage{placeins}
\usepackage{booktabs}
\usepackage{enumitem}
\usepackage{algorithm}
\usepackage{algpseudocode}

\usepackage[numbers,sort&compress]{natbib}
\usepackage{xcolor}
\usepackage{hyperref}
\hypersetup{
  colorlinks=true,
  linkcolor=blue!55!black,
  citecolor=green!40!black,
  urlcolor=blue!55!black,
  pdftitle={Rethinking Global Policy Optimization: Theoretical Limitations and Algorithmic Opportunities},
  pdfauthor={Ankur Naskar, Naman Saxena, Swetha Ganesh, Washim Uddin Mondal, Vaneet Aggarwal}
}
\usepackage[capitalize,noabbrev]{cleveref}

\theoremstyle{plain}
\newtheorem{theorem}{Theorem}[section]
\newtheorem{lemma}[theorem]{Lemma}
\newtheorem{proposition}[theorem]{Proposition}
\newtheorem{corollary}[theorem]{Corollary}
\theoremstyle{definition}

\newtheorem{assumption}[theorem]{Assumption}

\theoremstyle{remark}
\newtheorem{remark}[theorem]{Remark}
\crefname{assumption}{Assumption}{Assumptions}

\newcommand{\R}{\mathbb{R}}
\newcommand{\E}{\mathbb{E}}

\newcommand{\Sset}{\mathcal{S}}
\newcommand{\Aset}{\mathcal{A}}
\newcommand{\TV}{\textnormal{TV}}
\newcommand{\KL}{D_{\textnormal{KL}}}
\newcommand{\av}{\textnormal{av}}
\newcommand{\pib}{\bar\pi}
\newcommand{\nub}{\bar\nu}
\newcommand{\Dpot}{\mathcal{D}}

\DeclareMathOperator*{\argmin}{arg\,min}
\DeclareMathOperator{\Var}{Var}
\DeclareMathOperator{\Cov}{Cov}
\DeclareMathOperator{\range}{range}
\DeclarePairedDelimiter{\norm}{\lVert}{\rVert}
\DeclarePairedDelimiter{\abs}{\lvert}{\rvert}
\DeclarePairedDelimiter{\inner}{\langle}{\rangle}

\title{Beyond Uniform Fisher Non-Degeneracy: Exploratory Compatible Regression for Policy Optimization}
\author{%
  Ankur Naskar\thanks{Equal contribution.}\\
  Purdue University, West Lafayette, IN, USA\\
  \texttt{anaskar@purdue.edu}
  \And
  Naman Saxena\footnotemark[1]\\
  Purdue University, West Lafayette, IN, USA\\
  \texttt{saxen147@purdue.edu}
  \AND
  Swetha Ganesh\\
  Indian Institute of Technology Hyderabad, India\\
  \texttt{swethaganesh@ai.iith.ac.in}
  \And
  Washim Uddin Mondal\\
  Indian Institute of Technology Kanpur, India\\
  \texttt{wmondal@iitk.ac.in}
  \AND
  Vaneet Aggarwal\\
  Purdue University, West Lafayette, IN, USA\\
  \texttt{vaneet@purdue.edu}
}
\date{\today}

\begin{document}
\maketitle

\begin{abstract}
Global convergence analyses of policy gradient methods often rely on uniform Fisher non-degeneracy and strong function approximation assumptions. We show that a widely used combination of these assumptions, when imposed at every parameter, restricts the objective landscape and forces the objective to be constant when approximation error is zero. We relax these requirements by controlling average underestimation rather than mean-squared approximation error, and requiring the update estimation problem to remain well-conditioned under a separate action-sampling distribution. Based on these conditions, we modify natural policy gradient by sampling actions from a separate behavior policy when estimating updates, while retaining the current policy's state distribution and advantage function. The resulting direction can remain nonzero at suboptimal stationary points where conventional natural policy gradient stalls. For fixed problem parameters, the method reaches $\epsilon$ accuracy up to an additive approximation error using $O(\epsilon^{-2}\log^2(1/\epsilon))$ expected transitions for discounted reward with restarts and $O(\epsilon^{-2}\log^4(1/\epsilon))$ transitions for average reward on one continuing trajectory. We verify the conditions for several policy classes, including continuous-space and neural policies, and demonstrate the benefits of the modified updates in numerical experiments.
\end{abstract}

\section{Introduction}
\label{sec:introduction}

Policy gradient (PG) methods are a fundamental class of reinforcement learning (RL) algorithms for sequential decision-making. By directly optimizing parameterized policies, they can be applied to problems with large or continuous state and action spaces \citep{puterman1994markov,sutton2018reinforcement,agarwal2022rltheory}. Under general policy parameterization, however, both the expected discounted return and the long-run average reward are typically nonconcave functions of the policy parameters. Consequently, convergence to a stationary point does not necessarily ensure that the resulting policy is near-optimal. Establishing global convergence guarantees for policy optimization algorithms under general policy parameterization has therefore emerged as an important direction of research in reinforcement learning.

A substantial body of literature addresses this challenge through two assumptions: uniform Fisher non-degeneracy (FND) and bounded transferred compatible function approximation error. The former requires the smallest eigenvalue of the Fisher information matrix to be bounded away from zero at every parameter. The latter requires an approximation of the current policy's advantage, obtained by regression on its score functions under its own state-action distribution, to remain accurate under the distribution induced by an optimal policy. Together with a bound on the score, these assumptions relate policy suboptimality to the norm of the objective gradient, up to an additive approximation error. This relationship supports global convergence analyses of policy gradient, natural policy gradient (NPG), and their variance-reduced variants for discounted reward RL problems \citep{liu2020improved,ding2022global,yuan2022general,fatkhullin2023stochastic,mondal2024improved,feng2024global}. Similar assumptions also appear in average-reward regret and actor-critic analyses \citep{bai2024regret,bai2024learning,ganesh2025order,ganesh2025sharper}.

Despite their widespread use, the joint implications of these assumptions for the underlying optimization problem have received comparatively little attention. We show that imposing both assumptions uniformly over the entire Euclidean parameter space severely restricts the objective landscape. When the transferred approximation error is zero, the objective must be constant; when it is nonzero, every policy in the class, including the initial policy, is already within the resulting approximation bound of the optimum. A convergence guarantee that reaches this bound therefore cannot, by itself, certify an improvement over initialization. These observations raise the following question.

\noindent\emph{Can we establish meaningful global convergence guarantees without imposing assumptions that already make the initial policy near-optimal?}

To address this question, we start with the performance difference lemma, which expresses the gap to a reference policy as a multiple of the current policy's advantage averaged under the reference policy's state-action distribution. To bound this gap in terms of the fitted direction, it suffices to control how far the mean fitted advantage falls below the true mean. We call this condition \emph{one-sided compatibility}. Note that the assumption of one-sided compatibility is strictly weaker than the commonly used mean-squared-based approximation error bound because the latter implies the former for the same fit; the converse, however, can fail, as overestimation at some state-action pairs can offset estimates at other pairs. We can evaluate the mean error of a given fit under the reference policy regardless of how we sample the actions used to construct it. This sampling choice matters because NPG uses the fitted coefficient as its update direction. Conventional NPG samples the regression actions from the current policy. The resulting minimum-norm coefficient is a preconditioned policy gradient, so the update vanishes at every stationary point of the objective, including suboptimal ones.

We change this update by drawing the regression actions from a separate \emph{exploratory behavior policy} $\beta_\theta$. We retain the state distribution of the current policy $\pi_\theta$ and regress its advantage on its score under the new action distribution. The minimum-norm coefficient of this regression is our \emph{exploratory update direction} $w_\theta^\beta$. One-sided compatibility ensures that $w_\theta^\beta$ is nonzero whenever the reference policy outperforms $\pi_\theta$ by more than the approximation floor, even if the policy gradient vanishes. Under suitable conditions, a sufficiently small step along this direction progressively decreases the suboptimality gap of the current policy, $\pi_{\theta}$. To estimate the direction from trajectories, we require the exploratory regression matrix to be well-conditioned on its range. This gives a convergence guarantee without uniform FND: we bound the expected performance gap of a uniformly sampled iterate without requiring the parameters to settle at a maximizer. We show that all of our assumptions, including one-sided compatibility and conditioning, simultaneously hold across various setups, including those with tabular softmax policies, two-layer neural policies, and continuous states and actions. In one example, the approximation floor is zero even when the initial policy is a strictly suboptimal stationary point. This shows that simultaneous imposition of our assumptions does not restrict the objective landscape the way previous assumptions do.


We establish convergence guarantees for our \emph{exploratory natural policy gradient} method under both discounted and average reward settings, using a Kullback-Leibler potential argument based on the NPG regret lemma of \citet{agarwal2021theory}. For a reference policy with finite initial divergence and fixed problem parameters, the algorithm reaches $\epsilon$ accuracy above the approximation error using $O(\epsilon^{-2}\log^2(1/\epsilon))$ expected transitions for discounted reward with restarts and $O(\epsilon^{-2}\log^4(1/\epsilon))$ transitions for average reward on one continuing trajectory. Under additional regularity and support conditions, a smoothed potential also permits comparison with deterministic or stochastic optimal policies on continuous action spaces, even when their initial KL potential is infinite, with only additional logarithmic factors. The $\epsilon^{-2}$ dependence, up to logarithmic factors, matches the order of earlier guarantees under uniform FND \citep{mondal2024improved,ganesh2025sharper}; our contribution is to establish such guarantees under different, explicitly verified conditions. Examples and numerical experiments then show how the modified update can make progress in problems where conventional NPG becomes trapped.

Our key contributions are summarized as follows:
\begin{itemize}
    \item \textbf{Limitations of existing global convergence assumptions:}
    We show that uniform FND and transferred compatibility can make the optimization problem trivial: with zero approximation error, the objective is constant, and with nonzero error, even the initial policy is already within the resulting bound of the optimum. This explains why reaching that bound need not certify any improvement over initialization (\cref{thm:weak_gradient_domination_limitation,cor:rl_assumption_limitation}).

    \item \textbf{An alternative foundation for global convergence:}
    We relax the approximation requirement and analyze update estimation under a separate action-sampling distribution, enabling global convergence without uniform FND (\cref{sec:proposed_method}).

    \item \textbf{A modified natural policy gradient algorithm:}
    We estimate NPG updates using actions from a separate behavior policy. The resulting direction can remain nonzero at suboptimal stationary points where conventional NPG stalls (\cref{alg:exploratory_npg,prop:nonvanishing_exploratory}).

    \item \textbf{Convergence guarantees from sampled trajectories:}
    We prove $\widetilde O(\epsilon^{-2})$ transition bounds for both reward settings, up to approximation error and for fixed problem parameters; the discounted bound is in expectation. Under additional conditions, smoothing covers deterministic and stochastic optima on continuous action spaces with only extra logarithmic factors (\cref{thm:main_algorithm,cor:smoothed_comparator}).

    \item \textbf{Verified examples and numerical evidence:}
    We establish the proposed conditions in concrete examples, including continuous-space and neural policies, demonstrating that they cover nontrivial optimization problems. Two two-state problems, including one with action-dependent transitions, illustrate how the modified updates approach optimal performance where conventional NPG becomes trapped (\cref{sec:examples,sec:experiments}).
\end{itemize}

\begin{table}[t]
    \centering
    \caption{Assumptions employed in global convergence
    analyses of policy optimization algorithms in
    discounted-reward MDPs.}
    \label{tab:discounted_assumptions}
    \small
    \setlength{\tabcolsep}{4pt}
    \begin{tabular}{lccc}
        \toprule
        \textbf{Reference} &
        \textbf{Year} &
        \textbf{FND} &
        \textbf{TCFA} \\
        \midrule
        \citet{liu2020improved} & \citeyear{liu2020improved}
        & $\checkmark$ & $\checkmark$ \\
        \citet{agarwal2021theory} & \citeyear{agarwal2021theory}
        & $\times$ & $\checkmark$ \\
        \citet{ding2022global} & \citeyear{ding2022global}
        & $\checkmark$ & $\checkmark$ \\
        \citet{yuan2022general} & \citeyear{yuan2022general}
        & $\checkmark^{\dagger}$ & $\checkmark^{\dagger}$ \\
        \citet{masiha} & \citeyear{masiha}
        & $\checkmark^{\dagger}$ & $\checkmark^{\dagger}$ \\
        \citet{fatkhullin2023stochastic} & \citeyear{fatkhullin2023stochastic}
        & $\checkmark$ & $\checkmark$ \\
        \citet{mondal2024improved} & \citeyear{mondal2024improved}
        & $\checkmark$ & $\checkmark$ \\
        \citet{feng2024global} & \citeyear{feng2024global}
        & $\checkmark$ & $\checkmark$ \\
        \midrule
        \textbf{This work} & ---
        & $\times$ & $\times^{*}$ \\
        \bottomrule
    \end{tabular}

    \vspace{2pt}
    \parbox{\columnwidth}{\footnotesize
    FND: uniform Fisher non-degeneracy. TCFA: bounded transferred compatible function approximation error.
    $^{*}$Replaced by the proposed exploratory
    and one-sided compatibility conditions.
    $^{\dagger}$via weak gradient domination.}
\end{table}

\begin{table}[ht]
    \centering
    \caption{Assumptions employed in global convergence
    and regret analyses of policy optimization
    algorithms in average-reward MDPs.}
    \label{tab:average_assumptions}
    \small
    \setlength{\tabcolsep}{4pt}
    \begin{tabular}{lccc}
        \toprule
        \textbf{Reference} &
        \textbf{Year} &
        \textbf{FND} &
        \textbf{TCFA} \\
        \midrule
        \citet{bai2024regret} & \citeyear{bai2024regret}
        & $\checkmark$ & $\checkmark$ \\
        \citet{bai2024learning} & \citeyear{bai2024learning}
        & $\checkmark$ & $\checkmark$  \\
         \citet{pmlr-v235-wang24by} & \citeyear{pmlr-v235-wang24by} & $\checkmark$ & $\checkmark$  \\
        \citet{ganesh2025order} & \citeyear{ganesh2025order}
        & $\checkmark$ & $\checkmark$ \\
        \citet{ganesh2025sharper} & \citeyear{ganesh2025sharper}
        & $\checkmark$ & $\checkmark$ \\
        \citet{xu2025global} & \citeyear{xu2025global}
        & $\checkmark$ & $\checkmark$ \\
        \midrule
        \textbf{This work} & ---
        & $\times$ & $\times^{*}$ \\
        \bottomrule
    \end{tabular}

    \vspace{2pt}
    \parbox{\columnwidth}{\footnotesize
    FND: uniform Fisher non-degeneracy. TCFA: bounded transferred compatible function approximation error.
    $^{*}$Replaced by the proposed exploratory
    and one-sided compatibility conditions. A check indicates the type of assumption. The quantifier, objective, fitting distribution, and comparator vary across results.}
\end{table}

\section{Related Work}
\label{sec:related}

\paragraph{Fisher non-degeneracy and transferred compatibility:}~\citet{agarwal2021theory} established global convergence of NPG under function approximation by bounding a transferred compatible approximation error together with a relative condition number, without assuming Fisher non-degeneracy.~\citet{liu2020improved} combined Fisher non-degeneracy with a bounded transferred compatible error to analyze policy gradient, NPG and their variance-reduced versions. The same pair of assumptions was later used for momentum-based policy gradient \citep{ding2022global}, vanilla policy gradient \citep{yuan2022general}, normalized and Hessian-aided policy gradient \citep{fatkhullin2023stochastic}, and sample-efficient NPG \citep{mondal2024improved,feng2024global}. Related conditions appear in the analysis of off-policy actor-critic methods \citep{xu2021doubly}. \cref{tab:discounted_assumptions} summarizes the assumptions of these works.

\paragraph{Average reward and constraints:}~\citet{bai2024regret} obtained regret bounds for policy gradient in average-reward MDPs, and \citet{bai2024learning} extended the analysis to constrained MDPs with a primal-dual method. \citet{ganesh2025order} improved the regret through accelerated updates, while \citet{ganesh2025sharper} and \citet{xu2025global} analyzed actor-critic methods, the latter for constrained problems. \citet{pmlr-v235-wang24by} used compatible function approximation for single-loop actor-critic and natural actor-critic methods. As \cref{tab:average_assumptions} shows, the analyses in \citet{bai2024regret,bai2024learning,ganesh2025order,ganesh2025sharper,xu2025global,pmlr-v235-wang24by} impose Fisher non-degeneracy and transferred compatibility at every parameter.

\paragraph{Signed comparator errors and estimated directions:} The NPG regret lemma of~\citet[Lemma~34]{agarwal2021theory} bounds the suboptimality of a discounted NPG run with arbitrary update vectors through a Kullback-Leibler potential and the signed error of each update under a comparator policy. \cref{thm:outer_iteration} applies this argument to the exploratory coefficient under both reward criteria, keeping the conditional bias of each estimate signed and using its conditional second moment. For discounted MDPs,~\citet[Lemma~3]{mondal2024improved} show that the estimated NPG direction enters the convergence bound through two terms, one for the norm of its conditional bias and one for its second moment. \citet[Lemma~4.6]{xu2025global} obtain an analogous bound for constrained average-reward MDPs.~\citet[Lemma~7]{naskar2026hierarchical} bound the bias and the mean-square error of a stochastic linear recursion with a positive-definite population matrix and a bounded sampled right-hand side.~\cref{lem:linear_recursion} proves a bound of this type that also allows regression samples whose scores fall outside the range of the population matrix.

\paragraph{Exploratory fits:}~\citet{feng2021eniac} fit a bonus-adjusted advantage to the score features under a policy cover in ENIAC-NPG, so that both the states and the actions of the regression come from a mixture of earlier policies. We fit the unmodified advantage of the current policy, keep the state distribution of the current policy and change only the action distribution. We bound the signed error of this fit under a comparator and estimate the fit with discounted restarts or on one continuing trajectory.

\paragraph{Neural policies:}~\citet{wang2020neural} proved global convergence of neural policy gradient methods with overparameterized two-layer networks, and \citet{fu2021single} analyzed single-timescale actor-critic methods with linear and neural function approximation. \citet{muller2023geometry} studied the convergence of NPG methods for regular policy parameterizations through the geometry of state-action frequencies. \cref{thm:neural_actor} instead verifies our two conditions for the exploratory fit of a two-layer tanh policy at every parameter of a ball around its initialization, and chooses the width so that \cref{alg:exploratory_npg} never leaves the ball.

\section{Limitations of Uniform Assumptions}
\label{sec:limitations}

This section states the assumptions of earlier analyses and shows that, imposed at every parameter, they leave almost no room between the initial policy and the optimum.

\subsection{Problem Formulation and Existing Assumptions}
\label{subsec:existing_assumptions}

We consider a Markov decision process (MDP) $\mathcal{M}:=(\Sset,\Aset,P,r),$ where $\Sset$ and $\Aset$ denote (possibly continuous) measurable state and action spaces, respectively, and $P$ denotes the transition kernel. The reward $R_t$ observed at time $t$ satisfies $\abs{R_t}\le R_{\max}$ almost surely and has conditional mean $r(s,a)=\mathbb{E}[R_t\mid s_t=s,\,a_t=a]\in[0,R_{\max}]$.

At each state $s\in\Sset$, a policy $\pi$ specifies a probability distribution $\pi(\cdot\mid s)$ on $\Aset$.
We fix a $\sigma$-finite reference measure $\varpi$ on $\Aset$, such as counting measure when $\Aset$ is finite or Lebesgue measure when $\Aset$ is an interval.
For a family of parameterized policies $\{\pi_\theta\}_{\theta\in\R^d}$, we write $\pi_\theta(a\mid s)$ for the density of $\pi_\theta(\cdot\mid s)$ with respect to $\varpi$.
We fix a version of this density that is jointly measurable in $(s,a,\theta)$, strictly positive, and continuously differentiable in $\theta$.
Other policies, including the comparators below, need not admit densities with respect to $\varpi$.

We study the discounted and the average-reward objectives:
\begin{equation}\label{eq:discounted_objective}
    J_{\gamma}(\pi)
    :=
    \E_{\rho,\pi}\Big[\sum_{t=0}^{\infty}\gamma^t r(s_t,a_t)\Big],
    \qquad
    J_{\av}(\pi)
    :=
    \lim_{T\rightarrow\infty}\frac{1}{T}\,
    \E_{\rho,\pi}\Big[\sum_{t=0}^{T-1}r(s_t,a_t)\Big],
\end{equation}
where $\gamma\in(0,1)$ is the discount factor and $\rho$ is the initial state distribution.
For the average-reward objective, we assume that the state chain induced by any parameterized policy $\pi_\theta$ or any comparator policy used below has a unique stationary distribution.
For each such policy $\pi$, we also assume that its gain $J_{\av}(\pi)$ is independent of $\rho$ and that its differential value function, defined below, exists and is bounded.

For notational convenience, we write $J$ to denote either objective whenever a statement applies to both settings.
We define $J(\theta):=J(\pi_\theta)$ and $J^*:=\sup_\pi J(\pi)$, where the supremum is over all policies.
If an optimal policy exists, we denote one by $\pi^*$. 

For a given policy $\pi$ and bounded measurable function $V$, we let
\[
    (P_aV)(s)=\int_{\Sset} V(s')\,P(ds'\mid s,a)
\]
denote the expected value of $V$ at the next state after taking action $a$ in state $s$. When the action is drawn from $\pi(\cdot\mid s)$, the expected next-state value and the expected one-step reward are
\[
    (P_\pi V)(s):=\int_{\Aset}(P_aV)(s)\,\pi(da\mid s)
    \quad \text{and} \quad
    r_\pi(s):=\int_{\Aset}r(s,a)\,\pi(da\mid s),
\]
respectively. 

For the discounted-reward setting, we define the normalized discounted state occupancy measure
\[
    d^\pi=d^\pi_\gamma
    :=(1-\gamma)\sum_{t=0}^{\infty}\gamma^t\,\rho P_\pi^t,
\]
where $(\rho P_\pi^t)$ is the distribution of the state at time $t$. The state value $V^\pi(s)$ is the expected discounted return starting from $s$.
For the action value $Q^\pi(s,a)$, the first action is fixed at $a$ and the policy $\pi$ is followed thereafter.
These values satisfy
\[
        V^\pi(s)   = r_\pi(s)+\gamma(P_\pi V^\pi)(s),
        \qquad
        Q^\pi(s,a) = r(s,a)+\gamma(P_aV^\pi)(s).
\]
The first equation uniquely determines $V^\pi$ among bounded functions.

For the average-reward setting, we use the stationary state distribution $d^\pi=d^\pi_{\av}$.
The differential state and action values are defined using the one-step reward relative to the average reward $J_{\av}(\pi)$. These functions satisfy
\[
        V^\pi(s) = r_\pi(s)-J_{\av}(\pi)+(P_\pi V^\pi)(s),
        \qquad
        Q^\pi(s,a) = r(s,a)-J_{\av}(\pi)+(P_aV^\pi)(s).
\]
Adding the same constant to $V^\pi$ and $Q^\pi$ preserves the average-reward Bellman equations. We fix the additive constant by requiring $V^\pi$ to have zero stationary mean, $\int_{\Sset} V^\pi(s)\,d^\pi_{\av}(ds)=0$. Under \cref{ass:mixing}, the bounded solution with this normalization is unique.

In both settings, the state value $V^\pi(s)$ is the expected action value when the action is drawn from $\pi(\cdot\mid s)$,
\[
    V^\pi(s) = \int_{\Aset} Q^\pi(s,a')\,\pi(da'\mid s).
\]
Subtracting this mean from $Q^\pi(s,a)$ gives the advantage of taking action $a$ in state $s$,
\begin{equation}\label{eq:advantage_centering}
        A^\pi(s,a)
        := Q^\pi(s,a)-V^\pi(s).
\end{equation}
We further define the state-action distribution
$\nu^\pi(ds,da):=d^\pi(ds)\,\pi(da\mid s)$, and let $\nu^*:=\nu^{\pi*}.$ Lastly, given a parameterized policy $\pi_\theta$, we define its score function as
\begin{equation}\label{eq:score}
    \psi_\theta(s,a):=\nabla_\theta\log\pi_\theta(a\mid s).
\end{equation}

A standard policy regularity condition is the following assumption.
\begin{assumption}[\textbf{Bounded Score}]\label{ass:bounded_score}
    There exists $G>0$ such that $\norm{\psi_\theta(s,a)}\le G$ for all $\theta\in\R^d$, $s\in\Sset$ and $a\in\Aset$.
\end{assumption}

Given these quantities in either setting, the policy gradient theorem \citep[Theorem~1]{sutton1999policy} gives
\begin{equation}\label{eq:policy_gradient_identity}
    \nabla J(\theta)
    =
    \kappa\,\E_{(s,a)\sim\nu^{\pi_\theta}}
    \big[A^{\pi_\theta}(s,a)\,\psi_\theta(s,a)\big],
\end{equation}
where the normalization factor $\kappa$ is defined as
\begin{equation}\label{eq:reward_normalization}
    \kappa :=
    \begin{cases}
        (1-\gamma)^{-1}, & \text{for discounted reward},\\
        1,               & \text{for average reward}.
    \end{cases}
\end{equation}

The performance difference lemma \citep[Lemma~6.1]{kakade2002approximately}, \citep[Corollary~1]{ma2021average} states that for every policy $\pi'$,
\begin{equation}\label{eq:performance_difference}
    J(\pi')-J(\theta)
    = \kappa\,\E_{(s,a)\sim\nu^{\pi'}}\big[A^{\pi_\theta}(s,a)\big].
\end{equation}

We now present two widely-adopted assumptions in the existing global-convergence analyses of policy optimization methods \citep{liu2020improved,ding2022global,fatkhullin2023stochastic,mondal2024improved,bai2024regret,ganesh2025order}.

\begin{assumption}[\textbf{Uniform Fisher Non-Degeneracy}]\label{ass:fisher_nondegeneracy}
    There exists $\mu_F>0$ such that $F(\theta)\succeq\mu_F I_d$ for all $\theta\in\R^d$, where
    \begin{equation}\label{eq:fisher_matrix}
        F(\theta) := \E_{(s,a)\sim\nu^{\pi_\theta}}\big[\psi_\theta(s,a)\psi_\theta(s,a)^\top\big]
    \end{equation}
    is called the Fisher information matrix of $\pi_\theta$.
\end{assumption}

Another commonly employed assumption concerns the approximation of the advantage function using the policy score function.  The compatible function approximation fits the advantage by a linear function of the score under the state-action distribution of the current policy. Its loss and its minimizer are
\begin{equation}\label{eq:on_policy_compatible_loss}
    \mathcal{L}_{\theta}^{\pi}(w)
    := \E_{(s,a)\sim\nu^{\pi_\theta}}\Big[\big(A^{\pi_\theta}(s,a)-w^\top\psi_\theta(s,a)\big)^2\Big],
    \qquad w_\theta^\pi:=\argmin_{w\in\R^d}\mathcal{L}_{\theta}^{\pi}(w),
\end{equation}
where the minimum-norm minimizer is selected when $w_\theta^\pi$ is not unique. At $w_\theta^\pi$, the gradient of the loss with respect to $w$ vanishes. The resulting normal equations give
\begin{equation*}
    F(\theta)w_\theta^\pi
    = \E_{(s,a)\sim\nu^{\pi_\theta}}\big[A^{\pi_\theta}(s,a)\,\psi_\theta(s,a)\big]
    = \frac{1}{\kappa}\nabla J(\theta),
\end{equation*}
where the last equality follows from \eqref{eq:policy_gradient_identity}. Thus $\nabla J(\theta)$ lies in the range of $F(\theta)$, and the minimum-norm solution is
\begin{equation}\label{eq:compatible_direction_gradient}
    w_\theta^\pi=\frac{1}{\kappa}F(\theta)^\dagger\nabla J(\theta),
\end{equation}
where $\dagger$ denotes the Moore--Penrose pseudoinverse. 

Although coefficient $w_\theta^\pi$ is fitted under the current policy's state-action distribution $\nu^{\pi_\theta}$. Existing works require the mean squared resulting approximation to remain accurate $\nu^*$, i.e., the state-action distribution of an optimal policy $\pi^*$.

\begin{assumption}[\textbf{Bounded Transferred Compatible Function Approximation Error}]\label{ass:transferred_compatibility}
There exists $\epsilon_{\textnormal{bias}}\ge0$ such that
\begin{equation}\label{eq:transferred_compatibility}
    \E_{(s,a)\sim\nu^*}\Big[\big(A^{\pi_\theta}(s,a)-(w_\theta^\pi)^\top\psi_\theta(s,a)\big)^2\Big]\le\epsilon_{\textnormal{bias}}
    \qquad\text{for all }\theta\in\R^d.
\end{equation}
\end{assumption}

\subsection{Consequences of Uniform Weak Gradient Domination}
\label{subsec:fundamental_limitations}

A key consequence of jointly imposing \cref{ass:bounded_score,ass:fisher_nondegeneracy,ass:transferred_compatibility} is that the optimality gap $J^*-J(\theta)$ corresponding to any policy $\pi_\theta$ can be bounded the gradient norm $\norm{\nabla J(\theta)}$, modulo an approximation term proportional to $\sqrt{\epsilon_{\textnormal{bias}}}$.
\begin{lemma}[\textbf{Weak Gradient Domination}]\label{lem:weak_gradient_domination}
    Under \cref{ass:bounded_score,ass:fisher_nondegeneracy,ass:transferred_compatibility}, for all $\theta\in\R^d$, 
    \begin{equation}\label{eq:weak_gradient_domination}
        J^*-J(\theta)
        \leq \kappa\sqrt{\epsilon_{\textnormal{bias}}}+\frac{G}{\mu_F}\norm{\nabla J(\theta)}.
    \end{equation}
\end{lemma}
For discounted reward, the bound appears in~\citet[Lemma~4.7]{ding2022global}. The proof combines the policy gradient identity~\eqref{eq:policy_gradient_identity}with the performance difference lemma~\eqref{eq:performance_difference}. The same arguments follow for average reward~\citet{bai2024regret, ganesh2025order}.

\cref{lem:weak_gradient_domination}  provides a mechanism for converting guarantees on first-order stationarity into guarantees on global
optimality. Consequently, existing works
\citep{liu2020improved,mondal2024improved,
bai2024regret,ganesh2025order}
have leveraged~\eqref{eq:weak_gradient_domination}
to establish global convergence guarantees for a variety of policy optimization algorithms.

The next theorem identifies the restrictions imposed by an inequality of the form \eqref{eq:weak_gradient_domination}, when it holds on all of $\R^d$. 
\begin{theorem}[\textbf{Limitation of Uniform Weak Gradient Domination}]\label{thm:weak_gradient_domination_limitation}
    Let $f:\R^d\rightarrow\R$ be differentiable and bounded below, and let $f^*\in\R$, $\epsilon_0\ge0$ and $C>0$ satisfy
    \begin{equation}\label{eq:general_weak_gradient_domination}
        f^*-f(x)\le\epsilon_0+C\norm{\nabla f(x)}
        \qquad\text{for all }x\in\R^d.
    \end{equation}
    Then
    \begin{equation}\label{eq:uniform_suboptimality_bound}
        f^*-f(x)\le\epsilon_0
        \qquad\text{for all }x\in\R^d.
    \end{equation}
    If, in addition, $f^*\ge\sup_{x\in\R^d}f(x)$, then
    \begin{equation}\label{eq:objective_range_bound}
        \sup_{x\in\R^d}f(x)-\inf_{x\in\R^d}f(x)\le\epsilon_0.
    \end{equation}
\end{theorem}

\begin{proof}[\textbf{Proof of~\cref{thm:weak_gradient_domination_limitation}}]
    Let $m=\inf_{x\in\R^d}f(x)$. For every $\varepsilon>0$, the variational principle of \citet[Corollary~2.3]{ekeland1974variational} gives a point $x_\varepsilon\in\R^d$ such that
    \begin{equation}\label{eq:ekeland_point}
        f(x_\varepsilon)\le m+\varepsilon^2,
        \qquad
        \norm{\nabla f(x_\varepsilon)}\le\varepsilon.
    \end{equation}
    Applying \eqref{eq:general_weak_gradient_domination} at $x_\varepsilon$ and using \eqref{eq:ekeland_point}, we obtain
    \begin{equation*}
        f^*-m
        = \big(f^*-f(x_\varepsilon)\big)+\big(f(x_\varepsilon)-m\big)
        \le \epsilon_0+C\varepsilon+\varepsilon^2.
    \end{equation*}
    Letting $\varepsilon\downarrow0$ gives $f^*-m\le\epsilon_0$. Since $f(x)\ge m$ for every $x\in\R^d$, this proves \eqref{eq:uniform_suboptimality_bound}. If, in addition, $f^*\ge\sup_{x\in\R^d}f(x)$, then $\sup_{x\in\R^d}f(x)-m\le f^*-m\le\epsilon_0$, which proves \eqref{eq:objective_range_bound}.
\end{proof}

Applying \cref{thm:weak_gradient_domination_limitation} to \cref{lem:weak_gradient_domination} gives the following consequence for reinforcement learning.

\begin{corollary}[\textbf{Limitation of Fisher Non-Degeneracy and Transferred Compatibility}]\label{cor:rl_assumption_limitation}
    Let $J$ denote either the discounted or the average-reward objective. Suppose that $J$ is differentiable on $\R^d$ and that \cref{ass:bounded_score,ass:fisher_nondegeneracy,ass:transferred_compatibility} hold. Then, we have
    \begin{align}
        J^*-J(\theta) & \leq\kappa\sqrt{\epsilon_{\textnormal{bias}}}
        \qquad\text{for all }\theta\in\R^d,
        \label{eq:uniform_rl_suboptimality}
        \\
        \sup_{\theta\in\R^d}J(\theta)-\inf_{\theta\in\R^d}J(\theta) & \leq \kappa\sqrt{\epsilon_{\textnormal{bias}}},
        \label{eq:rl_objective_range}
    \end{align}
\end{corollary}
The proof of above corollary is deferred to Appendix~\ref{app:rl_assumption_limitation}. 

When $\epsilon_{\textnormal{bias}}=0$,~\cref{cor:rl_assumption_limitation} gives $J(\theta)=J^*$ for every $\theta\in\R^d$, implying that every policy in the parameterized class is optimal. Whereas for $\epsilon_{\textnormal{bias}}>0$,  the objective values of any two policies in the class differ by at most $\kappa\sqrt{\epsilon_{\textnormal{bias}}}$.

Convergence guarantees under these assumptions typically take the form
\begin{equation}\label{eq:typical_convergence_guarantee}
    J^*-\E[J(\theta_T)]\le\kappa\sqrt{\epsilon_{\textnormal{bias}}}+\epsilon_T,
\end{equation}
where $\epsilon_T\ge0$ decreases with the number of iterations $T$. By \eqref{eq:uniform_rl_suboptimality}, the floor $\kappa\sqrt{\epsilon_{\textnormal{bias}}}$ is at least $J^*-J(\theta_0)$ for every initialization $\theta_0$. A bound of the form~\eqref{eq:typical_convergence_guarantee} therefore remains valid, but it certifies no improvement over the initial policy.

\subsection{Implications for Policy Optimization}
\label{subsec:limitations_algorithmic_implications}

The preceding results identify a fundamental limitation
in the assumptions underlying existing global convergence analyses. To develop an alternative framework, it is important to understand how this limitation arises from the construction of the policy update direction.

Under \cref{ass:fisher_nondegeneracy}, $F(\theta)$ is invertible for every $\theta\in\R^d$, so \eqref{eq:compatible_direction_gradient} becomes
\[
    w_\theta^\pi = \frac{1}{\kappa}F(\theta)^{-1}\nabla J(\theta).
\]
It follows that
Consequently, whenever the Fisher information matrix
is invertible,
\begin{equation}\label{eq:stationarity_equivalence}
    \nabla J(\theta)=0
    \quad\Longleftrightarrow\quad
    w_\theta^\pi=0.
\end{equation}
Thus, the conventional natural policy gradient direction is fundamentally tied to the first-order stationarity of the objective function. To bound the optimality gap in terms of this direction, set $w=w_\theta^\pi$. Applying \eqref{eq:performance_difference} with $\pi'=\pi^*$ and adding and subtracting $w^\top\psi_\theta(s,a)$ inside the expectation gives
\begin{align}\label{eq:directional_gap}
    J^*-J(\theta) & = \kappa\,\E_{(s,a)\sim\nu^*}\big[A^{\pi_\theta}(s,a)\big]
    \nonumber\\
    & = \kappa\,\E_{(s,a)\sim\nu^*}[A^{\pi_\theta}(s,a)-w^\top\psi_\theta(s,a)] + \kappa\,\E_{(s,a)\sim\nu^*}[w^\top\psi_\theta(s,a)]
    \nonumber\\
    & \leq
    \kappa\sqrt{\epsilon_{\mathrm{bias}}}
    +\kappa G\|w_\theta^\pi\|,
\end{align}
where the last inequality follows form~\cref{ass:bounded_score} and~\cref{ass:transferred_compatibility}. \cref{ass:fisher_nondegeneracy} then converts this inequality into a weak gradient domination condition involving $\|\nabla J(\theta)\|$, leading to the limitations established in~\cref{cor:rl_assumption_limitation}.

This observation suggests a reconsideration of how the compatible update direction is constructed. In particular, rather than relating global optimality
to the ordinary policy gradient $\nabla J(\theta)$, we seek
an alternative update direction that provides a useful
measure of policy suboptimality without requiring uniform Fisher non-degeneracy. Such a direction should not necessarily vanish at suboptimal stationary points
of the objective function.

In the following section, we develop an alternative
compatible function approximation framework by
decoupling the distribution used to estimate the
compatible update direction from the policy being
optimized. We show how this modification motivates
new sufficient conditions for global convergence and
leads to an alternative policy optimization algorithm.


\section{Our Proposed Method}
\label{sec:proposed_method}

In this section, we show that drawing the regression actions from an exploratory policy leads to an update direction that remains nonzero even at a suboptimal stationary point.

\subsection{Exploratory Compatible Regression}
\label{subsec:exploratory_compatibility}

For each parameter $\theta$, let $\beta_\theta(\cdot\mid s)$ be an exploratory policy, a probability density on $\Aset$ with respect to $\varpi$ for every state $s$. The exploratory regression distribution is
\begin{equation}\label{eq:exploratory_distribution}
    \sigma_\theta(ds,da) := d^{\pi_\theta}(ds)\,\beta_\theta(da\mid s).
\end{equation}
Its state marginal is the state distribution of the current policy. Only the action at the regression state comes from $\beta_\theta$, so $\sigma_\theta$ is in general neither the discounted occupancy nor the stationary distribution of $\beta_\theta$. The exploratory compatible loss and the associated regression quantities are
\begin{align}
    \mathcal{L}_\theta^\beta(w)
    & :=
    \E_{(s,a)\sim\sigma_\theta}\Big[\big(A^{\pi_\theta}(s,a)-w^\top\psi_\theta(s,a)\big)^2\Big],
    \label{eq:exploratory_regression_objective}\\
    \Sigma_\beta(\theta)
    & :=
    \E_{\sigma_\theta}\big[\psi_\theta\psi_\theta^\top\big],
    \qquad
    b_\beta(\theta)
    :=
    \E_{\sigma_\theta}\big[A^{\pi_\theta}\psi_\theta\big]. \label{eq:exploratory_covariance}
\end{align}
The advantage and the score belong to the current policy $\pi_\theta$, so the objective being optimized is unchanged. The argument that placed $\nabla J(\theta)$ in the range of $F(\theta)$, with $\sigma_\theta$ in place of $\nu^{\pi_\theta}$, places $b_\beta(\theta)$ in the range of $\Sigma_\beta(\theta)$. The minimum-norm minimizer of \eqref{eq:exploratory_regression_objective} is therefore
\begin{equation}\label{eq:exploratory_closed_form}
    w_\theta^\beta=\Sigma_\beta(\theta)^\dagger b_\beta(\theta).
\end{equation}
For $\beta_\theta=\pi_\theta$ we have $\sigma_\theta=\nu^{\pi_\theta}$, $\Sigma_\beta(\theta)=F(\theta)$ and $b_\beta(\theta)=\nabla J(\theta)/\kappa$, so $w^\beta_\theta=w^\pi_\theta$. For other exploratory policies $b_\beta(\theta)$ is in general not a multiple of $\nabla J(\theta)$. A typical choice mixes the current policy with a fixed exploration density $\upsilon(\cdot\mid s)$,
\begin{equation}\label{eq:exploratory_policy_mixture}
    \beta_\theta(\cdot\mid s)=(1-\lambda)\pi_\theta(\cdot\mid s)+\lambda\upsilon(\cdot\mid s),
    \qquad \lambda\in[0,1].
\end{equation}
With $\lambda>0$, the regression keeps weight on the actions charged by $\upsilon$, even when the current policy assigns them small probability.

\subsection{Our Key Assumptions}
\label{subsec:one_sided_compatibility}

We measure progress against a comparator policy $\pib$, which may be an optimal policy. Let $\nub=\nu^{\pib}$ and define the Kullback--Leibler potential and the comparator score
\begin{equation}\label{eq:comparator_potential}
    \Dpot(\theta)
    :=
    \E_{s\sim d^{\pib}}\big[\KL\big(\pib(\cdot\mid s)\,\|\,\pi_\theta(\cdot\mid s)\big)\big],
    \qquad
    g_\theta := \E_{(s,a)\sim\nub}\big[\psi_\theta(s,a)\big].
\end{equation}

The policy parameter ranges over $\R^d$. We impose the assumptions of this section on a convex set $\Theta\subseteq\R^d$ containing $\theta_0$, which may be the entire parameter space. For the convergence guarantees in \cref{sec:convergence_analysis}, we require the unprojected iterates to remain in $\Theta$ almost surely. When using the KL potential $D$, we assume that $D(\theta_0)<\infty$.

For a finite action set and an initial policy that is uniform at every state, $\Dpot(\theta_0)\le\log\abs{\Aset}$ for every comparator. The potential is infinite when, on a set of states of positive $d^{\pib}$-measure, the comparator places an atom on actions that $\pi_{\theta_0}$ does not charge. Deterministic comparators on a continuous action set with Lebesgue reference measure are one example; stochastic comparators may also have infinite initial KL. Under additional conditions, \cref{subsec:smoothed_comparators} treats both cases using a smoothed potential. 

We now present our key assumptions for the exploratory fit given by~\eqref{eq:exploratory_regression_objective}.

\begin{assumption}[\textbf{One-Sided Compatibility}]\label{ass:one_sided_compatibility}
There exist constants $c_0>0$ and $\delta\ge0$ such that
\begin{equation}\label{eq:one_sided_compatibility}
    \E_{(s,a)\sim\nub}\big[A^{\pi_\theta}(s,a)-c_0\,\psi_\theta(s,a)^\top w_\theta^\beta\big]\le\delta
    \qquad\text{for all }\theta\in\Theta .
\end{equation}
\end{assumption}
\begin{assumption}[\textbf{Exploratory Conditioning}]\label{ass:exploratory_conditioning}
    There exists $\mu_\beta>0$ such that $v^\top\Sigma_\beta(\theta)v\ge\mu_\beta\norm{v}^2$ for every $v$ in the range of $\Sigma_\beta(\theta)$.
\end{assumption}
\begin{remark}[Discussion on Assumptions]
    \cref{ass:one_sided_compatibility} controls only the mean of the residual $A^{\pi_\theta}-c_0\psi_\theta^\top w_\theta^\beta$ under $\nub$, so negative residuals can offset positive ones in the comparator mean. The scale $c_0$ admits a fitted direction with the right orientation but the wrong length, at the price of larger finite-iteration terms in \cref{thm:main_algorithm}. \cref{ass:exploratory_conditioning} concerns the regression matrix under $\sigma_\theta$ rather than the Fisher matrix $F(\theta)$, and only on its range. An exploratory distribution can keep this matrix well conditioned while the current policy assigns vanishing probability to informative actions, as in \cref{sec:examples,sec:experiments}.
\end{remark}

In addition to our alternative update direction, we also relax~\cref{ass:bounded_score} to the following condition.
\begin{assumption}[\textbf{Score Moments}]\label{ass:score_moments}
    There exist constants $G,R,L_\psi>0$ such that the following hold for all $\theta,\theta'\in\Theta$.
    \begin{enumerate}[label=(\roman*)]
        \item $\E_{\nub}\norm{\psi_\theta}\le G$ and $\E_{\nub}\norm{\psi_\theta-\psi_{\theta'}}\le L_\psi\norm{\theta-\theta'}$.
        
        \item For every $s\in\Sset$, the matrix $\Sigma_s(\theta)$ is finite and 
        \[
            \E_{a\sim\beta_\theta(\cdot\mid s)}\big[\norm{\psi_\theta(s,a)}^2\psi_\theta(s,a)\psi_\theta(s,a)^\top\big]\preceq R^2\E_{a\sim\beta_\theta(\cdot\mid s)}\left[\psi_\theta(s,a)\psi_\theta(s,a)^\top\right]. 
        \]
    \end{enumerate}
\end{assumption}

In Appendix~\ref{app:score_moments}, we derive the resulting bounds on the KL potential and the score moments and show that bounded, Lipschitz scores satisfy \cref{ass:score_moments}.

\subsection{Consequences of an Exploratory Fit}
\label{subsec:consequence_exploratory_compatibility}

The following result shows that a bounded squared residual under the chosen comparator implies~\cref{ass:one_sided_compatibility} with $c_0=1$.
\begin{proposition}\label{prop:comparison_compatibility}
    Suppose that for every $\theta\in\Theta$, we have
    \begin{equation}\label{eq:exploratory_squared_compatibility}
        \E_{\nub}\Big[\big(A^{\pi_\theta}-\psi_\theta^\top w_\theta^\beta\big)^2\Big]\le\epsilon_\beta .
    \end{equation}
    Then \cref{ass:one_sided_compatibility} holds with $c_0=1$ and $\delta=\sqrt{\epsilon_\beta}$.
\end{proposition}

\begin{proof}
    Fix $\theta\in\Theta$ and let $X=A^{\pi_\theta}(s,a)-\psi_\theta(s,a)^\top w_\theta^\beta$ with $(s,a)\sim\nub$. Jensen's inequality for the convex function $x\mapsto x^2$ gives $(\E X)^2\le\E X^2$. Hence
    \[
        \E X\le\abs{\E X}\le\sqrt{\E X^2}\le\sqrt{\epsilon_\beta},
    \]
    where the last step is~\eqref{eq:exploratory_squared_compatibility}. Since $\theta$ was arbitrary, this is~\eqref{eq:one_sided_compatibility} with $c_0=1$ and $\delta=\sqrt{\epsilon_\beta}$.
\end{proof}

Note that the converse of \cref{prop:comparison_compatibility} fails in general;~\cref{prop:bandit_example} exhibits a parameter at which \eqref{eq:one_sided_compatibility} holds with $c_0=1$ and $\delta=0$ while the left side of~\eqref{eq:exploratory_squared_compatibility} is positive. 

With $\pib=\pi^*$ and \cref{ass:bounded_score,ass:transferred_compatibility} imply 
\begin{equation}\label{eq:compatibility_comparison}
    \E_{\nub}\big[A^{\pi_\theta}-\psi_\theta^\top w_\theta^\beta\big]
    =
    \E_{\nub}\big[A^{\pi_\theta}-\psi_\theta^\top w_\theta^\pi\big]
    +\E_{\nub}\big[\psi_\theta^\top(w_\theta^\pi-w_\theta^\beta)\big]
    \le
    \sqrt{\epsilon_{\textnormal{bias}}}+G\norm{w_\theta^\pi-w_\theta^\beta},
\end{equation}
where the second term can be large when the two regressions use different action distributions.
The two regression matrices are comparable when the density ratio of the exploratory and the current policy is bounded. If $\beta_\theta(\cdot\mid s)\le B\,\pi_\theta(\cdot\mid s)$ at every state, then $\Sigma_\beta(\theta)\preceq BF(\theta)$, and when the two matrices have the same range every positive eigenvalue of $F(\theta)$ is at least $\mu_\beta/B$. A positive Fisher eigenvalue can therefore vanish under a fixed exploratory lower bound only if the density ratio $\beta_\theta/\pi_\theta$ grows or the ranges differ.

An approximation of the advantage by the score, measured in the supremum norm, also yields \cref{ass:one_sided_compatibility}, with a floor that depends on the conditioning.

\begin{proposition}[\textbf{Approximate Fits}]\label{prop:approximate_fit}
    Fix $\theta\in\Theta$ and suppose that $\nub\ll\sigma_\theta$ and $\E_{\nub}\norm{\psi_\theta}\le G$. Suppose that $A^{\pi_\theta}=\psi_\theta^\top u+e$ for some $u\in\R^d$ and a function $e$ with $\abs{e}\le\epsilon_{\textnormal{app}}$, and that every positive eigenvalue of $\Sigma_\beta(\theta)$ is at least $\mu_\beta$. Then \eqref{eq:one_sided_compatibility} holds at $\theta$ with $c_0=1$ and $\delta=\epsilon_{\textnormal{app}}(1+G/\sqrt{\mu_\beta})$.
\end{proposition}
\begin{proof}
    Write $\Sigma=\Sigma_\beta(\theta)$, $\psi=\psi_\theta$, $g=g_\theta$ and $\Pi_\Sigma=\Sigma^\dagger\Sigma$, the orthogonal projection onto $\range\Sigma$. The vector $g$ lies in $\range\Sigma$. If $v\in\ker\Sigma$, then $\E_{\sigma_\theta}[(v^\top\psi)^2]=v^\top\Sigma v=0$, so $v^\top\psi=0$ almost surely under $\sigma_\theta$ and hence under $\nub$. This gives $v^\top g=\E_{\nub}[v^\top\psi]=0$, so $g$ is orthogonal to $\ker\Sigma$ and lies in $\range\Sigma$. Consequently $g^\top\Pi_\Sigma=g^\top$.

    Next, we write the fit in terms of $u$ and $e$. By \eqref{eq:exploratory_covariance} and the decomposition of $A^{\pi_\theta}$, $b_\beta(\theta)=\E_{\sigma_\theta}[\psi\psi^\top]u+\E_{\sigma_\theta}[\psi e]=\Sigma u+\E_{\sigma_\theta}[\psi e]$, so \eqref{eq:exploratory_closed_form} gives
    \begin{equation}\label{eq:approximate_fit_split}
        w_\theta^\beta=\Pi_\Sigma u+\Sigma^\dagger\E_{\sigma_\theta}[\psi e].
    \end{equation}
    The signed residual under the comparator is $\E_{\nub}[A^{\pi_\theta}-\psi^\top w^\beta_\theta]=g^\top u+\E_{\nub}[e]-g^\top w^\beta_\theta$. Inserting \eqref{eq:approximate_fit_split} and using $g^\top\Pi_\Sigma u=g^\top u$ gives
    \[
        \E_{\nub}\big[A^{\pi_\theta}-\psi^\top w^\beta_\theta\big]=\E_{\nub}[e]-\E_{\sigma_\theta}\big[(\psi^\top\Sigma^\dagger g)\,e\big].
    \]

    The first term is at most $\epsilon_{\textnormal{app}}$. For the second, the Cauchy--Schwarz inequality and $\E_{\sigma_\theta}[(\psi^\top\Sigma^\dagger g)^2]=g^\top\Sigma^\dagger\Sigma\Sigma^\dagger g=g^\top\Sigma^\dagger g$ give
    \[
        \Big|\E_{\sigma_\theta}\big[(\psi^\top\Sigma^\dagger g)\,e\big]\Big|\le\big(g^\top\Sigma^\dagger g\big)^{1/2}\epsilon_{\textnormal{app}}\le\frac{\norm{g}}{\sqrt{\mu_\beta}}\,\epsilon_{\textnormal{app}}\le\frac{G}{\sqrt{\mu_\beta}}\,\epsilon_{\textnormal{app}},
    \]
    where the middle step uses that $\Sigma^\dagger$ has norm at most $1/\mu_\beta$ on $\range\Sigma$ and the last step uses $\norm{g}\le\E_{\nub}\norm{\psi}\le G$. Adding the two bounds gives the claim.
\end{proof}
The floor grows as the conditioning deteriorates, so an approximation error $\epsilon_{\textnormal{app}}$ is useful only if it is small compared with $\sqrt{\mu_\beta}/G$.

The performance difference lemma converts \cref{ass:one_sided_compatibility} into a bound on the gap to the comparator in terms of the fitted direction.

\begin{lemma}[\textbf{Directional Optimality Bound}]\label{lem:directional_optimality}
    Under \cref{ass:one_sided_compatibility} and part (i) of \cref{ass:score_moments}, for every $\theta\in\Theta$,
    \begin{equation}\label{eq:directional_optimality}
        J(\pib)-J(\theta)
        \le
        \kappa\delta+\kappa c_0\inner{g_\theta,w_\theta^\beta}.
    \end{equation}
\end{lemma}
\begin{proof}
    Taking $\pi'=\pib$, \eqref{eq:performance_difference} gives $J(\pib)-J(\theta)=\kappa\E_{\nub}[A^{\pi_\theta}]$. Adding and subtracting $c_0\psi_\theta^\top w_\theta^\beta$ inside the expectation, and using that $w_\theta^\beta$ does not depend on $(s,a)$, gives
\[
    J(\pib)-J(\theta)
    =
    \kappa\E_{\nub}\big[A^{\pi_\theta}-c_0\psi_\theta^\top w_\theta^\beta\big]
    +\kappa c_0\,\E_{\nub}[\psi_\theta]^\top w_\theta^\beta .
\]
The first term is at most $\kappa\delta$ by \eqref{eq:one_sided_compatibility}, and the second equals $\kappa c_0\inner{g_\theta,w_\theta^\beta}$ by the definition of $g_\theta$ in \eqref{eq:comparator_potential}.
\end{proof}

By \eqref{eq:potential_gradient}, the bound \eqref{eq:directional_optimality} reads 
\[
    J(\pib)-J(\theta)\le\kappa\delta-\kappa c_0\inner{\nabla\Dpot(\theta),w_\theta^\beta}.
\]
Whenever the gap exceeds $\kappa\delta$, the inner product $\inner{g_\theta,w^\beta_\theta}$ is positive, and \eqref{eq:potential_taylor} shows that the step $\theta+tw_\theta^\beta$ decreases the potential for $0<t<2\inner{g_\theta,w^\beta_\theta}/(L_\psi\norm{w^\beta_\theta}^2)$ whenever the segment lies in $\Theta$. Since the bound involves $w_\theta^\beta$ instead of $\nabla J(\theta)$, the limitation due to \cref{thm:weak_gradient_domination_limitation} does not apply. Computing $w^\beta_\theta$ requires neither $\pib$ nor $\nub$.

The same bound keeps the exploratory direction away from zero while the gap is large.

\begin{proposition}[\textbf{Nonvanishing Exploratory Direction}]\label{prop:nonvanishing_exploratory}
Suppose part (i) of \cref{ass:score_moments} and \cref{ass:one_sided_compatibility} hold. Then, for every $\theta\in\Theta$,
\begin{equation}\label{eq:exploratory_direction_lower_bound}
    \norm{w_\theta^\beta}
    \ge
    \frac{[J(\pib)-J(\theta)-\kappa\delta]_+}{\kappa c_0 G},
\end{equation}
where $[x]_+=\max\{x,0\}$. Hence $w_\theta^\beta\ne0$ whenever $J(\pib)-J(\theta)>\kappa\delta$, whether or not $\nabla J(\theta)=0$.
\end{proposition}
\begin{proof}
Fix $\theta\in\Theta$. By \eqref{eq:potential_gradient}, $\norm{g_\theta}\le G$. By the Cauchy--Schwarz inequality, $\inner{g_\theta,w^\beta_\theta}\le G\norm{w^\beta_\theta}$. Inserting this into \eqref{eq:directional_optimality} gives
\[
    J(\pib)-J(\theta)-\kappa\delta\le\kappa c_0\inner{g_\theta,w_\theta^\beta}\le\kappa c_0G\norm{w_\theta^\beta}.
\]

The right side is nonnegative, so it is also at least $[J(\pib)-J(\theta)-\kappa\delta]_+$. Dividing by $\kappa c_0G>0$ gives \eqref{eq:exploratory_direction_lower_bound}.
\end{proof}

By contrast, \eqref{eq:compatible_direction_gradient} shows that $w^\pi_\theta=0$ at every stationary point of $J$, whether or not the policy is optimal. A nonzero direction need not increase $J$ immediately, and in the experiment of \cref{sec:experiments}, the objective first decreases. The analysis in \cref{sec:convergence_analysis} measures progress through $\Dpot$.

\section{Algorithm and Convergence}
\label{sec:convergence_analysis}

This section presents the algorithm and our main results bounding its outer iteration for any estimates of the exploratory coefficient, and then accounts for the estimates produced by its inner loop giving the global convergence of~\cref{alg:exploratory_npg}.

\subsection{Exploratory Natural Policy Gradient}
\label{subsec:proposed_algorithm}

\cref{alg:exploratory_npg} estimates $w_{\theta_k}^\beta$ by a stochastic linear recursion and moves the parameter along the estimate. During the inner loop of outer iteration $k$, the policy $\pi=\pi_{\theta_k}$ and the exploratory policy $\beta=\beta_{\theta_k}$ are frozen. Each regression step needs a state distributed approximately according to $d^\pi$, an action drawn from $\beta$ at that state, and an estimate of the advantage of $\pi$ for that action. Sampling every action from $\beta$ would move the state distribution towards $d^\beta$, so only the regression action comes from $\beta$. For average reward, all transitions belong to one continuing trajectory, and $L$ transitions under $\pi$ before each regression state bring its distribution close to $d^\pi_{\av}$. For discounted reward, each regression state is obtained by restarting from $\rho$ and stopping after an independent geometric number of transitions, which produces a state with distribution exactly $d^\pi_\gamma$.

\begin{algorithm}[t]
\caption{Exploratory natural policy gradient (E-NPG)}
\label{alg:exploratory_npg}
\begin{algorithmic}[1]
\Require Initial parameter $\theta_0$, exploratory policies $\beta_\theta$, outer count $K$, inner count $N$, return horizon $H$, inner step $\eta$, outer step $\alpha$.
\Require Average reward: an initial state and a burn-in length $L$. Discounted reward: the discount $\gamma$ and restarts from $\rho$.
\State Draw $k_{\textnormal{out}}$ uniformly from $\{0,\ldots,K-1\}$, independently of all other randomness.
\For{$k=0,\ldots,K-1$}
  \State If $k=k_{\textnormal{out}}$, store $\theta_{\textnormal{out}}=\theta_k$. Freeze $\pi=\pi_{\theta_k}$ and $\beta=\beta_{\theta_k}$, and set $w_0=0$.
  \For{$j=0,\ldots,N-1$}
    \If{average reward}
      \State From the current state, take $L$ transitions under $\pi$ and call the resulting state $s_j$.
    \Else
      \State Restart at $\tilde s_0\sim\rho$, draw $\tau_j$ with $\Pr(\tau_j=t)=(1-\gamma)\gamma^t$ for $t\ge0$, take $\tau_j$ transitions under $\pi$ and set $s_j=\tilde s_{\tau_j}$.
    \EndIf
    \State Draw $a_j\sim\beta(\cdot\mid s_j)$, $a'_j\sim\pi(\cdot\mid s_j)$ and a sign $\omega_j$ uniform on $\{-1,+1\}$, independently given $s_j$.
    \State Execute $a_j$ if $\omega_j=+1$ and $a'_j$ otherwise, take $H-1$ further transitions under $\pi$, and record the rewards $R_{j,0},\ldots,R_{j,H-1}$.
    \State Set $Y_j=\sum_{i=0}^{H-1}\gamma^iR_{j,i}$ for discounted reward and $Y_j=\sum_{i=0}^{H-1}R_{j,i}$ for average reward, keeping the final state in the latter case.
    \State Set $\psi_j=\psi_{\theta_k}(s_j,a_j)$ and update $w_{j+1}$ by \eqref{eq:exploratory_inner_update}.
  \EndFor
  \State Set $\widehat w_k=w_N$ and $\theta_{k+1}=\theta_k+\alpha\widehat w_k$.
\EndFor
\State \Return $\theta_{\textnormal{out}}$
\end{algorithmic}
\end{algorithm}

A random sign turns the return $Y_j$ into an advantage estimate, as in the sampler of \citet[Algorithm~3]{agarwal2021theory}. Let $\mathcal{H}_j$ denote the history before the restart or burn-in of block $j$, which contains $\theta_k$ and $w_j$. Given $\mathcal{H}_j$ and $s_j$, the regression action $a_j$, the baseline action $a'_j$ and the sign $\omega_j$ are independent. The score always belongs to $a_j$, also when $a'_j$ is executed, and only the executed action produces a transition. Let $Q_H(s,a)$ be the expected sum of the first $H$ rewards, weighted by $\gamma^i$ in the discounted setting and unweighted for average reward, when the first action is $a$ and later actions follow $\pi$. Given $s_j=s$ and $a_j=a$, the sign equals $+1$ with probability $1/2$, and then $a$ is executed and the conditional mean of $Y_j$ is $Q_H(s,a)$. Otherwise the independent action $a'_j\sim\pi(\cdot\mid s)$ is executed and the conditional mean of $Y_j$ is $\int Q_H(s,a')\,\pi(da'\mid s)$. Hence, conditionally on $\mathcal{H}_j$,
\begin{equation}\label{eq:exploratory_advantage_estimator}
    \E\big[2\omega_jY_j\mid \mathcal{H}_j,\ s_j=s,\ a_j=a\big]
    =
    Q_H(s,a)-\int Q_H(s,a')\,\pi(da'\mid s).
\end{equation}
By \eqref{eq:advantage_centering}, the right side approaches $A^\pi(s,a)$ as $H$ grows, and \cref{lem:regression_blocks} quantifies the error. For average reward the common term $HJ_{\av}(\pi)$ cancels between the two first actions, and no value function has to be fitted. The inner update
\begin{equation}\label{eq:exploratory_inner_update}
    w_{j+1}=w_j+\eta\big(2\omega_jY_j\psi_j-\psi_j\psi_j^\top w_j\big)
\end{equation}
is a gradient step on the sampled loss $(2\omega_jY_j-\psi_j^\top w)^2/2$. Its conditional mean differs from a gradient step on $\mathcal{L}_{\theta_k}^\beta/2$ through the truncation of the return and, for average reward, the incomplete burn-in. With $\lambda=0$ in \eqref{eq:exploratory_policy_mixture}, the inner loop estimates the on-policy coefficient $w_{\theta_k}^\pi$ and the algorithm reduces to NPG. Each outer iteration uses $N(L+H)$ transitions for average reward, and $N$ restarts with $N(H+\gamma/(1-\gamma))$ transitions in expectation for discounted reward.

\subsection{Global Convergence Analysis}
\label{subsec:global_convergence}

In this section, we establish global convergence guarantees for the proposed exploratory natural policy gradient algorithm. Unlike conventional global convergence analyses, our analysis does not rely on relating policy suboptimality to the norm of the ordinary policy gradient. Instead, we directly characterize the progress achieved by the exploratory update direction relative to an optimal policy.

Let $\mathcal{F}_k$ denote the history up to the start of outer iteration $k$, including the current state in the average-reward setting, and write $\E_k$ for the conditional expectation given $\mathcal{F}_k$. The next theorem bounds the average gap of the iterates $\theta_{k+1}=\theta_k+\alpha\widehat w_k$ for any estimates $\widehat w_k$ with a controlled conditional bias and second moment.

\begin{theorem}[\textbf{Global Convergence}]\label{thm:outer_iteration}
    Let $\Theta\subseteq\R^d$ be convex with $\theta_0\in\Theta$. Suppose part (i) of \cref{ass:score_moments} and \cref{ass:one_sided_compatibility} hold. Let the policy parameters be updated as $\theta_{k+1}=\theta_k+\alpha\widehat w_k$ with $\alpha>0$, such that $\Dpot(\theta_0)\le D_0$ and $\theta_k\in\Theta$ almost surely for $0\le k\le K$. Further, suppose $\E_k\norm{\widehat w_k}^2\le M^2$ for $0\le k<K$, and $b_k:=\inner{g_{\theta_k},w_{\theta_k}^\beta-\E_k\widehat w_k}$ is integrable. Then, for all $K>0:$
    \begin{equation}\label{eq:exploratory_global_convergence}
        \frac{1}{K}\sum_{k=0}^{K-1}\E\big[J(\pib)-J(\theta_k)\big]
        \leq
        \kappa\delta
        +c_0\kappa\Big(\frac{D_0}{\alpha K}+\frac{\alpha L_\psi M^2}{2}+\frac{1}{K}\sum_{k=0}^{K-1}\E[b_k]\Big).
    \end{equation}
\end{theorem}
We defer the proof of \cref{thm:outer_iteration} to Appendix~\ref{app:outer_iteration}. 

For deterministic updates with $c_0=1$ and $b_k=0$, \eqref{eq:exploratory_global_convergence} is the NPG regret lemma of \citet[Lemma~34]{agarwal2021theory}, here for both reward criteria. The proof adapts theirs, and the new elements are the scale $c_0$, the signed conditional bias $b_k$ and the average-reward criterion. The estimates enter through their conditional bias $b_k$, which is at most $G\norm{\E_k\widehat w_k-w_{\theta_k}^\beta}$, and through their second moment. Their mean-square error need not vanish.

\subsection{Guarantees for~\cref{alg:exploratory_npg}}
\label{subsec:sample_complexity}


For the average-reward case, we make the following additional assumption.
\begin{assumption}[\textbf{Uniform Geometric Mixing}]\label{ass:mixing}
    There exist $C_{\textnormal{mix}}\ge1$ and $\zeta\in(0,1)$ such that for all $t\ge0$ and $\theta\in\Theta$,
    \[
        \sup_{s\in\Sset}\norm{P_{\pi_\theta}^t(s,\cdot)-d^{\pi_\theta}_{\av}}_{\TV}\le C_{\textnormal{mix}}\zeta^t
    \]
    where $\|\cdot\|_{\TV}$ denotes the total-variation norm.
\end{assumption}

The following theorem combines \cref{thm:outer_iteration} with bounds on the bias and second moment of the inner recursion. On the range of $\Sigma_\beta(\theta_k)$ the inner recursion contracts towards $w^\beta_{\theta_k}$ at rate $1-\eta\mu_\beta$, so an inner count of order $\log K/(\eta\mu_\beta)$ and a return horizon of order $\log K$ make the bias of order $1/K$.

\begin{theorem}[\textbf{Convergence Guarantees for \cref{alg:exploratory_npg}}]\label{thm:main_algorithm}
    Let $\Theta\subseteq \mathbb{R}^d$ be convex with $\theta_0\in\Theta$. Suppose \cref{ass:score_moments,ass:one_sided_compatibility,ass:exploratory_conditioning} hold  with $\mu_\beta\le R^2$, $\Dpot(\theta_0)\le D_0$, and the iterates $\theta_0,\ldots,\theta_K$ of \cref{alg:exploratory_npg} lie in $\Theta$ almost surely. Let $\ell_K=\log(2K)$, $\alpha=\alpha_0/\sqrt K$ with $\alpha_0>0$, and $\eta_0=1/(8R^2)$. Then, the following holds:
    \begin{enumerate}[label=(\roman*)]
        \item \emph{Discounted reward:} Let $\eta=\eta_0$, $H=\lceil\ell_K/\log(1/\gamma)\rceil$, and $N=\lceil\ell_K/(\eta_0\mu_\beta)\rceil$. With $\kappa=(1-\gamma)^{-1}$ and $\bar w_\gamma=R_{\max}/((1-\gamma)\sqrt{\mu_\beta})$, we have
        \begin{equation}\label{eq:main_discounted}
            \E\big[J_\gamma(\pib)-J_\gamma(\theta_{\textnormal{out}})\big]
            \le \kappa\delta+c_0\kappa\Big(\frac{D_0/\alpha_0+2\alpha_0L_\psi\bar w_\gamma^2}{\sqrt K}+\frac{G\bar w_\gamma}{K}\Big).
        \end{equation}
        The algorithm uses $KN$ restarts and $KN(H+\gamma/(1-\gamma))$ transitions in expectation.
        
        \item \emph{Average reward:} Suppose \cref{ass:mixing} holds. Let $L\ge0$ be the smallest integer with $C_{\textnormal{mix}}\zeta^L\le\min\{(2K)^{-4},\mu_\beta/(8R^2)\}$,  and $H\ge1$ be the smallest integer with $4C_{\textnormal{mix}}\bar V\zeta^{H-1}\le(2K)^{-1}$, where $\bar V=2R_{\max}C_{\textnormal{mix}}/(1-\zeta)$. Further, let $\eta=\min\{\eta_0,(1+H)^{-2}\}$ and $N=\lceil 2\ell_K/(\eta\mu_\beta)\rceil$. Then, there exist constants $C_{\av}$ and $M_{\av}$ that depend only on $R$, $R_{\max}$, $\mu_\beta$, $C_{\textnormal{mix}}$ and $\zeta$ such that
        \begin{equation}\label{eq:main_average}
            \E\big[J_{\av}(\pib)-J_{\av}(\theta_{\textnormal{out}})\big]
            \le \delta+c_0\Big(\frac{D_0/\alpha_0+\alpha_0L_\psi M_{\av}^2/2}{\sqrt K}+\frac{GC_{\av}}{K}\Big).
        \end{equation}
        The algorithm uses $KN(L+H)$ transitions.
    \end{enumerate}
\end{theorem}
The proof of~\cref{thm:main_algorithm} is given in Appendix~\ref{app:main_algorithm}.

The requirement $\mu_\beta\le R^2$ loses no generality, since every positive eigenvalue of $\Sigma_\beta(\theta)$ is at most $R^2$ by \eqref{eq:score_second_moment}. For fixed $\gamma$ and fixed problem constants, part (i) has $H,N=O(\ell_K)$ and uses $O(K\log^2 K)$ transitions in expectation. Part (ii) has $L,H=O(\ell_K)$ and $N=O(\ell_K^3)$, so it uses $O(K\log^4K)$ transitions. Taking $K$ of order $\epsilon^{-2}$ makes the excess over $\kappa\delta$ at most $\epsilon$, which requires $O(\epsilon^{-2}\log^2(1/\epsilon))$ expected transitions for discounted reward and $O(\epsilon^{-2}\log^4(1/\epsilon))$ transitions for average reward. The conditions are required only on a set $\Theta$ that contains the iterates, which \cref{thm:neural_actor} exploits for neural policies.

\subsection{Smoothed Comparators for Continuous Actions}
\label{subsec:smoothed_comparators}

The guarantee in \cref{thm:main_algorithm} assumes that the initial KL potential $\Dpot(\theta_0)$ of the comparator is finite. This need not hold on a continuous action space: a deterministic policy is singular with respect to an actor with a Lebesgue density, and a stochastic policy can also have infinite initial KL. 

Let $\pi^*$ be a deterministic or stochastic comparator policy, possibly optimal, and write $\nu^*=\nu^{\pi^*}=d^{\pi^*}\otimes\pi^*$. We construct a smoothed policy for the potential argument while keeping both the target value $J(\pi^*)$ and the state distribution $d^{\pi^*}$ unchanged. The following conditions replace initial KL finiteness for this extension; they do not follow from stochasticity alone.

\begin{assumption}[\textbf{Action-Lipschitz Score}]\label{ass:action_lipschitz}
The action set $\Aset$ is a Borel subset of $\R^{d_\Aset}$ with Lebesgue reference measure $\varpi$. There exist $L_a>0$, $0<\bar\epsilon_a\le1$, and a measurable set $E_*\subseteq\Sset\times\Aset$ with $\nu^*(E_*)=1$, such that
\[
    \norm{\psi_\theta(s,a')-\psi_\theta(s,a)}
    \le L_a\norm{a'-a}
\]
for every $\theta\in\Theta$, $(s,a)\in E_*$, and $a'\in\Aset$ with $\norm{a'-a}\le\bar\epsilon_a$.
\end{assumption}

For $0<\epsilon\le\bar\epsilon_a$, set
$\Aset_\epsilon(a)=\{a'\in\Aset:\norm{a'-a}\le\epsilon\}$ and
$v_\epsilon(a)=\varpi(\Aset_\epsilon(a))$.
When $v_\epsilon(a)>0$, define the smoothing kernel
\begin{equation}\label{eq:smoothing_kernel}
    K_\epsilon(da'\mid s,a)
    =\frac{\mathbf{1}_{\Aset_\epsilon(a)}(a')}{v_\epsilon(a)}\,\varpi(da'),
    \qquad
    \pib_\epsilon(da'\mid s)
    =\int_\Aset K_\epsilon(da'\mid s,a)\,\pi^*(da\mid s).
\end{equation}
On pairs with $v_\epsilon(a)=0$, set $K_\epsilon(\cdot\mid s,a)=\pi_{\theta_0}(\cdot\mid s)$; these values have no effect under $\nu^*$ when the volume condition below holds. These are measurable probability kernels: the volume is the integral of a Borel indicator, and the actor and $\pi^*$ are measurable kernels. The construction first draws an action from $\pi^*$ and then spreads it over a neighborhood. If $\pi^*(\cdot\mid s)=\delta_{a^*(s)}$, it reduces to the uniform density on $\Aset_\epsilon(s):=\Aset_\epsilon(a^*(s))$, recovering the deterministic construction.

Define the potential and averaged score by
\begin{equation}\label{eq:smoothed_potential}
    \Dpot_\epsilon(\theta)
    =\E_{s\sim d^{\pi^*}}\big[\KL\big(\pib_\epsilon(\cdot\mid s)\,\|\,\pi_\theta(\cdot\mid s)\big)\big],
    \qquad
    g_\epsilon(\theta)
    =\E_{s\sim d^{\pi^*}}\E_{a'\sim\pib_\epsilon(\cdot\mid s)}
       [\psi_\theta(s,a')].
\end{equation}
The smoothed policy enters only through these quantities and is never substituted into the performance difference identity. In particular, its induced state distribution and its value $J(\pib_\epsilon)$ are not needed. The proof couples the original and smoothed actions to obtain a score error of at most $L_a\epsilon$. A uniform neighborhood-volume bound and a lower bound on the initial actor density then give a finite smoothed initial potential, even when $\Dpot(\theta_0)=\infty$ for $\pi^*$.

\begin{corollary}[\textbf{Smoothed Policy Comparators}]\label{cor:smoothed_comparator}
    Let $\pi^*$ be a deterministic or stochastic comparator policy and let $\Theta\subseteq\R^d$ be convex with $\theta_0\in\Theta$. Suppose \cref{ass:exploratory_conditioning}, part (ii) of \cref{ass:score_moments}, and \cref{ass:action_lipschitz} hold. Suppose \cref{ass:one_sided_compatibility} holds for the original comparator $\pib=\pi^*$ with constants $c_0$ and $\delta^*$, and part (i) of \cref{ass:score_moments} holds with $\nub$ replaced by $d^{\pi^*}\otimes\pib_\epsilon$ for every $\epsilon\in(0,\bar\epsilon_a]$, with constants independent of $\epsilon$. Assume that there are $c_\Aset,p_0>0$ such that
    \[
        v_\epsilon(a)\ge c_\Aset\epsilon^{d_\Aset},
        \qquad
        \pi_{\theta_0}(a'\mid s)\ge p_0
    \]
    for every $(s,a)\in E_*$, $\epsilon\in(0,\bar\epsilon_a]$, and $a'\in\Aset_{\bar\epsilon_a}(a)$.
    Run \cref{alg:exploratory_npg} with the parameters of \cref{thm:main_algorithm}, suppose its iterates lie in $\Theta$ almost surely, and, for average reward, suppose \cref{ass:mixing} holds. Let $K\ge\bar\epsilon_a^{-2}$ and
    \[
        D_K=\frac{d_\Aset}{2}\log K+\log\frac{1}{c_\Aset p_0},
    \]
    and let $\bar w=\bar w_\gamma$ for discounted reward and
    $\bar w=(R_{\max}+2\bar V)/\sqrt{\mu_\beta}$ for average reward.
    Then Eq.~\eqref{eq:main_discounted} and Eq.~\eqref{eq:main_average} hold with $J(\pib)$ replaced by $J(\pi^*)$, $\delta$ by $\delta^*$, and $D_0$ by $D_K$, and with the additional term $c_0\kappa L_a\bar w/\sqrt K$ on the right side. No finite initial KL potential is required for the original policy $\pi^*$. When $\pi^*$ is optimal the target is $J^*$. The conclusions hold for both deterministic and stochastic comparators in the corresponding reward setting.
\end{corollary}
The proof of~\cref{cor:smoothed_comparator} is deferred to~Appendix~\ref{app:smoothed_comparators}. 

Pointwise bounded and parameter-Lipschitz scores imply the required moment conditions under every $d^{\pi^*}\otimes\pib_\epsilon$. The transition counts remain those of \cref{thm:main_algorithm}. For fixed $\alpha_0$, the excess over $\kappa\delta^*$ is $O((1+d_\Aset\log K)/\sqrt K)$. Choosing $\alpha_0=(1+D_K)^{1/2}$ improves this to $O(((1+d_\Aset\log K)/K)^{1/2})$, provided the iterates still lie in $\Theta$. For fixed dimension and problem constants, an excess of $\epsilon$ therefore takes $O(\epsilon^{-2}\log^3(1/\epsilon))$ expected transitions for discounted reward and $O(\epsilon^{-2}\log^5(1/\epsilon))$ transitions for average reward. Smoothing thus adds only logarithmic factors for either type of optimal policy. For example, on $\Aset=[0,1]$ with uniform initialization, $\Aset_\epsilon(a)$ is an interval of length at least $\epsilon$ for $0<\epsilon\le1$. For any stochastic policy, its smoothed density is at most $1/\epsilon$, giving $\Dpot_\epsilon(\theta_0)\le\log(1/\epsilon)$ under any state distribution. This bound also applies to singular policies and requires no state-integrability condition, including for continuous state spaces. The remaining score, approximation, and estimation conditions must still hold. Part (iv) of \cref{prop:linear_mixture} retains its deterministic comparator as a special case of \cref{cor:smoothed_comparator}.

\section{Examples of Exploratory Compatible Regression}
\label{sec:examples}

Each example below specifies an MDP, a policy class, an exploratory policy, a comparator and a convex set $\Theta$, and verifies \cref{ass:one_sided_compatibility,ass:exploratory_conditioning}. The comparators have finite potential, so \cref{thm:main_algorithm} applies. The exception is part (iv) of \cref{prop:linear_mixture}, which compares with a deterministic policy through \cref{cor:smoothed_comparator}. In every example the score is bounded and Lipschitz on $\Theta$, so \cref{rem:bounded_scores} gives \cref{ass:score_moments} with $R=G$, and \cref{thm:main_algorithm} applies to the discounted criterion and, under \cref{ass:mixing}, to the average-reward criterion. In \cref{subsec:examples_bandit,subsec:examples_circle} states are drawn independently of the past and of the actions, so \cref{ass:mixing} holds with $C_{\textnormal{mix}}=1$ and any $\zeta\in(0,1)$.

\subsection{A Bandit with a Stationary Minimum}
\label{subsec:examples_bandit}

The states are drawn uniformly and independently from a two-element set at every step, including the initial one, and independently of the actions. There are four actions with features $\phi=(0,1/4,1/2,1)$ and mean rewards $r=(1/4,0,1,1)$, the same at both states. The policy $\pi_\theta(a)\propto e^{\theta\phi_a}$ with $\theta\in\R$ ignores the state, the exploratory policy is uniform, and the comparator $\pib$ always takes the fourth action. Because transitions ignore the actions, both criteria give $A^{\pi_\theta}(s,a)=r_a-J_1(\theta)$, where $J_1(\theta)=\sum_a\pi_\theta(a)r_a$ is the expected one-step reward, and $J_\gamma=\kappa J_1$ and $J_{\av}=J_1$. The score $\psi_\theta(a)=\phi_a-\sum_b\pi_\theta(b)\phi_b$ lies in $[-1,1]$ and has derivative $-\Var_{\pi_\theta}(\phi)\in[-1/4,0]$, so \cref{rem:bounded_scores} gives \cref{ass:score_moments} on $\R$ with $G=R=1$ and $L_\psi=1/4$. The potential $\Dpot(\theta_0)=-\log\pi_{\theta_0}(4)$ is finite. 

The next proposition locates the stationary point of this example and verifies both conditions.
\begin{proposition}\label{prop:bandit_example}
    In this example the following hold for both criteria.
    \begin{enumerate}[label=(\roman*)]
        \item The function $J_1$ has the unique stationary point $\theta_{\min}=4\log\big((\sqrt{15}-3)/6\big)$, which is its global minimum, with $J_1(\theta_{\min})=(176-30\sqrt{15})/257\approx0.2327$ and $\sup_\theta J_1(\theta)=1$. At this point $w^\pi_{\theta_{\min}}=0$.
        \item $\Sigma_\beta(\theta)\ge35/256$ for every $\theta\in\R$, so \cref{ass:exploratory_conditioning} holds on $\Theta=\R$ with $\mu_\beta=35/256$.
        \item \cref{ass:one_sided_compatibility} holds on $\Theta=\R$ with $c_0=1$ and $\delta=0$.
        \item At $\theta=0$, $w_0^\beta=33/35$, the residual $A^{\pi_0}-\psi_0w_0^\beta$ at the fourth action equals $-13/140$, and $\E_{\nub}[(A^{\pi_0}-\psi_0w^\beta_0)^2]=169/19600$.
    \end{enumerate}
\end{proposition}
The proof is in Appendix~\ref{app:examples_bandit}. 

Standard NPG does not move at $\theta_{\min}$, whereas the exploratory direction there is nonzero by \cref{prop:nonvanishing_exploratory}. Because $\theta_{\min}$ is a minimum, gradient ascent started at any other parameter moves away from it, so the example illustrates the fit rather than a trap. \cref{sec:experiments} treats a suboptimal local maximum. Part (iv) shows that the converse of \cref{prop:comparison_compatibility} fails.

\subsection{Continuous States and Actions}
\label{subsec:examples_circle}

States $x$ and actions $a$ lie on the circle $[0,1)$, and Lebesgue measure is the reference measure for actions. The states are drawn uniformly and independently at every step, independently of the actions. Let $\{a-x\}\in[0,1)$ denote the fractional part of $a-x$, and let $\phi(x,a)=\min\{1,4\min(\{a-x\},1-\{a-x\})\}$ and $r=2\phi-\phi^2$. The policy has density proportional to $e^{\theta\phi(x,a)}$ with $\theta\in\R$, the exploratory policy is uniform, and the comparator $\pib(\cdot\mid x)$ has density two on the set where $\phi(x,\cdot)=1$. Since $r\le1$ with equality exactly when $\phi=1$, this comparator is optimal. The score $\psi_\theta=\phi-\E_{\pi_\theta}[\phi\mid x]$ lies in $[-1,1]$ and has derivative $-\Var_{\pi_\theta}(\phi\mid x)\in[-1/4,0]$, so \cref{rem:bounded_scores} gives \cref{ass:score_moments} with $G=R=1$ and $L_\psi=1/4$. At $\theta_0=0$ the policy is uniform and $\Dpot(\theta_0)=\log2$. 

The next proposition verifies both conditions and shows that the fit is not exact.
\begin{proposition}\label{prop:circle_example}
In this example the following hold for both criteria.
\begin{enumerate}[label=(\roman*)]
\item $\Sigma_\beta(\theta)\ge5/48$ for every $\theta\in\R$.
\item \cref{ass:one_sided_compatibility} holds on $\Theta=\R$ with $c_0=1$ and $\delta=0$.
\item At $\theta=0$, $w^\beta_0=4/5$, the exploratory mean-square residual $\mathcal{L}_0^\beta(w_0^\beta)$ equals $1/180$, and the squared residual under $\nub$ equals $1/900$.
\end{enumerate}
\end{proposition}

The proof is given in Appendix~\ref{app:examples_circle}. The fitted advantage is inexact under both distributions, yet its signed error under the comparator is never positive.

\subsection{Exact Fits for Finite MDPs}
\label{subsec:examples_exact}

For finite state and action sets, the exploratory fit becomes exact and well conditioned when the logits can represent every table to first order. Let $\pi_\theta(a\mid s)\propto\exp f_\theta(s,a)$ with logits that are differentiable in $\theta$, and let $Df_\theta\in\R^{(\abs{\Sset}\abs{\Aset})\times d}$ be the Jacobian of $\theta\mapsto(f_\theta(s,a))_{(s,a)\in\Sset\times\Aset}$. 

The next lemma derives both conditions from a lower bound on this Jacobian in the $\abs{\Sset}(\abs{\Aset}-1)$ directions that change action probabilities. The condition holds in particular when $Df_\theta(Df_\theta)^\top\succeq\lambda_fI$, since $\Lambda^2=\Lambda$.

\begin{lemma}[\textbf{Exact Fit from Action-Contrasts of the Logits}]\label{lem:exact_fit}
    Let $\Sset$ and $\Aset$ be finite, and let $\Lambda$ be the block-diagonal matrix with one block $I-\mathbf{1}\mathbf{1}^\top/\abs{\Aset}$ per state, the orthogonal projection onto vectors whose entries sum to zero at every state. Fix $\theta$ such that $\Lambda Df_\theta(Df_\theta)^\top\Lambda\succeq\lambda_f\Lambda$ for some $\lambda_f>0$, and $\sigma_\theta(s,a)\ge\underline\sigma>0$ for every $(s,a)$. Then the following holds:
    \begin{enumerate}[label=(\roman*)]
        \item $\psi_\theta(s,a)^\top w_\theta^\beta=A^{\pi_\theta}(s,a)$ for every $(s,a)$. Consequently \eqref{eq:one_sided_compatibility} holds at $\theta$ with $c_0=1$ and $\delta=0$ for every comparator.
        \item Every positive eigenvalue of $\Sigma_\beta(\theta)$ is at least $\lambda_f\underline\sigma$.
        \item If $\nabla J(\theta)=0$, then $J(\theta)=J^*$.
    \end{enumerate}
\end{lemma}
The proof is given in Appendix~\ref{app:exact_fit}. 

Part (iii) shows that these policy classes have no suboptimal stationary points, so exploration is not needed to escape one. The benefit of exploration here is the conditioning in part (ii), which persists while $F(\theta)$ degenerates as the policy approaches a deterministic one.

\cref{lem:exact_fit} asks every state to have positive mass under $d^{\pi_\theta}$. When some states are never visited, the fit is still exact on the visited ones, and this suffices for every comparator. Let $\Sset_\theta=\{s:d^{\pi_\theta}(s)>0\}$, and let $Df_{\theta,\Sset_\theta}$ and $\Lambda_{\Sset_\theta}$ be the restrictions of $Df_\theta$ and $\Lambda$ to the rows and blocks of the states in $\Sset_\theta$. The next corollary requires the hypothesis of \cref{lem:exact_fit} only on $\Sset_\theta$.
\begin{corollary}[\textbf{Exact Fit on the Visited States}]\label{cor:visited_support}
    Let $\Sset$ and $\Aset$ be finite. Fix $\theta$ and let $\Sset_\theta=\{s\in\Sset : d^{\pi_\theta}(s)>0\}$.
    Suppose that $\beta_\theta(a\mid s)>0$ for every $(s,a)\in\Sset_\theta\times\Aset$ and that, for some $\lambda_f>0$,
    \[
        \Lambda_{\Sset_\theta} Df_{\theta,\Sset_\theta}
        (Df_{\theta,\Sset_\theta})^\top \Lambda_{\Sset_\theta}
        \succeq \lambda_f \Lambda_{\Sset_\theta}.
    \]
    Then, for every comparator $\pib$ satisfying $d^{\pib}(\Sset_\theta)=1$, \eqref{eq:one_sided_compatibility} holds at $\theta$ with $c_0=1$ and $\delta=0$.
\end{corollary}
Since $\pi_\theta$ has full action support, every comparator satisfies $d^{\pib}(\Sset_\theta)=1$ for discounted reward with a common initial distribution $\rho$. For average reward, the same holds when each induced chain has a unique stationary distribution. The detailed proof is deferred to Appendix~\ref{app:visited_support}.

The fit remains exact on visited states even for arbitrarily small positive regression weights. The eigenvalue lower bound in part~(ii) of \cref{lem:exact_fit} is $\lambda_f\min_{s,a}\sigma_\theta(s,a)$.

A particular application of \cref{lem:exact_fit} is the tabular softmax policy.
\begin{corollary}[\textbf{Tabular Softmax}]\label{cor:tabular}
    Let $f_\theta(s,a)=\theta_{s,a}$ with $\theta\in\R^{\abs{\Sset}\abs{\Aset}}$ and $\theta_0=0$. Suppose $d^{\pi_\theta}(s)\ge\underline d>0$ and $\beta_\theta(a\mid s)\ge\underline\beta>0$ for all $\theta$, and state-action pair $(s,a).$ Then, \cref{ass:one_sided_compatibility} holds on $\Theta=\R^{\abs{\Sset}\abs{\Aset}}$ with $c_0=1$ and $\delta=0$, \cref{ass:exploratory_conditioning} holds with $\mu_\beta=\underline d\,\underline\beta$, \cref{ass:score_moments} holds with $G=R=\sqrt2$, $L_\psi=1/2$, and $\Dpot(\theta_0)\le\log\abs{\Aset}$.
\end{corollary}
\begin{proof}
    The logits are the parameters themselves, so $Df_\theta$ is the identity and the hypothesis of \cref{lem:exact_fit} holds with $\lambda_f=1$, because $\Lambda^2=\Lambda$. The weights satisfy $\sigma_\theta(s,a)=d^{\pi_\theta}(s)\beta_\theta(a\mid s)\ge\underline d\,\underline\beta$. \cref{lem:exact_fit}(i) and (ii), applied at every $\theta$, give the first two claims.

    For the score bound, let $e_{s,a}$ denote the standard basis vectors and write $\pi=\pi_\theta(\cdot\mid s)$. The score is $\psi_\theta(s,a)=e_{s,a}-\sum_b\pi_be_{s,b}$, so
    \[
        \norm{\psi_\theta(s,a)}^2=(1-\pi_a)^2+\sum_{b\ne a}\pi_b^2\le(1-\pi_a)^2+\Big(\sum_{b\ne a}\pi_b\Big)^2=2(1-\pi_a)^2\le2 .
    \]
    For the Lipschitz constant, the Jacobian of $\psi_\theta(s,a)$ with respect to the block $(\theta_{s,b})_b$ is $-(\textnormal{diag}(\pi)-\pi\pi^\top)$, and it vanishes on the blocks of other states. The matrix $\textnormal{diag}(\pi)-\pi\pi^\top$ is the covariance matrix of the indicator vector of an action drawn from $\pi$, so it is positive semidefinite. For a unit vector $v$, $v^\top(\textnormal{diag}(\pi)-\pi\pi^\top)v$ is the variance of $v_a$ with $a\sim\pi$. This random variable takes values in an interval of length $\max_bv_b-\min_bv_b\le\sqrt2$, because $(v_b-v_{b'})^2\le2(v_b^2+v_{b'}^2)\le2$. A random variable in an interval of length $\ell$ has variance at most $\ell^2/4$, so the operator norm is at most $1/2$, and the mean value theorem along segments gives a pointwise Lipschitz bound with $L_\psi=1/2$. \cref{rem:bounded_scores} then gives \cref{ass:score_moments} with $G=R=\sqrt2$. Finally, $\pi_{\theta_0}(\cdot\mid s)$ is uniform, and the Kullback--Leibler divergence of any distribution on $\Aset$ from the uniform distribution equals $\log\abs{\Aset}$ minus its entropy, which is at most $\log\abs{\Aset}$. Averaging over $d^{\pib}$ gives $\Dpot(\theta_0)\le\log\abs{\Aset}$.
\end{proof}

For discounted reward, $d^{\pi_\theta}_\gamma(s)\ge(1-\gamma)\rho(s)$, so $\underline d=(1-\gamma)\min_s\rho(s)$ works whenever $\rho$ has full support. The second application is a two-layer tanh policy in which all weights are trained. Each state $s$ has an input $x_s\in\R^{d_x}$ with $\norm{x_s}\le1$. For width $m\ge\abs{\Sset}$, the parameters are $\theta=(U,W)$ with $U\in\R^{m\times d_x}$ and $W\in\R^{\abs{\Aset}\times m}$, whose rows are $W_a^\top$, and the logits are
\begin{equation}\label{eq:neural_logits}
    f_\theta(s,a)=\frac{1}{\sqrt m}W_a^\top\tanh(Ux_s),
\end{equation}
with $\tanh$ applied entrywise. Let $\Upsilon_U\in\R^{\abs{\Sset}\times m}$ be the feature matrix whose row for state $s$ is $\tanh(Ux_s)^\top/\sqrt m$. 

The next theorem verifies both conditions on a ball around the initialization and gives a width for which \cref{alg:exploratory_npg} stays in the ball.
\begin{theorem}[\textbf{Two-Layer Tanh Policies}]\label{thm:neural_actor}
    Initialize at $\theta_0=(U_0,0)$ with $\Upsilon_{U_0}\Upsilon_{U_0}^\top\succeq\lambda_{\textnormal{net}}I$ for some $\lambda_{\textnormal{net}}>0$. Let 
    \[
        \varrho_{\textnormal{net}}=\min\{1,\sqrt{\lambda_{\textnormal{net}}}/(2\sqrt{\abs{\Sset}})\} \quad \text{and} \quad \Theta_{\textnormal{net}}=\{(U,W):\norm{U-U_0}_F^2+\norm{W}_F^2\le\varrho_{\textnormal{net}}^2m\}.
    \]
    Further suppose that $d^{\pi_\theta}(s)\ge\underline d>0$ and $\beta_\theta(a\mid s)\ge\underline\beta>0$ for every state $s$, action $a$, and $\theta\in\Theta_{\textnormal{net}}$.
    \begin{enumerate}[label=(\roman*)]
        \item On $\Theta_{\textnormal{net}}$, \cref{ass:one_sided_compatibility} holds with $c_0=1$ and $\delta=0$ for every comparator, and \cref{ass:exploratory_conditioning} holds with $\mu_\beta=\lambda_{\textnormal{net}}\underline d\,\underline\beta/4$.
        \item On $\Theta_{\textnormal{net}}$ the score satisfies $\norm{\psi_\theta(s,a)}\le2$ and is $5$-Lipschitz in $\theta$ at every pair, so \cref{ass:score_moments} holds with $G=R=2$ and $L_\psi=5$, and $\Dpot(\theta_0)\le\log\abs{\Aset}$ for every comparator.
        \item Run \cref{alg:exploratory_npg} with the parameters of \cref{thm:main_algorithm} for these constants and, for average reward, suppose \cref{ass:mixing} holds on $\Theta_{\textnormal{net}}$. Let $C_H=2R_{\max}/(1-\gamma)$ for discounted reward and $C_H=2HR_{\max}$ for average reward. If $m\ge8\alpha_0^2KN\eta C_H^2/(15\varrho_{\textnormal{net}}^2)$, then $\theta_0,\ldots,\theta_K\in\Theta_{\textnormal{net}}$ on every sample path, and the conclusion of \cref{thm:main_algorithm} holds with $c_0=1$, $\delta=0$ and $D_0=\log\abs{\Aset}$.
    \end{enumerate}
\end{theorem}
The proof is in Appendix~\ref{app:neural_actor}.

For fixed $\lambda_{\textnormal{net}}$ and problem constants, $N\eta C_H^2=O(\ell_K)$ for discounted reward and $O(\ell_K^3)$ for average reward, so widths of order $K\log K$ and $K\log^3K$ suffice. When the width grows with $K$, the constants $\lambda_{\textnormal{net}}$, $\underline d$ and $\underline\beta$ must hold uniformly in the width and in $K$, and so must $C_{\textnormal{mix}}$ and $\zeta$ for average reward. The width grows with the number of updates because the proof keeps every iterate in a ball on which the features stay close to their initial values. The initialization condition holds with high probability for random input weights, as the following remark shows.
\begin{remark}[Initialization]\label{rem:initialization}
    Let the rows $U_{0,1},\ldots,U_{0,m}$ of $U_0$ be drawn independently from a common distribution, let $h_j=(\tanh(U_{0,j}^\top x_s))_{s\in\Sset}$, and suppose $\Sigma_h=\E[h_1h_1^\top]\succeq2\lambda_{\textnormal{net}}I$. Each entry of $\Upsilon_{U_0}\Upsilon_{U_0}^\top=m^{-1}\sum_{j}h_jh_j^\top$ is an average of $m$ independent terms in $[-1,1]$. By Hoeffding's inequality and a union bound over the $\abs{\Sset}^2$ entries, with probability at least $1-2\abs{\Sset}^2\exp(-m\lambda_{\textnormal{net}}^2/(2\abs{\Sset}^2))$ every entry is within $\lambda_{\textnormal{net}}/\abs{\Sset}$ of the corresponding entry of $\Sigma_h$. On this event the operator norm of the difference is at most its Frobenius norm, which is at most $\lambda_{\textnormal{net}}$, so $\Upsilon_{U_0}\Upsilon_{U_0}^\top\succeq\lambda_{\textnormal{net}}I$.
\end{remark}

\subsection{Linear MDPs with Simplex-Valued Features}
\label{subsec:examples_controlled}

Linear MDPs whose features take values in the probability simplex give exact fits on general state spaces. Let $\phi:\Sset\times\Aset\to\R^d$ take values in the probability simplex, let $P_1,\ldots,P_d$ be probability measures on $\Sset$, and let $r_1,\ldots,r_d\in[0,R_{\max}]$. The model is given by
\begin{equation}\label{eq:linear_mixture}
    P(\cdot\mid s,a)=\sum_{j=1}^d\phi_j(s,a)P_j,
    \qquad
    r(s,a)=\sum_{j=1}^d\phi_j(s,a)r_j.
\end{equation}
A reference probability $\rho_{\textnormal{ref}}$ on $\Sset$ satisfies $\ell_-\rho_{\textnormal{ref}}\le P_j\le\ell_+\rho_{\textnormal{ref}}$ as measures for every $j$, with $0<\ell_-\le1\le\ell_+$. The exploratory density $\beta(\cdot\mid s)$ is strictly positive with respect to $\varpi$ and does not depend on $\theta$, and the policy is $\pi_\theta(da\mid s)\propto\exp(\theta^\top\phi(s,a))\,\beta(da\mid s)$. Let $\chi=\gamma$ for discounted reward and $\chi=1$ for average reward, let $m_\chi=(1-\chi)\rho+\chi\rho_{\textnormal{ref}}$, and let $C_\phi=\E_{s\sim m_\chi}\Cov_{a\sim\beta(\cdot\mid s)}(\phi(s,a))$. Suppose $C_\phi\ne0$, and let $\lambda_\phi$ be its smallest positive eigenvalue. 

The following proposition shows that the exploratory fit is exact and well conditioned under the abovementioned model.
\begin{proposition}\label{prop:linear_mixture}
    Consider the linear MDP in \eqref{eq:linear_mixture} with the policy class and coverage conditions specified above. The following statements hold on $\Theta=\R^d$.
    \begin{enumerate}[label=(\roman*)]
        \item
        The advantage admits the representation
        \[
            A^{\pi_\theta}=\psi_\theta^\top\vartheta_\theta,
            \qquad
            \vartheta_{\theta,j}=r_j+\chi\int V^{\pi_\theta}\,dP_j.
        \]
        Consequently, \cref{ass:one_sided_compatibility} holds with $c_0=1$ and $\delta=0$ for every comparator $\pib$ with $\Dpot(\theta_0)<\infty$.
        \item \Cref{ass:exploratory_conditioning} holds with $\mu_\beta=\ell_-\lambda_\phi$.
        \item
        For every $(s,a)$, the map $\theta\mapsto\psi_\theta(s,a)$ is $1/2$-Lipschitz and satisfies $\norm{\psi_\theta(s,a)}\le\sqrt{2}$. Thus \cref{ass:score_moments} holds with $G=R=\sqrt{2}$ and $L_\psi=1/2$.
        \item 
        Let $\varpi$ be Lebesgue measure on $\Aset\subseteq\R^{d_\Aset}$. Let $\pi^*$ choose action $a^*(s)$ at state $s$. Define $\Aset_\epsilon(s)$ and $\pib_\epsilon$ as in \cref{subsec:smoothed_comparators}. Suppose $\phi(s,\cdot)$ is $L_\phi$-Lipschitz for every $s$ and that there exist $\bar\epsilon_a,c_\Aset,b_0>0$ such that, for every $s$, action $a\in\Aset_{\bar\epsilon_a}(s),$ and $0<\epsilon\le\bar\epsilon_a:$
        \[
            \varpi(\Aset_\epsilon(s))
            \ge c_\Aset\epsilon^{d_\Aset}
            \quad \text{and} \quad
            \beta(a\mid s)
            \ge b_0.
        \]
        Then \cref{ass:one_sided_compatibility} holds for $\pib=\pi^*$ with $c_0=1$ and $\delta^*=0$, and \cref{ass:action_lipschitz} holds with $L_a=L_\phi$. 
    \end{enumerate}
\end{proposition}
The proof is given in Appendix~\ref{app:linear_mixture}.

\section{Experiments}
\label{sec:experiments}

We test the exploratory update on two two-state MDPs with a poor local maximum. \cref{subsec:experiments_batch} compares batch versions of standard and exploratory NPG, and \cref{subsec:experiments_algorithm} runs \cref{alg:exploratory_npg} itself.

\subsection{A Two-State Problem and Batch Experiments}
\label{subsec:experiments_batch}

The experiment tests whether drawing the regression actions from an exploratory policy lets NPG leave a suboptimal local maximum at which the on-policy fit vanishes. The MDP has states $s_1,s_2$ and actions $a_1,a_2,a_3$. The initial state and every next state are uniform on $\{s_1,s_2\}$, independently of the current state and action. The mean rewards are $r(s_1,\cdot)=(0,0,5)$ and $r(s_2,\cdot)=(1,0,1)$. The policy is a softmax with the shared scalar parameter $\theta$ and logits
\begin{equation}\label{eq:experiment_logits}
    z(s_1)=(0,0,\theta-2+\log2),
    \qquad
    z(s_2)=(-2\theta,2,2\theta).
\end{equation}
The state distribution is uniform under every policy, so both criteria share the normalized objective
\begin{equation}\label{eq:experiment_objective}
    \bar J(\theta)=(1-\gamma)J_\gamma(\theta)=J_{\av}(\theta)
    =\tfrac12\big(5\pi_\theta(a_3\mid s_1)+\pi_\theta(a_1\mid s_2)+\pi_\theta(a_3\mid s_2)\big),
\end{equation}
whose supremum $\bar J^*=3$ is approached as $\theta\to\infty$. The function $\bar J$ has a local maximum at $\theta_{\textnormal{loc}}\approx-3.064$ with $\bar J(\theta_{\textnormal{loc}})\approx0.508$ and a local minimum at $\theta\approx-0.541$ with $\bar J\approx0.337$. The initialization $\theta_0=-1$, with $\bar J(\theta_0)\approx0.371$, lies on the side of the valley from which exact gradient ascent converges to $\theta_{\textnormal{loc}}$. Because transitions ignore the actions, both criteria give $A^{\pi_\theta}(s,a)=r(s,a)-\sum_{a'}\pi_\theta(a'\mid s)r(s,a')$. The exploratory policy is uniform and the comparator $\pib$ takes $a_3$ at both states, which is optimal. The score is the logit slope $\partial_\theta z(s)$ minus its mean under $\pi_\theta$, so it lies in $[-4,4]$. Its derivative is minus a variance of slopes in $[-2,2]$ and therefore lies in $[-4,0]$, and \cref{rem:bounded_scores} gives \cref{ass:score_moments} on $\R$ with $G=R=4$ and $L_\psi=4$. The potential $\Dpot(\theta_0)$ is finite. The next proposition verifies \cref{ass:one_sided_compatibility,ass:exploratory_conditioning} for this MDP.

\begin{proposition}\label{prop:experiment_certificate}
In this MDP the following hold for both criteria and every $\theta\in\R$.
\begin{enumerate}[label=(\roman*)]
\item $\Sigma_\beta(\theta)\ge13/9$ and $w^\beta_\theta\ge2/33$.
\item \cref{ass:one_sided_compatibility} holds on $\Theta=\R$ with $c_0=165/2$ and $\delta=0$.
\item If \cref{ass:one_sided_compatibility} holds on $\Theta=\R$ with $c_0=1$, then $\delta\ge15/7$.
\item The exact update $\theta_{k+1}=\theta_k+\alpha w^\beta_{\theta_k}$ with $\alpha>0$ satisfies $\theta_k\ge\theta_0+2\alpha k/33$, so $\bar J(\theta_k)\to3$. The on-policy coefficient $w^\pi_\theta$ vanishes at every stationary point of $\bar J$, in particular at $\theta_{\textnormal{loc}}$.
\end{enumerate}
\end{proposition}
The proof is given in Appendix~\ref{app:experiment_certificate}. 

With part (ii) and the constants above, \cref{thm:main_algorithm} applies to this MDP with $\delta=0$. Part (iii) shows that the scale $c_0$ is needed, since with $c_0=1$ the floor would be at least $15/7$ while the normalized gap is at most $3$. At $\theta_{\textnormal{loc}}$ the Fisher scalar is $F\approx0.0344>0$ and the on-policy coefficient is zero, while $\Sigma_\beta\approx3.435$ and $w^\beta_{\theta_{\textnormal{loc}}}\approx0.149$. The exploratory fit therefore changes the direction of the update, not only its preconditioning.

We compare standard NPG, which draws the regression actions from $\pi_\theta$, with exploratory NPG, which draws them uniformly. Both methods use the advantage and score of $\pi_\theta$ and the same scalar least-squares fit
\begin{equation}\label{eq:experimental_scalar_regression}
    \widehat w=\frac{\sum_{i=1}^B\widehat A(s_i,a_i)\,\psi_\theta(s_i,a_i)}{\sum_{i=1}^B\psi_\theta(s_i,a_i)^2},
    \qquad
    \theta\gets\theta+0.1\,\widehat w,
\end{equation}
with the update skipped when the denominator is zero, and neither uses importance weighting, entropy regularization, momentum or clipping. Each advantage estimate is the difference of two independent returns from the sampled state, one that starts with the sampled action and one that starts with an independent action from $\pi_\theta$. This protocol restarts two rollouts at a common state, whereas \cref{alg:exploratory_npg} uses one return with a randomized first action and restarts only for discounted reward. Both target the population fit $w^\beta_\theta$, but \eqref{eq:experimental_scalar_regression} is a different estimator, and \cref{thm:main_algorithm} does not cover it. For a fixed batch size its conditional moments are unbounded near $\theta=0$. With uniform probes, all $B$ pairs equal $(s_2,a_2)$ with probability $6^{-B}$, the score at this pair vanishes at $\theta=0$ by \eqref{eq:experiment_logits}, and the ratio then has conditional mean of order $1/\abs{\theta}$. \cref{subsec:experiments_algorithm} therefore reports runs of \cref{alg:exploratory_npg} separately. In this MDP both criteria share the state distribution and the centered targets, so the discounted and the average-reward runs are two sampling protocols for the same regression problem. We use $\theta_0\in\{-1,\theta_{\textnormal{loc}}\}$, batch sizes $B\in\{32,128,512,2048\}$, $30$ seeds per configuration and $500$ updates. Appendix~\ref{app:experiments} gives the sampling distributions, the rollout lengths, the evaluation protocol and the hitting times.

\begin{figure}[t]
    \centering
    \includegraphics[width=\linewidth]{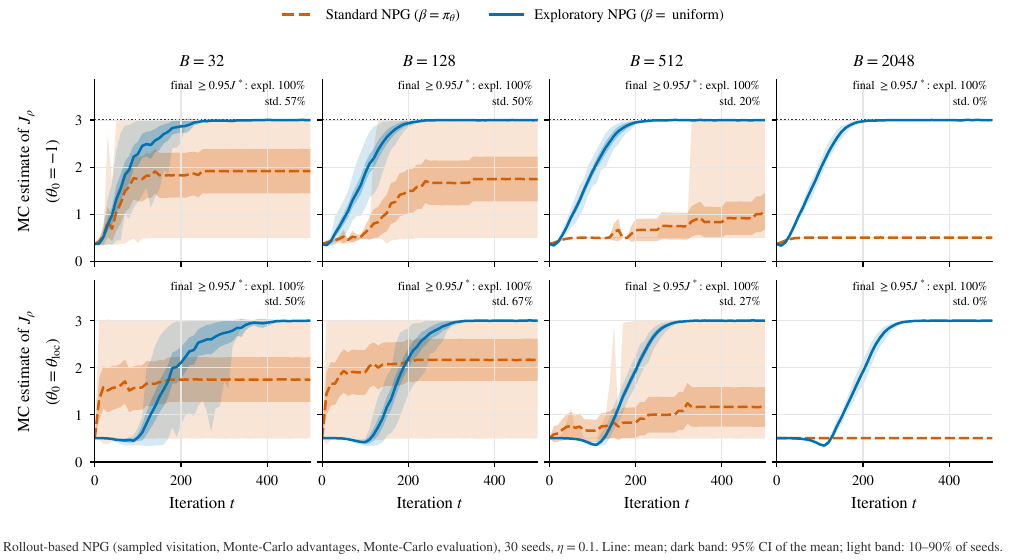}
    \caption{Discounted-reward learning curves ($\gamma=0.99$), measured
    by the normalized return $\bar J$. Rows correspond to
    $\theta_0=-1$ and $\theta_0=\theta_{\textnormal{loc}}$, and columns vary the
    batch size. Blue solid: exploratory NPG. Orange dashed: standard NPG.
    Lines show means over 30 seeds, dark bands are 95\% confidence
    intervals for the mean, and light bands show the 10th--90th
    percentiles across seeds. The dotted line marks $\bar J^*=3$. Annotations
    report the fraction of runs with final Monte Carlo performance at least
    $0.95\bar J^*$.}
    \label{fig:discounted_rollout_results}
\end{figure}

\begin{figure}[t]
    \centering
    \includegraphics[width=\linewidth]{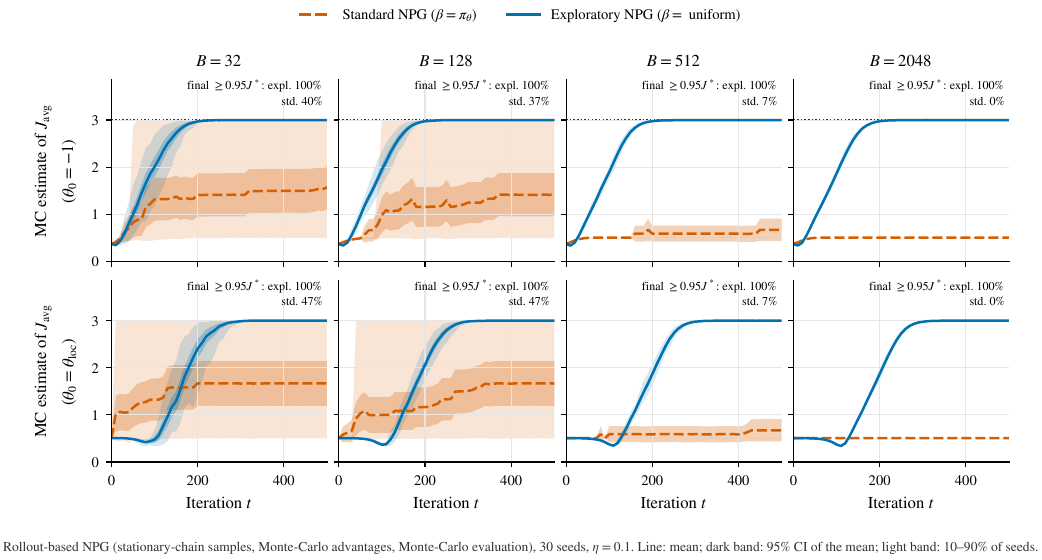}
    \caption{Average-reward learning curves, measured by $J_{\textnormal{av}}$.
    Initializations, batch sizes, methods, uncertainty bands, and
    success annotations follow \cref{fig:discounted_rollout_results}.}
    \label{fig:average_rollout_results}
\end{figure}

\begin{table}[t]
\centering
\caption{Runs out of 30 whose final Monte Carlo performance is at least $0.95\bar J^*=2.85$. The exploratory column applies to both initializations.}
\label{tab:experiment_success}
\small
\begin{tabular}{lrrrr}
\toprule
Criterion & $B$ & Standard, $\theta_0=-1$ & Standard, $\theta_0=\theta_{\textnormal{loc}}$ & Exploratory \\
\midrule
Discounted & 32 & 17 & 15 & 30 \\
 & 128 & 15 & 20 & 30 \\
 & 512 & 6 & 8 & 30 \\
 & 2048 & 0 & 0 & 30 \\
\midrule
Average & 32 & 12 & 14 & 30 \\
 & 128 & 11 & 14 & 30 \\
 & 512 & 2 & 2 & 30 \\
 & 2048 & 0 & 0 & 30 \\
\bottomrule
\end{tabular}
\end{table}

Exploratory NPG ends with performance at least $0.95\bar J^*$ in all $480$ runs across the two criteria, two initializations, four batch sizes and $30$ seeds (\cref{fig:discounted_rollout_results,fig:average_rollout_results} and \cref{tab:experiment_success}). Standard NPG has no successful run at $B=2048$ and stays near $\bar J=0.508$. From $\theta_{\textnormal{loc}}$, exploratory NPG first lowers the performance while it crosses the valley and then approaches $\bar J^*$, in line with part (iv) of \cref{prop:experiment_certificate} for the exact update. Standard NPG sometimes succeeds with small batches, and these successes were less frequent at the largest batch sizes. As the policy becomes deterministic the on-policy denominator in \eqref{eq:experimental_scalar_regression} becomes small, and some small-batch runs show very large parameter excursions followed by numerical freezing near $\bar J=3$ or $\bar J=0.5$. These successes are consistent with noise amplification when the empirical denominator is small, and they do not indicate a reliable escape. Under uniform exploration the population denominator stays above $13/9$ by \cref{prop:experiment_certificate}.

\subsection{Algorithm 1 and Action-Dependent Transitions}
\label{subsec:experiments_algorithm}

The batch runs above use the ratio \eqref{eq:experimental_scalar_regression} and report the last iterate. We also ran \cref{alg:exploratory_npg} itself and report the expected value of its uniformly sampled output, the quantity bounded in \cref{thm:main_algorithm}. To obtain an MDP in which the two criteria differ, we change only the transitions of the previous MDP to
\begin{equation}\label{eq:controlled_transitions}
    P(s_1\mid s,a)=\frac12+\tau\mathbf{1}\{a=a_3\},
    \qquad
    P(s_2\mid s,a)=1-P(s_1\mid s,a),
    \qquad
    \tau=\frac1{10},
\end{equation}
and keep the rewards, the logits \eqref{eq:experiment_logits}, the uniform initial distribution, the uniform exploratory policy and the comparator that takes $a_3$ at both states. Taking $a_3$ now also moves the chain towards the rewarding state $s_1$. Let $\chi=\gamma$ for discounted reward and $\chi=1$ for average reward, let $c=\chi\tau\in[0,1/10]$, and write $\bar\phi_1=\pi_\theta(a_3\mid s_1)$, $q_2=\pi_\theta(a_3\mid s_2)$ and $p_2=\pi_\theta(a_2\mid s_2)$. The next proposition shows that this MDP keeps a poor local maximum and satisfies both conditions.

\begin{proposition}\label{prop:controlled_certificate}
In the MDP with transitions \eqref{eq:controlled_transitions}, the following hold for both criteria and every $\theta\in\R$.
\begin{enumerate}[label=(\roman*)]
\item The normalized objective is $\bar J(\theta)=J(\theta)/\kappa=5\bar\phi_1d+(1-p_2)(1-d)$, where $d=(1/2+cq_2)/(1-c(\bar\phi_1-q_2))\in[1/2,1/2+c]$ is the mass of $s_1$ under $d^{\pi_\theta}$. The comparator is optimal, with normalized value $\bar J^*=3+4c$.
\item $\bar J$ has a local maximum $\theta_{\textnormal{loc}}\in(-4,-2)$ with $\bar J(\theta_{\textnormal{loc}})<1.1$.
\item $6/5\le\Sigma_\beta(\theta)\le11/3$ and $w^\beta_\theta\ge8/297$.
\item \cref{ass:one_sided_compatibility} holds on $\Theta=\R$ with $c_0=207$ and $\delta=0$.
\item The exact update $\theta_{k+1}=\theta_k+\alpha w^\beta_{\theta_k}$ with $\alpha>0$ satisfies $\theta_k\ge\theta_0+8\alpha k/297$, so $\bar J(\theta_k)\to3+4c$, while $w^\pi_{\theta_{\textnormal{loc}}}=0$.
\end{enumerate}
\end{proposition}

The proof is in Appendix~\ref{app:controlled_certificate}. Every transition probability is at least $2/5$, and the rows of the kernel share mass at least $9/10$, so \cref{ass:mixing} holds with $C_{\textnormal{mix}}=1$ and $\zeta=1/10$. The policy class is unchanged, so \cref{ass:score_moments} holds with $G=R=4$ and $L_\psi=4$, and \cref{thm:main_algorithm} applies with $\delta=0$ to both criteria. On a grid of parameters, the ratio of $\E_{\nub}[A^{\pi_\theta}]$ to $g_\theta w^\beta_\theta$ stays below $12$ for $\gamma\in\{1/2,9/10,99/100\}$ and for average reward, so the scale $207$ is conservative.

\cref{tab:alg1_runs} reports runs of \cref{alg:exploratory_npg} with $K=500$, $N=128$, $\eta=1/128=1/(8R^2)$ and the constant outer step $\alpha=0.1$ used above, with $100$ independent runs per row. With regression actions drawn from $\pi_\theta$, the same recursion estimates the on-policy coefficient, and the method is standard NPG. For the MDP of \cref{prop:experiment_certificate} we use $\gamma=0.99$ and $H=1$. There the rewards after the first step have the same conditional mean under both first actions, so $H=1$ already gives the exact centered target, and both criteria produce the same update law. For the MDP of \cref{prop:controlled_certificate} we use $\gamma=1/2$ with $H=10$, the return horizon of \cref{thm:main_algorithm}(i) for $K=500$, and average reward with $L=12$ and $H=6$, the burn-in and horizon of \cref{thm:main_algorithm}(ii) for $C_{\textnormal{mix}}=1$ and $\zeta=1/10$. The inner count $N=128$ is smaller than the conservative choice of \cref{thm:main_algorithm}. Values of $\bar J$ are computed exactly from the logged parameters.

\begin{table}[t]
    \centering
    \caption{Runs of \cref{alg:exploratory_npg}, $100$ per row. The column $\E\bar J(\theta_{\textnormal{out}})$ gives the mean over runs of $K^{-1}\sum_{k<K}\bar J(\theta_k)$ with its standard error, $\bar J(\theta_K)$ the mean final value, ``Success'' the number of runs with $\bar J(\theta_K)\ge0.95\bar J^*$, and ``Hit'' the median over runs of the first $k$ with $\bar J(\theta_k)\ge0.95\bar J^*$, with a dash when fewer than half of the runs reach this level. The local maximum $\theta_{\textnormal{loc}}$ is that of the respective objective.}
    \label{tab:alg1_runs}
    \small
    \setlength{\tabcolsep}{4pt}
    \begin{tabular}{llllccc}
        \toprule
        MDP and criterion & Probes & $\theta_0$ & $\E\bar J(\theta_{\textnormal{out}})$ & $\bar J(\theta_K)$ & Success & Hit\\
        \midrule
        \cref{prop:experiment_certificate}, & on-policy & $-1$ & $0.4886\ (0.0002)$ & $0.507$ & $0$ & ---\\
        both criteria, & on-policy & $\theta_{\textnormal{loc}}$ & $0.5078\ (<0.0001)$ & $0.508$ & $0$ & ---\\
        $\bar J^*=3$ & uniform & $-1$ & $2.4276\ (0.0028)$ & $3.000$ & $100$ & $184$\\
         & uniform & $\theta_{\textnormal{loc}}$ & $1.8998\ (0.0050)$ & $3.000$ & $100$ & $286.5$\\
        \midrule
        \cref{prop:controlled_certificate}, & on-policy & $-1$ & $0.4881\ (0.0002)$ & $0.506$ & $0$ & ---\\
        $\gamma=1/2$, & on-policy & $\theta_{\textnormal{loc}}$ & $0.5076\ (<0.0001)$ & $0.508$ & $0$ & ---\\
        $\bar J^*=3.2$ & uniform & $-1$ & $2.6293\ (0.0043)$ & $3.200$ & $100$ & $161$\\
         & uniform & $\theta_{\textnormal{loc}}$ & $2.0336\ (0.0083)$ & $3.200$ & $100$ & $269.5$\\
        \midrule
        \cref{prop:controlled_certificate}, & on-policy & $-1$ & $0.5065\ (0.0201)$ & $0.535$ & $1$ & ---\\
        average reward, & on-policy & $\theta_{\textnormal{loc}}$ & $0.5073\ (<0.0001)$ & $0.507$ & $0$ & ---\\
        $\bar J^*=3.4$ & uniform & $-1$ & $2.7897\ (0.0141)$ & $3.400$ & $100$ & $146.5$\\
         & uniform & $\theta_{\textnormal{loc}}$ & $2.0670\ (0.0265)$ & $3.400$ & $100$ & $277$\\
        \bottomrule
    \end{tabular}
\end{table}

Standard NPG reaches $0.95\bar J^*$ in $1$ of its $600$ runs, and its sampled output stays near the value of the local maximum. Exploratory NPG reaches $0.95\bar J^*$ in all $600$ of its runs, and the expected value of its sampled output lies between $1.90$ and $2.79$. The sampled output averages over all iterates, including the early ones near the initialization, so its value is below that of the last iterate.

\section{Conclusion}
\label{sec:conclusion}

If Fisher non-degeneracy and transferred compatibility hold at every parameter, then every policy in the class is nearly optimal, so guarantees built on these assumptions certify no improvement. Fitting the advantage with actions from an exploratory policy, and bounding only the signed error of this fit under a comparator policy, gives convergence guarantees for natural policy gradient that do not depend on the size of the gradient. Both conditions hold in examples ranging from a bandit to two-layer tanh policies, and on two small problems the exploratory method passes a local maximum at which natural policy gradient stalls.

\bibliographystyle{plainnat}
\bibliography{reference}

\clearpage
\appendix
\section{\texorpdfstring{Proofs for Section~\ref{sec:limitations}}{Proofs for the limitation results}}
\label{app:proofs}

\subsection{\texorpdfstring{Proof of \cref{cor:rl_assumption_limitation}}{Proof of the limitation of Fisher non-degeneracy and transferred compatibility}}
\label{app:rl_assumption_limitation}

We check the hypotheses of \cref{thm:weak_gradient_domination_limitation} for $f=J$. The mean rewards lie in $[0,R_{\max}]$. In the discounted setting this gives $0\le J_\gamma(\theta)\le\sum_{t\ge0}\gamma^tR_{\max}=R_{\max}/(1-\gamma)$. In the average-reward setting $J_{\av}(\theta)$ is a limit of averages of numbers in $[0,R_{\max}]$, so $0\le J_{\av}(\theta)\le R_{\max}$. In both settings
\begin{equation}\label{eq:objective_bounded}
    0\le J(\theta)\le\kappa R_{\max}
    \qquad\text{for all }\theta\in\R^d ,
\end{equation}
so $J$ is bounded below. It is differentiable by hypothesis. \cref{lem:weak_gradient_domination} states that \eqref{eq:general_weak_gradient_domination} holds for $f=J$ with
\begin{equation}\label{eq:corollary_constants}
    f^*=J^*,
    \qquad
    \epsilon_0=\kappa\sqrt{\epsilon_{\textnormal{bias}}},
    \qquad
    C=\frac{G}{\mu_F}.
\end{equation}
Conclusion \eqref{eq:uniform_suboptimality_bound} with these constants is \eqref{eq:uniform_rl_suboptimality}. The supremum $J^*$ is taken over all policies, and these include every $\pi_\theta$, so $J^*\ge\sup_\theta J(\theta)$. The additional hypothesis of \cref{thm:weak_gradient_domination_limitation} therefore holds, and \eqref{eq:objective_range_bound} with the constants \eqref{eq:corollary_constants} is \eqref{eq:rl_objective_range}.
\hfill$\square$

\section{Proofs for Section~\ref{sec:proposed_method}}

\subsection{Consequences of Assumption~\ref{ass:score_moments}}
\label{app:score_moments}

Assume part~(i) of \cref{ass:score_moments} and $\Dpot(\theta_0)<\infty$.
Fix $\theta,\theta'\in\Theta$ and write $h=\theta'-\theta$. Since $\Theta$
is convex, the segment $\theta+th$, $t\in[0,1]$, lies in $\Theta$.
Applying the fundamental theorem of calculus to the log policy density gives
\begin{equation*}
    \log\frac{\pi_{\theta'}(a\mid s)}{\pi_\theta(a\mid s)}
    =
    \int_0^1 \psi_{\theta+th}(s,a)^\top h\,dt .
\end{equation*}
By part~(i), $\int_0^1 \E_{\nub}\norm{\psi_{\theta+th}}\norm{h}\,dt
\le G\norm{h}$. Hence the log density ratio is integrable under $\nub$,
and Fubini's theorem applies.

We first show that $\Dpot$ is finite throughout $\Theta$. Since
$\Dpot(\theta_0)<\infty$, the comparator has a density $\bar p(\cdot\mid s)$
with respect to $\varpi$ for $d^{\pib}$-almost every state $s$. At each
such state, write $q=\bar p(\cdot\mid s)/\pi_{\theta_0}(\cdot\mid s)$.
The integral of the negative part of $\log q$ under $\pib(\cdot\mid s)$
is at most $1/e$, since
\begin{equation*}
    \int_{\{0<q<1\}} q\log(1/q)\,\pi_{\theta_0}(da\mid s)
    \le \frac{1}{e}.
\end{equation*}
Together with $\Dpot(\theta_0)<\infty$, this shows that
$\log(\bar p/\pi_{\theta_0})$ is integrable under $\nub$. The preceding
log density ratio bound, applied with $\theta=\theta_0$, then gives
integrability of
$\log(\bar p/\pi_{\theta'})
=\log(\bar p/\pi_{\theta_0})-\log(\pi_{\theta'}/\pi_{\theta_0})$.
Thus $\Dpot(\theta')<\infty$ for every $\theta'\in\Theta$.

We may therefore write
$\Dpot(\theta')-\Dpot(\theta)=\E_{\nub}[\log\pi_\theta-\log\pi_{\theta'}]$.
Using $g_\theta=\E_{\nub}[\psi_\theta]$ and the Lipschitz bound in
part~(i) gives
\begin{equation}\label{eq:potential_taylor}
    \begin{aligned}
        \big|\Dpot(\theta')-\Dpot(\theta)+g_\theta^\top h\big|
        &\le \int_0^1
        \E_{\nub}\norm{\psi_{\theta+th}-\psi_\theta}\,\norm{h}\,dt \\
        &\le \frac{L_\psi}{2}\norm{h}^2 .
    \end{aligned}
\end{equation}
The estimate identifies the gradient at every interior point of $\Theta$.
The bound on the comparator score holds throughout $\Theta$. Specifically,
\begin{equation}\label{eq:potential_gradient}
    \begin{aligned}
        \nabla\Dpot(\theta) &= -g_\theta
        && \text{for }\theta\in\operatorname{int}(\Theta), \\
        \norm{g_\theta} &\le \E_{\nub}\norm{\psi_\theta}\le G
        && \text{for }\theta\in\Theta .
    \end{aligned}
\end{equation}

Part~(ii) of \cref{ass:score_moments} imposes the fourth-moment condition
of \citet{bach2013nonstrongly} at each state. Fix $\theta\in\Theta$ and
$s\in\Sset$. Write $\E_s$ for expectation over $a\sim\beta_\theta(\cdot\mid s)$,
let $\psi=\psi_\theta(s,a)$, and set $\Sigma_s(\theta)=\E_s[\psi\psi^\top]$.
Taking the trace in part~(ii) and applying Jensen's inequality gives
\begin{equation*}
    \big(\E_s\norm{\psi}^2\big)^2
    \le \E_s\norm{\psi}^4
    \le R^2\,\E_s\norm{\psi}^2 .
\end{equation*}
It follows that $\E_s\norm{\psi}^2\le R^2$ and
$\E_s\norm{\psi}^4\le R^4$. Since $\Sigma_s(\theta)$ is positive
semidefinite, $\norm{\Sigma_s(\theta)}\le
\operatorname{tr}\Sigma_s(\theta)=\E_s\norm{\psi}^2$. Averaging over
$s\sim d^{\pi_\theta}$ gives the corresponding bound on $\Sigma_\beta(\theta)$.
Thus, for every $\theta\in\Theta$ and $s\in\Sset$,
\begin{equation}\label{eq:score_second_moment}
    \E_{a\sim\beta_\theta(\cdot\mid s)}\norm{\psi_\theta(s,a)}^2\le R^2,
    \qquad
    \E_{a\sim\beta_\theta(\cdot\mid s)}\norm{\psi_\theta(s,a)}^4\le R^4,
    \qquad
    \norm{\Sigma_\beta(\theta)}\le R^2 .
\end{equation}

\begin{remark}[Bounded Scores]\label{rem:bounded_scores}
    Suppose that $\norm{\psi_\theta(s,a)}\le G$ and $\norm{\psi_\theta(s,a)-\psi_{\theta'}(s,a)}\le L_\psi\norm{\theta-\theta'}$ for all $\theta,\theta'\in\Theta$ and all pairs $(s,a)$. Then \cref{ass:score_moments} holds with the same $G$ and $L_\psi$ and with $R=G$. Averaging the two bounds under the probability measure $\nub$ gives part (i). For part (ii), every vector $v$ satisfies $\norm{\psi_\theta}^2(\psi_\theta^\top v)^2\le G^2(\psi_\theta^\top v)^2$ at every pair, so $\norm{\psi_\theta}^2\psi_\theta\psi_\theta^\top\preceq G^2\psi_\theta\psi_\theta^\top$ pointwise, and averaging over $a\sim\beta_\theta(\cdot\mid s)$ gives part (ii) with $R=G$. The converse fails. Consider a Gaussian policy $\pi_\theta(\cdot\mid s)=\mathcal{N}(\theta^\top\phi(s),\sigma^2)$ with $\norm{\phi(s)}\le\phi_{\max}$, the exploratory policy $\beta_\theta(\cdot\mid s)=\mathcal{N}(\theta^\top\phi(s),\sigma_\beta^2)$, a bounded set $\Theta$, and a comparator whose actions have a finite first moment. With $u=a-\theta^\top\phi(s)$, the score is $\psi_\theta(s,a)=u\,\phi(s)/\sigma^2$, which is unbounded in $a$ whenever $\phi(s)\ne0$. Under $\beta_\theta(\cdot\mid s)$ we have $\E u^2=\sigma_\beta^2$ and $\E u^4=3\sigma_\beta^4$, so
    \[
        \E_{\beta_\theta(\cdot\mid s)}\big[\norm{\psi_\theta}^2\psi_\theta\psi_\theta^\top\big]
        =\frac{3\sigma_\beta^4\norm{\phi(s)}^2\phi(s)\phi(s)^\top}{\sigma^8}
        \preceq\frac{3\sigma_\beta^2\phi_{\max}^2}{\sigma^4}\cdot\frac{\sigma_\beta^2\phi(s)\phi(s)^\top}{\sigma^4}
        =\frac{3\sigma_\beta^2\phi_{\max}^2}{\sigma^4}\,\Sigma_s(\theta),
    \]
    which is part (ii) with $R^2=3\sigma_\beta^2\phi_{\max}^2/\sigma^4$. The identity $\psi_\theta-\psi_{\theta'}=-\phi\phi^\top(\theta-\theta')/\sigma^2$ gives the Lipschitz bound in part (i) with $L_\psi=\phi_{\max}^2/\sigma^2$, and $\E_{\nub}\norm{\psi_\theta}\le(\E_{\nub}\abs{a}+\norm{\theta}\phi_{\max})\phi_{\max}/\sigma^2$ is bounded on $\Theta$.
\end{remark}

\section{\texorpdfstring{Proofs for Section~\ref{sec:convergence_analysis}}{Proofs for the convergence analysis}}
\label{app:convergence}

\subsection{\texorpdfstring{Proof of \cref{thm:outer_iteration}}{Proof of the outer iteration bound}}
\label{app:outer_iteration}

The argument is adapted from the proof of \citet[Lemma~34]{agarwal2021theory}. Fix $k<K$. The points $\theta_k$ and $\theta_{k+1}=\theta_k+\alpha\widehat w_k$ lie in $\Theta$, so \eqref{eq:potential_taylor} with $\theta=\theta_k$ and $\theta'=\theta_{k+1}$ gives
\begin{equation}\label{eq:outer_descent}
    \Dpot(\theta_{k+1})
    \le
    \Dpot(\theta_k)-\alpha\inner{g_{\theta_k},\widehat w_k}+\frac{L_\psi\alpha^2}{2}\norm{\widehat w_k}^2 .
\end{equation}

Before taking expectations we check that every term is integrable. The potential is an average of Kullback--Leibler divergences and is therefore nonnegative. By \eqref{eq:potential_gradient}, $\norm{g_{\theta_k}}\le G$, so $\abs{\inner{g_{\theta_k},\widehat w_k}}\le G\norm{\widehat w_k}$, and each $b_k$ is integrable by hypothesis. The tower property and the hypothesis $\E_k\norm{\widehat w_k}^2\le M^2$ give $\E\norm{\widehat w_k}^2\le M^2$, and Jensen's inequality gives $\E\norm{\widehat w_k}\le M$. Taking expectations in \eqref{eq:outer_descent} therefore yields
\[
    \E[\Dpot(\theta_{k+1})]\le\E[\Dpot(\theta_k)]+\alpha GM+\frac{L_\psi\alpha^2M^2}{2}.
\]
Starting from $\Dpot(\theta_0)\le D_0$, induction on $k$ shows that $\E[\Dpot(\theta_k)]$ is finite for $0\le k\le K$. The gaps $J(\pib)-J(\theta_k)$ are bounded by \eqref{eq:objective_bounded} and are also integrable.

The iterate $\theta_k$ is determined by the history $\mathcal{F}_k$, so $\Dpot(\theta_k)$, $g_{\theta_k}$ and $w^\beta_{\theta_k}$ are $\mathcal{F}_k$-measurable. Taking $\E_k$ in \eqref{eq:outer_descent} and using $\E_k\norm{\widehat w_k}^2\le M^2$ for the last term, we obtain
\begin{equation}\label{eq:outer_conditional}
    \E_k[\Dpot(\theta_{k+1})]
    \le
    \Dpot(\theta_k)-\alpha\inner{g_{\theta_k},\E_k\widehat w_k}+\frac{L_\psi\alpha^2M^2}{2}.
\end{equation}
The definition of $b_k$ in \cref{thm:outer_iteration} gives
\begin{equation}\label{eq:outer_bias_split}
    \inner{g_{\theta_k},\E_k\widehat w_k}=\inner{g_{\theta_k},w_{\theta_k}^\beta}-b_k .
\end{equation}
Since $\theta_k\in\Theta$, \cref{lem:directional_optimality} applies at $\theta_k$. Rearranging \eqref{eq:directional_optimality} gives
\begin{equation}\label{eq:outer_directional}
    \inner{g_{\theta_k},w_{\theta_k}^\beta}\ge\frac{J(\pib)-J(\theta_k)-\kappa\delta}{c_0\kappa}.
\end{equation}
We insert \eqref{eq:outer_bias_split} into \eqref{eq:outer_conditional} and then bound $-\alpha\inner{g_{\theta_k},w^\beta_{\theta_k}}$ from above with \eqref{eq:outer_directional}. This yields
\begin{equation}\label{eq:outer_gap_step}
    \E_k[\Dpot(\theta_{k+1})]
    \le
    \Dpot(\theta_k)-\frac{\alpha}{c_0\kappa}\big(J(\pib)-J(\theta_k)\big)+\frac{\alpha\delta}{c_0}+\alpha b_k+\frac{L_\psi\alpha^2M^2}{2}.
\end{equation}
Multiplying \eqref{eq:outer_gap_step} by $c_0\kappa/\alpha>0$ and moving the gap to the left side gives
\begin{equation}\label{eq:outer_rearranged}
    J(\pib)-J(\theta_k)
    \le
    \kappa\delta+\frac{c_0\kappa}{\alpha}\big(\Dpot(\theta_k)-\E_k[\Dpot(\theta_{k+1})]\big)+c_0\kappa b_k+\frac{c_0\kappa L_\psi\alpha M^2}{2}.
\end{equation}

Taking total expectations in \eqref{eq:outer_rearranged}, with $\E[\E_k[\Dpot(\theta_{k+1})]]=\E[\Dpot(\theta_{k+1})]$, and summing over $k=0,\ldots,K-1$ gives
\begin{equation}\label{eq:outer_sum}
    \sum_{k=0}^{K-1}\E\big[J(\pib)-J(\theta_k)\big]
    \le
    K\kappa\delta+\frac{c_0\kappa}{\alpha}\big(\Dpot(\theta_0)-\E[\Dpot(\theta_K)]\big)+c_0\kappa\sum_{k=0}^{K-1}\E[b_k]+\frac{Kc_0\kappa L_\psi\alpha M^2}{2},
\end{equation}
because the potential terms telescope. The potential is nonnegative and $\Dpot(\theta_0)\le D_0$, so the second term on the right is at most $c_0\kappa D_0/\alpha$. Dividing \eqref{eq:outer_sum} by $K$ gives \eqref{eq:exploratory_global_convergence}.

For the output, $J(\pib)-J(\theta_{\textnormal{out}})=\sum_{k=0}^{K-1}\mathbf{1}\{k_{\textnormal{out}}=k\}\big(J(\pib)-J(\theta_k)\big)$. The index $k_{\textnormal{out}}$ is independent of the iterates and takes each value with probability $1/K$, so
\[
    \E\big[J(\pib)-J(\theta_{\textnormal{out}})\big]
    =\sum_{k=0}^{K-1}\frac1K\,\E\big[J(\pib)-J(\theta_k)\big],
\]
which is the left side of \eqref{eq:exploratory_global_convergence}.
\hfill$\square$

\subsection{Bias and Mean-Square Error of a Stochastic Linear Recursion}
\label{app:linear_recursion}

Both parts of \cref{thm:main_algorithm} estimate $w^\beta_{\theta_k}$ with the recursion \eqref{eq:exploratory_inner_update}. The next lemma bounds the bias and the mean-square error of such a recursion when the samples satisfy the fourth-moment condition of \citet{bach2013nonstrongly}, their conditional law may differ from the population law, and their score may leave the range of the population matrix. The last case occurs when a burn-in starts at a transient state. The lemma is of the same type as \citet[Lemma~7]{naskar2026hierarchical}, whose hypotheses exclude scores outside the range of the population matrix. In the lemma, $\Sigma$ and $b$ may depend on $\mathcal{H}_0$, in which case all statements hold conditionally on $\mathcal{H}_0$, and the conditional second moments of $\psi_j$ are assumed finite.

\begin{lemma}\label{lem:linear_recursion}
Let $\Sigma\in\R^{d\times d}$ be symmetric positive semidefinite with $\norm{\Sigma}\le R^2$, and let every positive eigenvalue of $\Sigma$ be at least $\mu\in(0,R^2]$. Let $P_\Sigma$ be the orthogonal projection onto $\range\Sigma$ and $P_\perp=I-P_\Sigma$. Let $b$ lie in $\range\Sigma$, and let $w^*=\Sigma^\dagger b$ satisfy $\norm{w^*}\le\bar w$ and $(w^*)^\top\Sigma w^*\le\bar a^2$. Let $(\mathcal{H}_j)_{j\ge0}$ be a filtration, and let $\psi_j\in\R^d$ and $c_j\in\R$ be $\mathcal{H}_{j+1}$-measurable with $\abs{c_j}\le\bar c$ almost surely. Suppose that for $0\le j<N$, almost surely,
\begin{equation}\label{eq:recursion_moment}
    \E\big[\norm{\psi_j}^2\psi_j\psi_j^\top\mid\mathcal{H}_j\big]\preceq R^2\,\E\big[\psi_j\psi_j^\top\mid\mathcal{H}_j\big]
\end{equation}
and
\begin{equation}\label{eq:recursion_bias_inputs}
\begin{gathered}
    \norm{\E[\psi_j\psi_j^\top\mid\mathcal{H}_j]-\Sigma}\le\Delta_\Sigma,
    \qquad
    \norm{\E[c_j\psi_j\mid\mathcal{H}_j]-b}\le\Delta_b,\\
    \E\big[\norm{P_\perp\psi_j}^2\mid\mathcal{H}_j\big]\le R^2\Delta_\perp,
    \qquad
    \E\big[\norm{P_\perp\psi_j}^2\norm{\psi_j}^2\mid\mathcal{H}_j\big]\le R^4\Delta_\perp,
\end{gathered}
\end{equation}
with $\Delta_\Sigma\le\mu/4$. Let $0<\eta\le1/(8R^2)$, $w_0=0$ and
\begin{equation}\label{eq:generic_recursion}
    w_{j+1}=w_j+\eta\,\psi_j\big(c_j-\psi_j^\top w_j\big).
\end{equation}
Define $\bar q=\Delta_b+\Delta_\Sigma\bar w$, $\bar v=R\big(\bar c+(\bar a^2+\Delta_\Sigma\bar w^2)^{1/2}\big)$ and $W_\perp=N\eta R\bar c\,\big(2\Delta_\perp(1+3R^2N\eta)\big)^{1/2}$. If $\Delta_\perp=0$, let $\eta_\perp=\eta$ and $D_{\textnormal{err}}=16\bar q^2/(5\mu^2)+2\eta\bar v^2/\mu$. If $\Delta_\perp>0$, let $\eta_\perp=\eta/2$ and $D_{\textnormal{err}}=10\bar q^2/\mu^2+6\eta\bar v^2/\mu+6R^4\Delta_\perp W_\perp^2/\mu^2$. Let $\bar\varepsilon=(\bar w^2+D_{\textnormal{err}})^{1/2}$. With $\E_0$ the conditional expectation given $\mathcal{H}_0$,
\begin{align}
    \norm{\E_0w_N-w^*}
    &\le
    (1-\eta\mu)^N\bar w+\frac{\Delta_\Sigma\bar\varepsilon+\bar q+R^2\Delta_\perp^{1/2}W_\perp}{\mu}+W_\perp,
    \label{eq:recursion_bias}\\
    \E_0\norm{w_N-w^*}^2
    &\le
    (1-\eta_\perp\mu)^N\bar w^2+D_{\textnormal{err}}+W_\perp^2 .
    \label{eq:recursion_mse}
\end{align}
\end{lemma}

\begin{proof}
The update \eqref{eq:generic_recursion} builds $w_{j+1}$ from $w_j$, $\psi_j$ and $c_j$, which are $\mathcal{H}_{j+1}$-measurable, so induction from $w_0=0$ shows that $w_j$ is $\mathcal{H}_j$-measurable. Since $\Sigma$ is symmetric, $\range\Sigma$ is invariant under $\Sigma$, so $P_\Sigma\Sigma=\Sigma P_\Sigma=\Sigma$. The vectors $b$ and $w^*$ lie in $\range\Sigma$, so $P_\Sigma b=b$ and $P_\Sigma w^*=w^*$. Since $\Sigma\Sigma^\dagger$ is the projection onto $\range\Sigma$,
\begin{equation}\label{eq:recursion_normal_equation}
    \Sigma w^*=\Sigma\Sigma^\dagger b=b .
\end{equation}
Taking the trace in \eqref{eq:recursion_moment} gives $\E[\norm{\psi_j}^4\mid\mathcal{H}_j]\le R^2\E[\norm{\psi_j}^2\mid\mathcal{H}_j]$, and the conditional Jensen inequality bounds the left side from below by $\E[\norm{\psi_j}^2\mid\mathcal{H}_j]^2$. Hence
\begin{equation}\label{eq:recursion_second_moment}
    \E\big[\norm{\psi_j}^2\mid\mathcal{H}_j\big]\le R^2,
    \qquad
    \norm{\E[\psi_j\psi_j^\top\mid\mathcal{H}_j]}\le R^2 .
\end{equation}

We split the iterate along $\range\Sigma$ and its orthogonal complement $\ker\Sigma$. Let $\varepsilon_j=P_\Sigma w_j-w^*$ and $w_j^\perp=P_\perp w_j$. Both are $\mathcal{H}_j$-measurable, and $\varepsilon_j$ lies in $\range\Sigma$. Let $\tilde X_j=P_\Sigma\psi_j\psi_j^\top P_\Sigma$ and $\xi_j=c_jP\psi_j-\tilde X_jw^*$. Since $\psi_j^\top P_\Sigma w_j=(P_\Sigma\psi_j)^\top(\varepsilon_j+w^*)$ and $\psi_j^\top P_\perp w_j=(P_\perp\psi_j)^\top w^\perp_j$, applying $P_\perp$ and $P_\Sigma$ to \eqref{eq:generic_recursion} gives
\begin{align}
    w^\perp_{j+1}&=w^\perp_j+\eta\,P_\perp\psi_j\big(c_j-\psi_j^\top w_j\big),
    \label{eq:kernel_recursion}\\
    \varepsilon_{j+1}&=\varepsilon_j+\eta\big(\xi_j-\tilde X_j\varepsilon_j\big)+e^\perp_j,
    \qquad
    e^\perp_j=-\eta\,P_\Sigma\psi_j(P_\perp\psi_j)^\top w^\perp_j .
    \label{eq:error_recursion}
\end{align}
The term $e^\perp_j$ vanishes unless $\psi_j$ leaves $\range\Sigma$.

To bound the second moment of the iterate, write $y_j=\psi_j^\top w_j$. Expanding the square of \eqref{eq:generic_recursion} gives
\[
    \norm{w_{j+1}}^2=\norm{w_j}^2-2\eta y_j^2+2\eta c_jy_j+\eta^2\norm{\psi_j}^2(c_j-y_j)^2 .
\]
We bound $2\eta c_jy_j\le\eta y_j^2/2+2\eta c_j^2$ and $(c_j-y_j)^2\le2c_j^2+2y_j^2$. Conditionally on $\mathcal{H}_j$, \eqref{eq:recursion_moment} gives $\E[\norm{\psi_j}^2y_j^2\mid\mathcal{H}_j]\le R^2\E[y_j^2\mid\mathcal{H}_j]$, and \eqref{eq:recursion_second_moment} gives $\E[\norm{\psi_j}^2c_j^2\mid\mathcal{H}_j]\le R^2\bar c^2$. Hence
\[
    \E\big[\norm{w_{j+1}}^2\mid\mathcal{H}_j\big]
    \le
    \norm{w_j}^2-\Big(\frac{3\eta}{2}-2\eta^2R^2\Big)\E\big[y_j^2\mid\mathcal{H}_j\big]+2\eta\bar c^2+2\eta^2R^2\bar c^2 .
\]
The step size satisfies $\eta R^2\le1/8$, so the coefficient of $\E[y_j^2\mid\mathcal{H}_j]$ is negative and $2\eta^2R^2\bar c^2\le\eta\bar c^2$. Taking $\E_0$ and summing from $w_0=0$ gives
\begin{equation}\label{eq:iterate_second_moment}
    \E_0\norm{w_j}^2\le3j\eta\bar c^2
    \qquad\text{for }0\le j\le N .
\end{equation}

To show that the kernel part is of order $\Delta_\perp^{1/2}$, fix $i<N$. Conditionally on $\mathcal{H}_i$, the inequality $(c_i-y_i)^2\le2c_i^2+2\norm{\psi_i}^2\norm{w_i}^2$ and \eqref{eq:recursion_bias_inputs} give
\[
    \E\big[\norm{P_\perp\psi_i}^2(c_i-y_i)^2\mid\mathcal{H}_i\big]
    \le2\bar c^2R^2\Delta_\perp+2R^4\Delta_\perp\norm{w_i}^2 .
\]
Taking $\E_0$ and using \eqref{eq:iterate_second_moment} bounds the left side by $2R^2\Delta_\perp\bar c^2(1+3R^2N\eta)$. By \eqref{eq:kernel_recursion} and $w_0^\perp=0$, $w_j^\perp=\eta\sum_{i<j}P_\perp\psi_i(c_i-y_i)$. Minkowski's inequality in $L^2(\E_0)$ therefore gives
\begin{equation}\label{eq:kernel_bound}
    \big(\E_0\norm{w^\perp_j}^2\big)^{1/2}
    \le\eta\sum_{i<j}\big(\E_0\big[\norm{P_\perp\psi_i}^2(c_i-y_i)^2\big]\big)^{1/2}
    \le W_\perp
    \qquad\text{for }0\le j\le N .
\end{equation}

The following conditional moments enter \eqref{eq:error_recursion}. Using $P_\Sigma\Sigma P_\Sigma=\Sigma$, $P_\Sigma b=b$ and $P_\Sigma\Sigma P_\Sigma w^*=b$ from \eqref{eq:recursion_normal_equation},
\begin{align*}
    \E[\tilde X_j\mid\mathcal{H}_j]-\Sigma&=P_\Sigma\big(\E[\psi_j\psi_j^\top\mid\mathcal{H}_j]-\Sigma\big)P_\Sigma,\\
    \E[\xi_j\mid\mathcal{H}_j]&=P_\Sigma\big(\E[c_j\psi_j\mid\mathcal{H}_j]-b\big)-P_\Sigma\big(\E[\psi_j\psi_j^\top\mid\mathcal{H}_j]-\Sigma\big)P_\Sigma w^* .
\end{align*}
The projection has norm at most one, so \eqref{eq:recursion_bias_inputs} gives
\begin{equation}\label{eq:noise_mean}
    \norm{\E[\tilde X_j\mid\mathcal{H}_j]-\Sigma}\le\Delta_\Sigma,
    \qquad
    \norm{\E[\xi_j\mid\mathcal{H}_j]}\le\Delta_b+\Delta_\Sigma\bar w=\bar q .
\end{equation}
For the second moment of $\xi_j$, Minkowski's inequality, \eqref{eq:recursion_second_moment} and \eqref{eq:recursion_moment} give
\[
    \big(\E[\norm{\xi_j}^2\mid\mathcal{H}_j]\big)^{1/2}
    \le\bar cR+\big(\E[\norm{\psi_j}^2(\psi_j^\top w^*)^2\mid\mathcal{H}_j]\big)^{1/2}
    \le\bar cR+R\big((w^*)^\top\E[\psi_j\psi_j^\top\mid\mathcal{H}_j]w^*\big)^{1/2}.
\]
The last quadratic form is at most $(w^*)^\top\Sigma w^*+\Delta_\Sigma\norm{w^*}^2\le\bar a^2+\Delta_\Sigma\bar w^2$, so
\begin{equation}\label{eq:noise_bound}
    \E\big[\norm{\xi_j}^2\mid\mathcal{H}_j\big]\le\bar v^2 .
\end{equation}
For the curvature, $\varepsilon_j\in\range\Sigma$ gives $\psi_j^\top\varepsilon_j=(P_\Sigma\psi_j)^\top\varepsilon_j$, so $\varepsilon_j^\top\tilde X_j\varepsilon_j=(\psi_j^\top\varepsilon_j)^2$ and $\norm{\tilde X_j\varepsilon_j}^2\le\norm{\psi_j}^2(\psi_j^\top\varepsilon_j)^2$. By \eqref{eq:recursion_moment},
\begin{equation}\label{eq:curvature_moment}
    \E\big[\norm{\tilde X_j\varepsilon_j}^2\mid\mathcal{H}_j\big]\le R^2\,\varepsilon_j^\top\E[\tilde X_j\mid\mathcal{H}_j]\varepsilon_j ,
    \qquad
    \varepsilon_j^\top\E[\tilde X_j\mid\mathcal{H}_j]\varepsilon_j\ge(\mu-\Delta_\Sigma)\norm{\varepsilon_j}^2\ge\frac{3\mu}{4}\norm{\varepsilon_j}^2,
\end{equation}
where the second bound uses \eqref{eq:noise_mean} and $\varepsilon_j^\top\Sigma\varepsilon_j\ge\mu\norm{\varepsilon_j}^2$ on $\range\Sigma$. For the perturbation, \eqref{eq:recursion_bias_inputs} and the Cauchy--Schwarz inequality with \eqref{eq:recursion_second_moment} give
\begin{equation}\label{eq:perturbation_bound}
    \E\big[\norm{e^\perp_j}^2\mid\mathcal{H}_j\big]\le\eta^2R^4\Delta_\perp\norm{w^\perp_j}^2,
    \qquad
    \norm{\E[e^\perp_j\mid\mathcal{H}_j]}\le\eta\,\E\big[\norm{\psi_j}\norm{P_\perp\psi_j}\mid\mathcal{H}_j\big]\norm{w^\perp_j}\le\eta R^2\Delta_\perp^{1/2}\norm{w^\perp_j}.
\end{equation}

Let $\varepsilon'_j=\varepsilon_j+\eta(\xi_j-\tilde X_j\varepsilon_j)$, so that $\varepsilon_{j+1}=\varepsilon'_j+e^\perp_j$. Expanding the square,
\[
    \norm{\varepsilon'_j}^2=\norm{\varepsilon_j}^2+2\eta\inner{\varepsilon_j,\xi_j}-2\eta\,\varepsilon_j^\top\tilde X_j\varepsilon_j+\eta^2\norm{\xi_j-\tilde X_j\varepsilon_j}^2 .
\]
Conditionally on $\mathcal{H}_j$, the cross term has mean at most $2\eta\bar q\norm{\varepsilon_j}$ by \eqref{eq:noise_mean}. The last term is at most $2\eta^2\norm{\xi_j}^2+2\eta^2\norm{\tilde X_j\varepsilon_j}^2$, whose mean is at most $2\eta^2\bar v^2+2\eta^2R^2\varepsilon_j^\top\E[\tilde X_j\mid\mathcal{H}_j]\varepsilon_j$ by \eqref{eq:noise_bound} and \eqref{eq:curvature_moment}. Since $2\eta^2R^2\le\eta/4$, the curvature terms combine to at most $-\frac74\eta\,\varepsilon_j^\top\E[\tilde X_j\mid\mathcal{H}_j]\varepsilon_j\le-\frac{21}{16}\eta\mu\norm{\varepsilon_j}^2$ by \eqref{eq:curvature_moment}. The inequality $2xy\le\frac{5\mu}{16}x^2+\frac{16}{5\mu}y^2$ with $x=\norm{\varepsilon_j}$ and $y=\bar q$ then gives
\begin{equation}\label{eq:mse_step_main}
    \E\big[\norm{\varepsilon'_j}^2\mid\mathcal{H}_j\big]
    \le
    (1-\eta\mu)\norm{\varepsilon_j}^2+\frac{16\eta\bar q^2}{5\mu}+2\eta^2\bar v^2 .
\end{equation}
If $\Delta_\perp=0$, then $\E_0\norm{P_\perp\psi_j}^2=0$, so $P_\perp\psi_j=0$ almost surely, $w^\perp_j=0$ and $e^\perp_j=0$, and \eqref{eq:mse_step_main} bounds $\E[\norm{\varepsilon_{j+1}}^2\mid\mathcal{H}_j]$. If $\Delta_\perp>0$, we use $\norm{x+y}^2\le(1+a)\norm{x}^2+(1+1/a)\norm{y}^2$ with $a=\eta\mu/2$, together with $(1+a)(1-\eta\mu)\le1-\eta\mu/2$, $1+a\le3/2$ and $1+1/a\le3/(\eta\mu)$, which hold because $\eta\mu\le1/8$. With \eqref{eq:perturbation_bound} this gives
\[
    \E\big[\norm{\varepsilon_{j+1}}^2\mid\mathcal{H}_j\big]
    \le
    \Big(1-\frac{\eta\mu}{2}\Big)\norm{\varepsilon_j}^2+\frac{24\eta\bar q^2}{5\mu}+3\eta^2\bar v^2+\frac{3\eta R^4\Delta_\perp}{\mu}\norm{w_j^\perp}^2 .
\]
In both cases we take $\E_0$, bound $\E_0\norm{w^\perp_j}^2$ by \eqref{eq:kernel_bound}, and unroll from $\norm{\varepsilon_0}=\norm{w^*}\le\bar w$. Summing the geometric series $\sum_{i\ge0}(1-\eta_\perp\mu)^i=1/(\eta_\perp\mu)$ gives
\begin{equation}\label{eq:mse_bound}
    \E_0\norm{\varepsilon_j}^2\le(1-\eta_\perp\mu)^j\bar w^2+D_{\textnormal{err}}\le\bar\varepsilon^2
    \qquad\text{for }0\le j\le N,
\end{equation}
where the constants in $D_{\textnormal{err}}$ are rounded up.

Writing $\tilde X_j=\Sigma+(\tilde X_j-\Sigma)$ in \eqref{eq:error_recursion} and conditioning on $\mathcal{H}_j$ gives
\[
    \E[\varepsilon_{j+1}\mid\mathcal{H}_j]=(I-\eta\Sigma)\varepsilon_j+\eta\big(\Sigma-\E[\tilde X_j\mid\mathcal{H}_j]\big)\varepsilon_j+\eta\,\E[\xi_j\mid\mathcal{H}_j]+\E[e^\perp_j\mid\mathcal{H}_j].
\]
Let $\iota_j=\E_0\varepsilon_j$, which lies in $\range\Sigma$. On $\range\Sigma$ the eigenvalues of $\Sigma$ lie in $[\mu,R^2]$, so those of $I-\eta\Sigma$ lie in $[1-\eta R^2,1-\eta\mu]\subseteq[0,1-\eta\mu]$, and $\norm{(I-\eta\Sigma)\iota_j}\le(1-\eta\mu)\norm{\iota_j}$. Taking $\E_0$ and using \eqref{eq:noise_mean}, \eqref{eq:perturbation_bound}, \eqref{eq:kernel_bound}, \eqref{eq:mse_bound} and Jensen's inequality,
\[
    \norm{\iota_{j+1}}\le(1-\eta\mu)\norm{\iota_j}+\eta\big(\Delta_\Sigma\bar\varepsilon+\bar q+R^2\Delta_\perp^{1/2}W_\perp\big).
\]
Unrolling from $\norm{\iota_0}=\norm{w^*}\le\bar w$ and summing the geometric series gives
\begin{equation}\label{eq:comparison_bias}
    \norm{\iota_N}\le(1-\eta\mu)^N\bar w+\frac{\Delta_\Sigma\bar\varepsilon+\bar q+R^2\Delta_\perp^{1/2}W_\perp}{\mu}.
\end{equation}

Since $w_N-w^*=\varepsilon_N+w^\perp_N$ with $\varepsilon_N\in\range\Sigma$ and $w^\perp_N\in\ker\Sigma$, we have $\norm{\E_0w_N-w^*}\le\norm{\iota_N}+\E_0\norm{w^\perp_N}$, and \eqref{eq:comparison_bias}, Jensen's inequality and \eqref{eq:kernel_bound} give \eqref{eq:recursion_bias}. The two parts are orthogonal, so $\E_0\norm{w_N-w^*}^2=\E_0\norm{\varepsilon_N}^2+\E_0\norm{w^\perp_N}^2$, and \eqref{eq:mse_bound} with $j=N$ and \eqref{eq:kernel_bound} give \eqref{eq:recursion_mse}.
\end{proof}

\subsection{Conditional Moments and Bias of One Regression Block}
\label{app:regression_blocks}

The next lemma supplies the inputs \eqref{eq:recursion_bias_inputs} of \cref{lem:linear_recursion} for the samples of \cref{alg:exploratory_npg}.

\begin{lemma}\label{lem:regression_blocks}
Fix an outer iteration $k$ of \cref{alg:exploratory_npg} with $\theta=\theta_k\in\Theta$, and write $\pi=\pi_\theta$, $\beta=\beta_\theta$, $\Sigma=\Sigma_\beta(\theta)$ and $b=b_\beta(\theta)$. Let $P_\perp$ be the orthogonal projection onto $\ker\Sigma$. Let $\mathcal{H}_j$ be the history before block $j$, which contains $\mathcal{F}_k$, the iterate $w_j$ and the current state, and let $c_j=2\omega_jY_j$. Suppose part (ii) of \cref{ass:score_moments} and \cref{ass:exploratory_conditioning} hold. Then \eqref{eq:recursion_moment} holds for every $j$, and the following hold.
\begin{enumerate}[label=(\roman*)]
\item For discounted reward, let $\widehat A_H(s,a)=Q_H(s,a)-\int Q_H(s,a')\,\pi(da'\mid s)$ with $Q_H$ as in \eqref{eq:exploratory_advantage_estimator}, let $b_H=\E_{\sigma_\theta}[\psi_\theta\widehat A_H]$ and $w_H=\Sigma^\dagger b_H$, and let $\bar w_\gamma=R_{\max}/((1-\gamma)\sqrt{\mu_\beta})$. Then $\E[\psi_j\psi_j^\top\mid\mathcal{H}_j]=\Sigma$, $\E[c_j\psi_j\mid\mathcal{H}_j]=b_H\in\range\Sigma$, $\E[\norm{P_\perp\psi_j}^2\mid\mathcal{H}_j]=0$, $\abs{c_j}\le2R_{\max}/(1-\gamma)$, $w_H^\top\Sigma w_H\le(R_{\max}/(1-\gamma))^2$, $\norm{w_H}\le\bar w_\gamma$, $\norm{w^\beta_\theta}\le\bar w_\gamma$ and $\norm{w_H-w^\beta_\theta}\le\gamma^H\bar w_\gamma$.
\item For average reward under \cref{ass:mixing}, let $\Delta_L=\min\{1,C_{\textnormal{mix}}\zeta^L\}$, $\bar V=2R_{\max}C_{\textnormal{mix}}/(1-\zeta)$ and $\Delta_H=4C_{\textnormal{mix}}\bar V\zeta^{H-1}$. Then $\norm{\E[\psi_j\psi_j^\top\mid\mathcal{H}_j]-\Sigma}\le2R^2\Delta_L$, $\norm{\E[c_j\psi_j\mid\mathcal{H}_j]-b}\le4HRR_{\max}\Delta_L+R\Delta_H$, $\E[\norm{P_\perp\psi_j}^2\mid\mathcal{H}_j]\le R^2\Delta_L$, $\E[\norm{P_\perp\psi_j}^2\norm{\psi_j}^2\mid\mathcal{H}_j]\le R^4\Delta_L$, $\abs{c_j}\le2HR_{\max}$, $(w^\beta_\theta)^\top\Sigma w^\beta_\theta\le(R_{\max}+2\bar V)^2$ and $\norm{w^\beta_\theta}\le\bar w_{\av}=(R_{\max}+2\bar V)/\sqrt{\mu_\beta}$.
\end{enumerate}
\end{lemma}

Four facts are used in both parts. The first is the moment condition. In both settings, the action $a_j$ is drawn from $\beta(\cdot\mid s_j)$ given $s_j$ and $\mathcal{H}_j$. Let $\lambda_j$ denote the conditional law of $s_j$ given $\mathcal{H}_j$. Part (ii) of \cref{ass:score_moments} at every state, integrated over $s\sim\lambda_j$, gives
\[
    \E\big[\norm{\psi_j}^2\psi_j\psi_j^\top\mid\mathcal{H}_j\big]
    =\int\E_{\beta(\cdot\mid s)}\big[\norm{\psi_\theta}^2\psi_\theta\psi_\theta^\top\big]\,\lambda_j(ds)
    \preceq R^2\int\Sigma_s(\theta)\,\lambda_j(ds)
    =R^2\,\E\big[\psi_j\psi_j^\top\mid\mathcal{H}_j\big],
\]
which is \eqref{eq:recursion_moment}. The second fact concerns the kernel of $\Sigma$. Since $P_\perp\Sigma=0$,
\begin{equation}\label{eq:range_null_set}
    \E_{\sigma_\theta}\norm{P_\perp\psi_\theta}^2=\operatorname{tr}\big(P_\perp\Sigma P_\perp\big)=0,
\end{equation}
so $P_\perp\psi_\theta=0$ almost surely under $\sigma_\theta$. Hence, for every bounded measurable $f$, the vector $b_f=\E_{\sigma_\theta}[\psi_\theta f]$ satisfies $P_\perp b_f=\E_{\sigma_\theta}[(P_\perp\psi_\theta)f]=0$, so $b_f\in\range\Sigma$. The third fact bounds the fit of such a function. Let $v_f=\Sigma^\dagger b_f$, which lies in $\range\Sigma$ and satisfies $\Sigma v_f=b_f$. The Cauchy--Schwarz inequality gives $v_f^\top\Sigma v_f=\E_{\sigma_\theta}[f\psi_\theta^\top v_f]\le(\E_{\sigma_\theta}f^2)^{1/2}(v_f^\top\Sigma v_f)^{1/2}$. Since $v_f\in\range\Sigma$, \cref{ass:exploratory_conditioning} gives $\mu_\beta\norm{v_f}^2\le v_f^\top\Sigma v_f$. Together,
\begin{equation}\label{eq:fit_quadratic_form}
    v_f^\top\Sigma v_f\le\E_{\sigma_\theta}f^2\le\norm{f}_\infty^2,
    \qquad
    \norm{v_f}\le\frac{\norm{f}_\infty}{\sqrt{\mu_\beta}} .
\end{equation}
The map $f\mapsto v_f$ is linear, and $f=A^\pi$ gives $v_f=w^\beta_\theta$. The fourth fact bounds integrals against a difference of probability measures. Let $f$ be measurable with $\abs{f}\le\bar f$, and let $\mathbb{P}_1,\mathbb{P}_2$ be probability measures. The function $u=f+\bar f$ takes values in $[0,2\bar f]$, and the constant $\bar f$ integrates to the same value under both measures. Writing $u$ as the integral of its level sets gives
\begin{equation}\label{eq:tv_integral}
    \Big|\int f\,d\mathbb{P}_1-\int f\,d\mathbb{P}_2\Big|
    =\Big|\int_0^{2\bar f}\big(\mathbb{P}_1(u>c)-\mathbb{P}_2(u>c)\big)\,dc\Big|
    \le2\bar f\norm{\mathbb{P}_1-\mathbb{P}_2}_{\TV}.
\end{equation}
The same argument with $u=f$ shows that $\abs{\int f\,d\mathbb{P}_1-\int f\,d\mathbb{P}_2}\le\bar f\norm{\mathbb{P}_1-\mathbb{P}_2}_{\TV}$ when $0\le f\le\bar f$.

\begin{proof}[\textbf{Proof of part (i)}]
Conditional on $\mathcal{H}_j$, the restart state $\tilde s_0\sim\rho$ and the stopping time $\tau_j$ are independent of each other and of $\mathcal{H}_j$, and the transitions follow $\pi$. For a measurable set $E$ of states, conditioning on $\tau_j$ gives
\begin{equation}\label{eq:restart_law}
    \Pr(s_j\in E\mid\mathcal{H}_j)
    =\sum_{t\ge0}\Pr(\tau_j=t\mid\mathcal{H}_j)\Pr(\tilde s_t\in E\mid\mathcal{H}_j,\tau_j=t)
    =\sum_{t\ge0}(1-\gamma)\gamma^t(\rho P_\pi^t)(E)
    =d^\pi_\gamma(E).
\end{equation}
Given $s_j$, the action $a_j$ is drawn from $\beta(\cdot\mid s_j)$. By \eqref{eq:exploratory_distribution} and \eqref{eq:restart_law}, the conditional law of $(s_j,a_j)$ given $\mathcal{H}_j$ is $\sigma_\theta$. The score $\psi_j=\psi_\theta(s_j,a_j)$ is a function of this pair, so
\[
    \E[\psi_j\psi_j^\top\mid\mathcal{H}_j]=\E_{\sigma_\theta}[\psi_\theta\psi_\theta^\top]=\Sigma,
    \qquad
    \E\big[\norm{P_\perp\psi_j}^2\mid\mathcal{H}_j\big]=\E_{\sigma_\theta}\norm{P_\perp\psi_\theta}^2=0,
\]
where the second identity uses \eqref{eq:range_null_set}.

Given $\mathcal{H}_j$ the policy $\pi=\pi_{\theta_k}$ is fixed, and after the first action the rewards and transitions are generated by the MDP and $\pi$. Since $\psi_j$ is a function of $(s_j,a_j)$, \eqref{eq:exploratory_advantage_estimator} gives
\begin{equation}\label{eq:target_conditional_mean}
    \E[c_j\psi_j\mid\mathcal{H}_j,s_j,a_j]=\psi_\theta(s_j,a_j)\,\widehat A_H(s_j,a_j).
\end{equation}
We compare $\widehat A_H$ with $A^\pi$. Let $e(s,a)=Q^\pi(s,a)-Q_H(s,a)$, the expected discounted reward collected after time $H-1$. The mean rewards lie in $[0,R_{\max}]$, so
\begin{equation}\label{eq:discounted_tail}
    0\le e(s,a)\le\sum_{i\ge H}\gamma^iR_{\max}=\frac{\gamma^HR_{\max}}{1-\gamma}
    \qquad\text{for every }(s,a).
\end{equation}
Applying \eqref{eq:advantage_centering} to $A^\pi$ and the definition of $\widehat A_H$ gives $A^\pi(s,a)-\widehat A_H(s,a)=e(s,a)-\int e(s,a')\,\pi(da'\mid s)$. Both numbers on the right lie in $[0,\gamma^HR_{\max}/(1-\gamma)]$ by \eqref{eq:discounted_tail}, so their difference satisfies $\abs{A^\pi-\widehat A_H}\le\gamma^HR_{\max}/(1-\gamma)$. Taking the expectation of \eqref{eq:target_conditional_mean} over $(s_j,a_j)\sim\sigma_\theta$ gives $\E[c_j\psi_j\mid\mathcal{H}_j]=\E_{\sigma_\theta}[\psi_\theta\widehat A_H]=b_H$, which lies in $\range\Sigma$ by the second fact.

Each observed reward satisfies $\abs{R_{j,i}}\le R_{\max}$, so $\abs{Y_j}\le\sum_{i\ge0}\gamma^iR_{\max}=R_{\max}/(1-\gamma)$ and $\abs{c_j}\le2R_{\max}/(1-\gamma)$. The action value $Q^\pi$ takes values in $[0,R_{\max}/(1-\gamma)]$, and $A^\pi(s,a)$ is the difference of $Q^\pi(s,a)$ and an average of $Q^\pi(s,\cdot)$, so $\norm{A^\pi}_\infty\le R_{\max}/(1-\gamma)$. In the same way $Q_H$ takes values in $[0,R_{\max}/(1-\gamma)]$, so $\norm{\widehat A_H}_\infty\le R_{\max}/(1-\gamma)$. Applying \eqref{eq:fit_quadratic_form} to $f=\widehat A_H$, $f=A^\pi$ and $f=\widehat A_H-A^\pi$, whose fits are $w_H$, $w^\beta_\theta$ and $w_H-w^\beta_\theta$ by linearity, gives $w_H^\top\Sigma w_H\le(R_{\max}/(1-\gamma))^2$, $\norm{w_H}\le\bar w_\gamma$, $\norm{w^\beta_\theta}\le\bar w_\gamma$ and $\norm{w_H-w^\beta_\theta}\le\gamma^H\bar w_\gamma$.
\end{proof}

\begin{proof}[\textbf{Proof of part (ii)}]
Write $d=d^\pi_{\av}$, $J=J_{\av}(\pi)$ and $V=V^\pi$. Since $J=\int r_\pi\,dd$ and $0\le r_\pi\le R_{\max}$, the bound \eqref{eq:tv_integral} and \cref{ass:mixing} give
\begin{equation}\label{eq:reward_mixing}
    \abs{P_\pi^tr_\pi(s)-J}=\Big|\int r_\pi\,d\big(P_\pi^t(s,\cdot)-d\big)\Big|\le R_{\max}C_{\textnormal{mix}}\zeta^t
    \qquad\text{for all }s\text{ and }t\ge0 .
\end{equation}
The series $\tilde V=\sum_{t\ge0}(P_\pi^tr_\pi-J)$ therefore converges uniformly, and $\norm{\tilde V}_\infty\le R_{\max}C_{\textnormal{mix}}/(1-\zeta)\le\bar V$. Applying $P_\pi$ term by term and using $P_\pi J=J$ gives $P_\pi\tilde V=\sum_{t\ge1}(P_\pi^tr_\pi-J)=\tilde V-(r_\pi-J)$, so $\tilde V=r_\pi-J+P_\pi\tilde V$. Stationarity gives $\int P_\pi^tr_\pi\,dd=\int r_\pi\,dd=J$ for every $t$, hence $\int\tilde V\,dd=0$. If $V$ is another bounded solution with $\int V\,dd=0$, then $u=V-\tilde V$ satisfies $u=P_\pi u=P_\pi^nu$ for every $n$, and \eqref{eq:tv_integral} gives $\abs{u(s)}=\abs{\int u\,d(P^n_\pi(s,\cdot)-d)}\le2\norm{u}_\infty C_{\textnormal{mix}}\zeta^n\to0$. Hence $V=\tilde V$ and $\norm{V}_\infty\le\bar V$. Because $\int V\,dd=0$, the same bound gives, for every $n\ge0$,
\begin{equation}\label{eq:value_decay}
    \abs{P_\pi^nV(s)}=\Big|\int V\,d\big(P_\pi^n(s,\cdot)-d\big)\Big|\le2\bar VC_{\textnormal{mix}}\zeta^n .
\end{equation}
By the definitions in \cref{subsec:existing_assumptions}, $A^\pi(s,a)=r(s,a)-J+P_aV(s)-V(s)$. Both $r(s,a)$ and $J$ lie in $[0,R_{\max}]$, so $\abs{r-J}\le R_{\max}$, and $\abs{P_aV(s)}$ and $\abs{V(s)}$ are at most $\bar V$. Hence $\norm{A^\pi}_\infty\le R_{\max}+2\bar V$, and the bounds on $w^\beta_\theta$ follow from \eqref{eq:fit_quadratic_form} with $f=A^\pi$.

Applying $P_\pi^i$ to $r_\pi-J=V-P_\pi V$ gives $P_\pi^ir_\pi-J=P_\pi^iV-P_\pi^{i+1}V$. Summing over $i=0,\ldots,n-1$, the right side telescopes, and
\begin{equation}\label{eq:poisson_sum}
    \sum_{i=0}^{n-1}P_\pi^ir_\pi=nJ+V-P_\pi^nV .
\end{equation}
The truncated value collects $r(s,a)$ at time zero and, at time $i\ge1$, the mean reward after one transition under $a$ and $i-1$ transitions under $\pi$. Using \eqref{eq:poisson_sum} with $n=H-1$,
\[
    Q_H(s,a)
    =r(s,a)+P_a\Big[\sum_{i=0}^{H-2}P_\pi^ir_\pi\Big](s)
    =r(s,a)+(H-1)J+P_aV(s)-P_aP_\pi^{H-1}V(s).
\]
The definition of $Q^\pi$ gives $r(s,a)-J+P_aV(s)=Q^\pi(s,a)$, so
\begin{equation}\label{eq:truncated_q}
    Q_H(s,a)=HJ+Q^\pi(s,a)-P_aP_\pi^{H-1}V(s).
\end{equation}
Integrating \eqref{eq:truncated_q} over $a\sim\pi(\cdot\mid s)$, and using $\int Q^\pi(s,a)\,\pi(da\mid s)=V(s)$ and $\int P_aP_\pi^{H-1}V(s)\,\pi(da\mid s)=P_\pi^HV(s)$, gives $\int Q_H(s,a')\,\pi(da'\mid s)=HJ+V(s)-P_\pi^HV(s)$. Subtracting this from \eqref{eq:truncated_q}, with $\widehat A_H$ as in part (i), yields
\begin{equation}\label{eq:truncation_identity}
    \widehat A_H(s,a)
    =A^\pi(s,a)-\big(P_aP_\pi^{H-1}V(s)-P_\pi^HV(s)\big).
\end{equation}
The operator $P_a$ averages its argument over the next state, so \eqref{eq:value_decay} with $n=H-1$ gives $\abs{P_aP_\pi^{H-1}V(s)}\le2\bar VC_{\textnormal{mix}}\zeta^{H-1}$. The same bound with $n=H$ gives $\abs{P_\pi^HV(s)}\le2\bar VC_{\textnormal{mix}}\zeta^{H}\le2\bar VC_{\textnormal{mix}}\zeta^{H-1}$. By \eqref{eq:truncation_identity},
\begin{equation}\label{eq:truncation_bound}
    \abs{\widehat A_H(s,a)-A^\pi(s,a)}\le4C_{\textnormal{mix}}\bar V\zeta^{H-1}=\Delta_H .
\end{equation}

Conditional on $\mathcal{H}_j$, the state $s_j$ is reached by $L$ transitions under $\pi$ from the current state $\tilde s$, which is $\mathcal{H}_j$-measurable. Its law is $\lambda_j=P_\pi^L(\tilde s,\cdot)$, which satisfies $\norm{\lambda_j-d}_{\TV}\le C_{\textnormal{mix}}\zeta^L$ by \cref{ass:mixing}. A total variation distance never exceeds one, so $\norm{\lambda_j-d}_{\TV}\le\Delta_L$. Every conditional expectation below is an integral over $s\sim\lambda_j$ of a function of the state, and the corresponding population quantity is the integral of the same function over $s\sim d$. We bound each such function and apply \eqref{eq:tv_integral}.

For the matrix, let $x$ and $y$ be unit vectors. The function $s\mapsto x^\top\Sigma_s(\theta)y$ is bounded by $\norm{\Sigma_s(\theta)}\le\E_{\beta(\cdot\mid s)}\norm{\psi_\theta}^2\le R^2$ by \eqref{eq:score_second_moment}, so
\[
    \big|x^\top\big(\E[\psi_j\psi_j^\top\mid\mathcal{H}_j]-\Sigma\big)y\big|
    =\Big|\int x^\top\Sigma_s(\theta)y\,(\lambda_j-d)(ds)\Big|
    \le2R^2\Delta_L ,
\]
and the supremum over $x$ and $y$ gives the matrix bound. For the target, \eqref{eq:target_conditional_mean} still holds by the Markov property. The conditional mean $\widehat A_H(s,a)$ equals $\E[c_j\mid s_j=s,a_j=a]$ with $\abs{c_j}\le2HR_{\max}$, so the function $h(s)=\E_{\beta(\cdot\mid s)}[\psi_\theta\widehat A_H]$ satisfies $\norm{h(s)}\le2HR_{\max}\E_{\beta(\cdot\mid s)}\norm{\psi_\theta}\le2HRR_{\max}$. We split
\[
    \E[c_j\psi_j\mid\mathcal{H}_j]-b
    =\int h\,d(\lambda_j-d)+\E_{\sigma_\theta}\big[\psi_\theta(\widehat A_H-A^\pi)\big].
\]
Applying \eqref{eq:tv_integral} to $x^\top h$ for unit $x$ bounds the first term by $4HRR_{\max}\Delta_L$ in norm. By \eqref{eq:truncation_bound} and $\E_{\sigma_\theta}\norm{\psi_\theta}\le R$, the second term is at most $R\Delta_H$. For the kernel, the functions $s\mapsto\E_{\beta(\cdot\mid s)}\norm{P_\perp\psi_\theta}^2$ and $s\mapsto\E_{\beta(\cdot\mid s)}[\norm{P_\perp\psi_\theta}^2\norm{\psi_\theta}^2]$ are nonnegative and bounded by $R^2$ and $R^4$ by \eqref{eq:score_second_moment}. Their integrals over $s\sim d$ vanish, because $P_\perp\psi_\theta=0$ almost surely under $\sigma_\theta$ by \eqref{eq:range_null_set}. The remark after \eqref{eq:tv_integral} therefore gives
\[
    \E\big[\norm{P_\perp\psi_j}^2\mid\mathcal{H}_j\big]\le R^2\Delta_L,
    \qquad
    \E\big[\norm{P_\perp\psi_j}^2\norm{\psi_j}^2\mid\mathcal{H}_j\big]\le R^4\Delta_L .
\]
Finally, $\abs{Y_j}\le HR_{\max}$ gives $\abs{c_j}\le2HR_{\max}$.
\end{proof}

\subsection{\texorpdfstring{Proof of \cref{thm:main_algorithm}}{Proof of the guarantee for Algorithm 1}}
\label{app:main_algorithm}

Fix $k<K$. Conditional on $\mathcal{F}_k$, the inner loop of \cref{alg:exploratory_npg} is the recursion \eqref{eq:generic_recursion} of \cref{lem:linear_recursion} with
\begin{equation}\label{eq:main_identification}
    \mathcal{H}_0=\mathcal{F}_k,
    \quad
    \Sigma=\Sigma_\beta(\theta_k),
    \quad
    \mu=\mu_\beta,
    \quad
    c_j=2\omega_jY_j,
    \quad
    \widehat w_k=w_N .
\end{equation}
Part (ii) below takes $b=b_\beta(\theta_k)$ and $w^*=w^\beta_{\theta_k}$, and part (i) takes the target of the truncated returns. The bound $\norm{\Sigma}\le R^2$ is \eqref{eq:score_second_moment}, the eigenvalue condition is \cref{ass:exploratory_conditioning}, and the step size satisfies $\eta\le\eta_0=1/(8R^2)$. \cref{lem:regression_blocks} supplies \eqref{eq:recursion_moment} and the inputs \eqref{eq:recursion_bias_inputs}. We show in the two parts below that there are constants $C_b$ and $M$, independent of $K$ and $k$, such that
\begin{equation}\label{eq:estimator_moments}
    \norm{\E_k\widehat w_k-w_{\theta_k}^\beta}\le\frac{C_b}{K},
    \qquad
    \E_k\norm{\widehat w_k}^2\le M^2 .
\end{equation}
Given \eqref{eq:estimator_moments}, the Cauchy--Schwarz inequality and $\norm{g_{\theta_k}}\le G$ from \eqref{eq:potential_gradient} bound the bias term of \cref{thm:outer_iteration} by
\begin{equation}\label{eq:main_bias_term}
    b_k=\inner{g_{\theta_k},w^\beta_{\theta_k}-\E_k\widehat w_k}\le\norm{g_{\theta_k}}\,\norm{w^\beta_{\theta_k}-\E_k\widehat w_k}\le\frac{GC_b}{K}.
\end{equation}
By \cref{lem:regression_blocks}, $\norm{w^\beta_{\theta_k}}$ is bounded by a constant $\bar w$, and $\E_k\norm{\widehat w_k}\le M$, so $\abs{b_k}\le G(\bar w+M)$ and each $b_k$ is integrable. \cref{thm:outer_iteration} with $\alpha=\alpha_0/\sqrt K$ and \eqref{eq:main_bias_term} then bound $\E[J(\pib)-J(\theta_{\textnormal{out}})]$ by
\begin{equation}\label{eq:main_combined}
    \kappa\delta+c_0\kappa\Big(\frac{D_0}{\alpha_0\sqrt K}+\frac{\alpha_0L_\psi M^2}{2\sqrt K}+\frac{GC_b}{K}\Big).
\end{equation}
For the second moment in \eqref{eq:estimator_moments}, the inequality $\norm{x+y}^2\le2\norm{x}^2+2\norm{y}^2$ gives
\begin{equation}\label{eq:main_second_moment}
    \E_k\norm{\widehat w_k}^2\le2\norm{w_{\theta_k}^\beta}^2+2\E_k\norm{\widehat w_k-w^\beta_{\theta_k}}^2 .
\end{equation}

\begin{proof}[\textbf{Proof of part (i)}]
Write $\bar w=\bar w_\gamma$ and $a_\gamma=R_{\max}/(1-\gamma)$, so that $a_\gamma=\sqrt{\mu_\beta}\,\bar w$. Let $b_H$ and $w_H$ be as in \cref{lem:regression_blocks}(i). The recursion targets $w_H$ instead of $w^\beta_{\theta_k}$, and we bound the two errors separately.

By \cref{lem:regression_blocks}(i), conditionally on $\mathcal{F}_k$ the hypotheses of \cref{lem:linear_recursion} hold with
\[
    b=b_H,
    \qquad
    w^*=w_H,
    \qquad
    \Delta_\Sigma=\Delta_b=\Delta_\perp=0,
    \qquad
    \bar c=2a_\gamma,
    \qquad
    \bar a=a_\gamma .
\]
The choice of $N$ gives $\eta_0\mu_\beta N\ge\ell_K$. Since $1-x\le e^{-x}$,
\begin{equation}\label{eq:main_disc_contraction}
    (1-\eta_0\mu_\beta)^N\le e^{-\eta_0\mu_\beta N}\le e^{-\ell_K}=\frac{1}{2K}.
\end{equation}
The choice of $H$ gives $H\log(1/\gamma)\ge\ell_K$, so $\gamma^H=e^{-H\log(1/\gamma)}\le e^{-\ell_K}=(2K)^{-1}$, and \cref{lem:regression_blocks}(i) gives
\begin{equation}\label{eq:main_disc_truncation}
    \norm{w_H-w^\beta_{\theta_k}}\le\gamma^H\bar w\le\frac{\bar w}{2K}.
\end{equation}

The conditional mean of the recursion is exact. Since $w_j$ is $\mathcal{H}_j$-measurable, $\E[\psi_j\psi_j^\top\mid\mathcal{H}_j]=\Sigma$ and $\E[c_j\psi_j\mid\mathcal{H}_j]=b_H=\Sigma w_H$, taking $\E[\cdot\mid\mathcal{H}_j]$ in \eqref{eq:generic_recursion} gives $\E[w_{j+1}\mid\mathcal{H}_j]-w_H=(I-\eta_0\Sigma)(w_j-w_H)$. Taking $\E_k$ and iterating from $w_0=0$,
\begin{equation}\label{eq:main_disc_mean}
    \E_k\widehat w_k-w_H=-(I-\eta_0\Sigma)^Nw_H .
\end{equation}
The vector $w_H$ lies in $\range\Sigma$, on which the eigenvalues of $I-\eta_0\Sigma$ lie in $[1-\eta_0R^2,1-\eta_0\mu_\beta]\subseteq[0,1-\eta_0\mu_\beta]$. By \eqref{eq:main_disc_mean} and \eqref{eq:main_disc_contraction}, $\norm{\E_k\widehat w_k-w_H}\le(1-\eta_0\mu_\beta)^N\norm{w_H}\le\bar w/(2K)$. With \eqref{eq:main_disc_truncation} and the triangle inequality,
\[
    \norm{\E_k\widehat w_k-w^\beta_{\theta_k}}\le\frac{\bar w}{2K}+\frac{\bar w}{2K}=\frac{\bar w}{K},
\]
which is the first bound in \eqref{eq:estimator_moments} with $C_b=\bar w$.

For the second moment, $\Delta_\Sigma=\Delta_b=\Delta_\perp=0$ give $\bar q=0$, $W_\perp=0$, $\eta_\perp=\eta_0$ and $\bar v=R(\bar c+\bar a)=3Ra_\gamma$. With $\eta_0=1/(8R^2)$ and $a_\gamma^2=\mu_\beta\bar w^2$,
\[
    D_{\textnormal{err}}=\frac{2\eta_0\bar v^2}{\mu_\beta}=\frac{18\eta_0R^2a_\gamma^2}{\mu_\beta}=\frac{9\bar w^2}{4}.
\]
Then \eqref{eq:recursion_mse} and \eqref{eq:main_disc_contraction} give $\E_k\norm{\widehat w_k-w_H}^2\le\bar w^2/(2K)+9\bar w^2/4$. Expanding the square around $w_H$,
\[
    \E_k\norm{\widehat w_k}^2=\norm{w_H}^2+2\inner{w_H,\E_k\widehat w_k-w_H}+\E_k\norm{\widehat w_k-w_H}^2 .
\]
By \eqref{eq:main_disc_mean}, the middle term equals $-2w_H^\top(I-\eta_0\Sigma)^Nw_H\le0$, because $I-\eta_0\Sigma$ has eigenvalues in $[0,1]$. With $\norm{w_H}\le\bar w$ and $K\ge1$,
\[
    \E_k\norm{\widehat w_k}^2\le\bar w^2+\frac{\bar w^2}{2}+\frac{9\bar w^2}{4}\le4\bar w^2,
\]
which is the second bound in \eqref{eq:estimator_moments} with $M^2=4\bar w^2$. Substituting $C_b=\bar w$ and $M^2=4\bar w^2$ into \eqref{eq:main_combined} turns its middle term into $2\alpha_0L_\psi\bar w^2/\sqrt K$, which gives \eqref{eq:main_discounted}.

For the sample count, each block uses one restart, $\tau_j$ transitions to reach $s_j$ and $H$ transitions for the return. The geometric law of $\tau_j$ gives $\E\tau_j=\sum_{t\ge0}t(1-\gamma)\gamma^t=\gamma/(1-\gamma)$. The $KN$ blocks therefore use $KN$ restarts and $KN(H+\gamma/(1-\gamma))$ transitions in expectation.
\end{proof}

\begin{proof}[\textbf{Proof of part (ii)}]
By \cref{lem:regression_blocks}(ii), the hypotheses of \cref{lem:linear_recursion} hold with
\[
    \Delta_\Sigma=2R^2\Delta_L,
    \quad
    \Delta_b=4HRR_{\max}\Delta_L+R\Delta_H,
    \quad
    \Delta_\perp=\Delta_L,
    \quad
    \bar c=2HR_{\max},
    \quad
    \bar a=R_{\max}+2\bar V,
    \quad
    \bar w=\bar w_{\av}.
\]
The choice of $L$ gives $\Delta_L\le C_{\textnormal{mix}}\zeta^L\le(2K)^{-4}$ and $\Delta_L\le\mu_\beta/(8R^2)$, so $\Delta_\Sigma\le\mu_\beta/4$, and the step size satisfies $\eta\le\eta_0$, as \cref{lem:linear_recursion} requires. The choice of $H$ gives $\Delta_H\le(2K)^{-1}$, and the choice of $N$ gives $\eta\mu_\beta N\ge2\ell_K$, so $(1-\eta\mu_\beta)^N\le e^{-2\ell_K}=(2K)^{-2}$.

The lengths $L$, $H$ and $N$ grow at most polylogarithmically in $K$. If $L\ge1$, minimality means that $L-1$ violates the defining inequality, that is, $C_{\textnormal{mix}}\zeta^{L-1}>\min\{(2K)^{-4},\mu_\beta/(8R^2)\}$. Taking logarithms gives
\[
    L\le1+\frac{\log\big(C_{\textnormal{mix}}\max\{16K^4,8R^2/\mu_\beta\}\big)}{\log(1/\zeta)},
\]
and this bound also holds when $L=0$. In the same way, if $H\ge2$, then $4C_{\textnormal{mix}}\bar V\zeta^{H-2}>(2K)^{-1}$ and $H\le2+\log(8C_{\textnormal{mix}}\bar VK)/\log(1/\zeta)$. Since $\log(16K^4)=4\ell_K$ and $\ell_K\ge\log2$, there is a constant $c_1$, depending only on $R$, $R_{\max}$, $\mu_\beta$, $C_{\textnormal{mix}}$ and $\zeta$, with
\begin{equation}\label{eq:main_avg_lengths}
    L\le c_1\ell_K,
    \qquad
    H\le c_1\ell_K
    \qquad\text{for all }K\ge1 .
\end{equation}
From $\eta=\min\{\eta_0,(1+H)^{-2}\}$ we get $1/\eta\le(1+H)^2(1+1/\eta_0)$, $\eta H^2\le1$ and $\eta\le1/4$. The definition of $N$ gives $N\le2\ell_K/(\eta\mu_\beta)+1$. Hence
\begin{equation}\label{eq:main_avg_counts}
    N\le\frac{2\ell_K(1+H)^2(1+1/\eta_0)}{\mu_\beta}+1,
    \qquad
    N\eta\le\frac{2\ell_K}{\mu_\beta}+1 .
\end{equation}
For the noise level, $\Delta_\Sigma\le\mu_\beta/4\le R^2/4$ and $(x+y+z)^2\le3(x^2+y^2+z^2)$ give $\bar v^2\le3R^2(\bar c^2+\bar a^2+R^2\bar w_{\av}^2/4)$. Using $\eta\bar c^2=4\eta H^2R_{\max}^2\le4R_{\max}^2$ and $\eta\le1/4$,
\begin{equation}\label{eq:main_avg_noise}
    \eta\bar v^2\le3R^2\Big(4R_{\max}^2+\frac{\bar a^2}{4}+\frac{R^2\bar w_{\av}^2}{16}\Big).
\end{equation}
For the bias inputs, $\Delta_L\le(2K)^{-4}$ and $\Delta_H\le(2K)^{-1}$ give
\begin{equation}\label{eq:main_avg_q}
    \bar q=4HRR_{\max}\Delta_L+R\Delta_H+2R^2\Delta_L\bar w_{\av}\le\frac{HRR_{\max}+R^2\bar w_{\av}/2}{4K^4}+\frac{R}{2K},
    \qquad
    \Delta_L^{1/2}\le\frac{1}{4K^2}.
\end{equation}

In the following bounds, $c$ denotes a constant that depends only on $R$, $R_{\max}$, $\mu_\beta$, $C_{\textnormal{mix}}$ and $\zeta$ and may change from one bound to the next. By \eqref{eq:main_avg_lengths} and \eqref{eq:main_avg_counts}, $\bar c\le c\ell_K$ and $N\eta\le c\ell_K$. With \eqref{eq:main_avg_q}, the kernel term of \cref{lem:linear_recursion} satisfies
\[
    W_\perp=N\eta R\bar c\,\big(2\Delta_L(1+3R^2N\eta)\big)^{1/2}\le\frac{c\ell_K^{5/2}}{K^2}.
\]
By \eqref{eq:main_avg_lengths}, $H/K^4\le c_1\ell_K/K^4$ is bounded uniformly in $K$, so \eqref{eq:main_avg_q} bounds $\bar q$ uniformly in $K$. Together with \eqref{eq:main_avg_noise} and the bound on $W_\perp$, this shows that $D_{\textnormal{err}}$ and $\bar\varepsilon^2=\bar w_{\av}^2+D_{\textnormal{err}}$ are bounded uniformly in $K$. The five terms on the right of \eqref{eq:recursion_bias} satisfy the following bounds.
\begin{itemize}
\item The contraction term satisfies $(1-\eta\mu_\beta)^N\bar w_{\av}\le\bar w_{\av}/(4K^2)$.
\item The term $\Delta_\Sigma\bar\varepsilon/\mu_\beta$ is at most $2R^2\bar\varepsilon/(16K^4\mu_\beta)$.
\item By \eqref{eq:main_avg_q} and \eqref{eq:main_avg_lengths}, the term $\bar q/\mu_\beta$ is at most $c(\ell_K/K^4+1/K)$.
\item The term $R^2\Delta_\perp^{1/2}W_\perp/\mu_\beta$ is at most $c\ell_K^{5/2}/K^4$.
\item The term $W_\perp$ is at most $c\ell_K^{5/2}/K^2$.
\end{itemize}
For every fixed $j$ the sequence $\ell_K^j/K$ is bounded over $K\ge1$. The bias is therefore at most $C_{\av}/K$ for a constant $C_{\av}$ that depends only on $R$, $R_{\max}$, $\mu_\beta$, $C_{\textnormal{mix}}$ and $\zeta$, which is the first bound in \eqref{eq:estimator_moments} with $C_b=C_{\av}$. The right side of \eqref{eq:recursion_mse} is at most $\bar w_{\av}^2+D_{\textnormal{err}}+W_\perp^2$, which is bounded uniformly in $K$. With \eqref{eq:main_second_moment}, this gives the second bound in \eqref{eq:estimator_moments}, and we write $M_{\av}^2$ for the resulting bound on $\E_k\norm{\widehat w_k}^2$. Inserting $C_b=C_{\av}$, $M=M_{\av}$ and $\kappa=1$ into \eqref{eq:main_combined} gives \eqref{eq:main_average}. Each block uses $L$ burn-in transitions and $H$ return transitions, so the algorithm uses $KN(L+H)$ transitions.
\end{proof}

\subsection{\texorpdfstring{Proof of \cref{cor:smoothed_comparator}}{Proof of the bound for smoothed optimal comparators}}
\label{app:smoothed_comparators}

Let $\epsilon=K^{-1/2}\le\bar\epsilon_a$, let $\nu^*=d^{\pi^*}\otimes\pi^*$, and let $\nu_\epsilon=d^{\pi^*}\otimes\pib_\epsilon$. The coupling
\[
    \Xi_\epsilon(ds,da,da')
    =d^{\pi^*}(ds)\,\pi^*(da\mid s)\,K_\epsilon(da'\mid s,a)
\]
has $(s,a)$ marginal $\nu^*$ and $(s,a')$ marginal $\nu_\epsilon$.
Since $\nu^*(E_*)=1$ and the volume bound holds on $E_*$, it satisfies $\norm{a'-a}\le\epsilon$ almost surely. We establish finite initial potential, the potential Taylor bound, and the directional bound needed by the outer proof. The comparator need not have a density, and its unsmoothed initial KL may be infinite.

\paragraph{Finite smoothed initial potential.}
For $d^{\pi^*}$-almost every $s$, the set of actions $a$ with $(s,a)\in E_*$ has full $\pi^*(\cdot\mid s)$ measure. The smoothed policy has density
\[
    \bar p_\epsilon(a'\mid s)
    =\int_\Aset
      \frac{\mathbf{1}_{\Aset_\epsilon(a)}(a')}{v_\epsilon(a)}
      \,\pi^*(da\mid s)
    \le \frac{1}{c_\Aset\epsilon^{d_\Aset}} .
\]
The formula is understood on that full-measure set of centers; the specified extension handles the remaining centers. Whenever a center contributes to this density, its neighborhood has initial actor density at least $p_0$. Hence, equivalently by bounding each kernel density relative to $\pi_{\theta_0}$,
\[
    \bar p_\epsilon(a'\mid s)
    \le M_\epsilon\,\pi_{\theta_0}(a'\mid s),
    \qquad
    M_\epsilon=\frac{1}{c_\Aset p_0\epsilon^{d_\Aset}} .
\]
Integrating the domination shows $M_\epsilon\ge1$. The positive part of $\log(\bar p_\epsilon/\pi_{\theta_0})$ is bounded by $\log M_\epsilon$ under $\pib_\epsilon$, and its negative part has integral at most $1/e$ at every state, because $r\log(1/r)\le1/e$ for $0<r<1$ when integrating against $\pi_{\theta_0}$. Thus this log ratio is integrable under $\nu_\epsilon$, and
\[
    0\le\KL\big(\pib_\epsilon(\cdot\mid s)\,\|\,\pi_{\theta_0}(\cdot\mid s)\big)
    \le\log M_\epsilon .
\]
Averaging over the original state distribution gives
\begin{equation}\label{eq:smoothed_initial}
    \Dpot_\epsilon(\theta_0)
    \le d_\Aset\log(1/\epsilon)+\log\frac{1}{c_\Aset p_0}
    =D_K .
\end{equation}
This step uses the density of the smoothed mixture, not a density or entropy bound for $\pi^*$.

\paragraph{The potential Taylor bound.}
For each $\theta\in\Theta$, integrate the score along the segment from $\theta_0$ to $\theta$. Convexity of $\Theta$ and part (i) of \cref{ass:score_moments} under $\nu_\epsilon$ give
\[
    \E_{\nu_\epsilon}
    \big|\log\pi_\theta-\log\pi_{\theta_0}\big|
    \le G\norm{\theta-\theta_0}.
\]
Together with the integrable initial log ratio just established, this proves that $\Dpot_\epsilon(\theta)$ is finite for every $\theta\in\Theta$. The difference identity is therefore
\[
    \Dpot_\epsilon(\theta')-\Dpot_\epsilon(\theta)
    =\E_{\nu_\epsilon}[\log\pi_\theta-\log\pi_{\theta'}].
\]
Write $h=\theta'-\theta$ and use the fundamental theorem of calculus inside this identity. The moment and parameter-Lipschitz bounds justify Fubini and yield
\[
 \begin{split}
 &\big|\Dpot_\epsilon(\theta')-\Dpot_\epsilon(\theta)
       +g_\epsilon(\theta)^\top h\big|\\
 &\qquad\le
 \int_0^1\E_{\nu_\epsilon}
       \norm{\psi_{\theta+th}-\psi_\theta}\norm{h}\,dt
 \le \frac{L_\psi}{2}\norm{h}^2 .
 \end{split}
\]
Consequently, for every $\theta,\theta'\in\Theta$,
\begin{equation}\label{eq:smoothed_taylor}
    \big|\Dpot_\epsilon(\theta')-\Dpot_\epsilon(\theta)
       +g_\epsilon(\theta)^\top(\theta'-\theta)\big|
    \le\frac{L_\psi}{2}\norm{\theta'-\theta}^2,
    \qquad
    \norm{g_\epsilon(\theta)}\le G .
\end{equation}
The potential is nonnegative because it is an average of KL divergences. No boundedness or integrability of $\log\bar p_\epsilon$ alone is needed; integrability of its ratio to the initial actor density suffices.

\paragraph{The score perturbation and directional bound.}
For $\Xi_\epsilon$-almost every $(s,a,a')$, \cref{ass:action_lipschitz} gives
\begin{equation}\label{eq:smoothed_score_gap_pointwise}
    \norm{\psi_\theta(s,a)-\psi_\theta(s,a')}
    \le L_a\norm{a-a'}\le L_a\epsilon .
\end{equation}
Since $\E_{\nu_\epsilon}\norm{\psi_\theta}\le G$, this coupling also gives
$\E_{\nu^*}\norm{\psi_\theta}\le G+L_a\epsilon$.
The vector $g^*_\theta=\E_{\nu^*}[\psi_\theta]$ is therefore well defined. Averaging Eq.~\eqref{eq:smoothed_score_gap_pointwise} under the coupling yields
\begin{equation}\label{eq:smoothed_score_gap}
    \norm{g^*_\theta-g_\epsilon(\theta)}\le L_a\epsilon .
\end{equation}
The performance difference identity is applied to the original comparator policy:
$J(\pi^*)-J(\theta)=\kappa\E_{\nu^*}[A^{\pi_\theta}]$.
Using \cref{ass:one_sided_compatibility} for this same policy gives
\begin{equation}\label{eq:smoothed_directional_star}
    J(\pi^*)-J(\theta)
    \le\kappa\delta^*+\kappa c_0\inner{g^*_\theta,w_\theta^\beta}.
\end{equation}
By \cref{lem:regression_blocks}, $\norm{w_\theta^\beta}\le\bar w$ in the corresponding reward setting. Eq.~\eqref{eq:smoothed_score_gap} and Cauchy--Schwarz therefore imply
\begin{equation}\label{eq:smoothed_directional}
    J(\pi^*)-J(\theta_k)
    \le\kappa\delta_\epsilon
       +\kappa c_0\inner{g_\epsilon(\theta_k),w_{\theta_k}^\beta},
    \qquad
    \delta_\epsilon=\delta^*+c_0L_a\bar w\epsilon .
\end{equation}
This compares directly with $J(\pi^*)$, which equals $J^*$ for an optimal comparator; neither the value nor the occupancy distribution of $\pib_\epsilon$ enters the inequality.

\paragraph{Applying the existing convergence proofs.}
In the proof of \cref{thm:outer_iteration}, use $\Dpot_\epsilon$, $g_\epsilon$, and $\delta_\epsilon$ in place of $\Dpot$, $g_\theta$, and $\delta$. Eq.~\eqref{eq:smoothed_taylor} supplies the descent bound and $\norm{g_\epsilon}\le G$ supplies the integrability check. The absolute gaps are bounded by $\kappa R_{\max}$, Eq.~\eqref{eq:smoothed_directional} supplies the directional inequality, and Eq.~\eqref{eq:smoothed_initial} together with nonnegativity bounds the telescoped potential sum. The resulting bound is Eq.~\eqref{eq:exploratory_global_convergence} with $J(\pib)$ replaced by $J(\pi^*)$, $D_0$ by $D_K$, $\delta$ by $\delta_\epsilon$, and
\[
    b_k=\inner{g_\epsilon(\theta_k),
                    w_{\theta_k}^\beta-\E_k\widehat w_k}.
\]
The estimation results \cref{lem:linear_recursion,lem:regression_blocks} do not involve the comparator and are unchanged. In the proof of \cref{thm:main_algorithm}, the same norm bound on $g_\epsilon$ controls this conditional directional bias in Eq.~\eqref{eq:main_bias_term}. Thus Eq.~\eqref{eq:main_discounted} and Eq.~\eqref{eq:main_average} hold with $J(\pi^*)$, $D_K$, and $\delta_\epsilon$. Finally,
\[
    \kappa\delta_\epsilon
    =\kappa\delta^*+\frac{c_0\kappa L_a\bar w}{\sqrt K},
\]
which is the additional term stated in the corollary. When $\pi^*$ is deterministic, the coupling fixes its original action to $a^*(s)$, recovering the original special case. All steps remain valid for a stochastic or singular stochastic comparator, and in particular for an optimal one.

\section{\texorpdfstring{Proofs for Section~\ref{sec:examples}}{Proofs for the examples}}
\label{app:examples}

\subsection{\texorpdfstring{Proof of \cref{prop:bandit_example}}{Proof of the bandit example}}
\label{app:examples_bandit}

Write $q=e^{\theta/4}>0$. The unnormalized action weights $e^{\theta\phi_a}$ are $1$, $q$, $q^2$ and $q^4$, so with $Z_\theta=1+q+q^2+q^4$ the action probabilities are $(1,q,q^2,q^4)/Z_\theta$. The mean feature and the expected one-step reward are therefore
\begin{equation}\label{eq:bandit_moments}
    \bar\phi_\theta=\sum_a\pi_\theta(a)\phi_a=\frac{q/4+q^2/2+q^4}{Z_\theta},
    \qquad
    J_1(\theta)=\sum_a\pi_\theta(a)r_a=\frac{1/4+q^2+q^4}{Z_\theta}.
\end{equation}

\begin{proof}[\textbf{Proof of part (i)}]
Write $J_1=N_1/Z_\theta$ with $N_1=1/4+q^2+q^4$. The quotient rule gives $dJ_1/dq=(N_1'Z_\theta-N_1Z_\theta')/Z_\theta^2$, and a direct expansion of the numerator gives
\begin{equation}\label{eq:bandit_derivative}
    (2q+4q^3)Z_\theta-\Big(\frac14+q^2+q^4\Big)(1+2q+4q^3)
    =3q^4+3q^3+q^2+\frac32q-\frac14
    =\frac14(2q^2+1)(6q^2+6q-1).
\end{equation}
The chain rule gives $J_1'(\theta)=(dJ_1/dq)(dq/d\theta)$ with $dq/d\theta=q/4>0$. The factors $2q^2+1$ and $Z_\theta^2$ are positive, so by \eqref{eq:bandit_derivative} the sign of $J_1'(\theta)$ is the sign of $6q^2+6q-1$. The roots of this quadratic are $(-3\pm\sqrt{15})/6$, and its only positive root is $q_{\min}=(\sqrt{15}-3)/6$. Hence $J_1$ decreases for $q<q_{\min}$ and increases for $q>q_{\min}$. The point $\theta_{\min}=4\log q_{\min}$ is therefore the unique stationary point of $J_1$ and its global minimum. The root satisfies $q_{\min}^2=1/6-q_{\min}$, and squaring gives $q_{\min}^4=7/36-4q_{\min}/3$. Inserting these into \eqref{eq:bandit_moments} gives $J_1(\theta_{\min})=(22-84q_{\min})/(49-48q_{\min})=(64-14\sqrt{15})/(73-8\sqrt{15})$. Multiplying the numerator and the denominator by $73+8\sqrt{15}$ gives $(2992-510\sqrt{15})/4369$, and dividing both by $17$ gives $(176-30\sqrt{15})/257$.

For the supremum, \eqref{eq:bandit_moments} gives $1-J_1(\theta)=(Z_\theta-N_1)/Z_\theta=(3/4+q)/Z_\theta$. This is positive for every $q>0$ and tends to zero as $q\to\infty$. Hence $J_1<1$ at every $\theta$ and $\sup_\theta J_1(\theta)=1$.

For the on-policy coefficient, the Fisher matrix is the scalar $F(\theta)=\E_{\pi_\theta}[(\phi-\bar\phi_\theta)^2]=\Var_{\pi_\theta}(\phi)$. It is positive because $\pi_\theta$ gives positive probability to every action and $\phi$ is not constant. By \eqref{eq:compatible_direction_gradient}, $w^\pi_\theta=\nabla J(\theta)/(\kappa F(\theta))$, which vanishes at $\theta_{\min}$ because $\nabla J=\kappa J_1'$ vanishes there.
\end{proof}

\begin{proof}[\textbf{Proof of part (ii)}]
The score does not depend on the state, and under the uniform exploratory policy every action has probability $1/4$. The exploratory moments of the feature are
\[
    \E_\beta\phi=\frac14\Big(0+\frac14+\frac12+1\Big)=\frac{7}{16},
    \qquad
    \E_\beta\phi^2=\frac14\Big(0+\frac{1}{16}+\frac14+1\Big)=\frac{21}{64},
\]
so $\Var_\beta(\phi)=21/64-49/256=35/256$. The score is $\psi_\theta=\phi-\bar\phi_\theta$. Expanding the square around $\E_\beta\phi$ gives
\begin{equation}\label{eq:bandit_sigma}
    \Sigma_\beta(\theta)=\E_\beta\big[(\phi-\bar\phi_\theta)^2\big]=\Var_\beta(\phi)+\big(\E_\beta\phi-\bar\phi_\theta\big)^2=\frac{35}{256}+\Big(\frac{7}{16}-\bar\phi_\theta\Big)^2\ge\frac{35}{256}.
\end{equation}
The matrix is a positive scalar, so its only eigenvalue is at least $35/256$.
\end{proof}

\begin{proof}[\textbf{Proof of part (iii)}]
The advantage is $r-J_1(\theta)$. The exploratory moments $\E_\beta r=\frac14(\frac14+0+1+1)=\frac{9}{16}$ and $\E_\beta[\phi r]=\frac14(0+0+\frac12+1)=\frac38$ give
\begin{equation}\label{eq:bandit_b}
    b_\beta(\theta)=\E_\beta\big[(\phi-\bar\phi_\theta)(r-J_1)\big]
    =\E_\beta[\phi r]-\bar\phi_\theta\E_\beta r-J_1\big(\E_\beta\phi-\bar\phi_\theta\big)
    =\frac38-\frac{9\bar\phi_\theta}{16}-J_1(\theta)\Big(\frac{7}{16}-\bar\phi_\theta\Big),
\end{equation}
and $w^\beta_\theta=b_\beta(\theta)/\Sigma_\beta(\theta)$. The comparator puts all mass on the fourth action, where $A^{\pi_\theta}=1-J_1$ and $\psi_\theta=1-\bar\phi_\theta$. The left side of \eqref{eq:one_sided_compatibility} with $c_0=1$ is therefore
\begin{equation}\label{eq:bandit_residual}
    \E_{\nub}\big[A^{\pi_\theta}-\psi_\theta w^\beta_\theta\big]=(1-J_1)-(1-\bar\phi_\theta)\frac{b_\beta(\theta)}{\Sigma_\beta(\theta)}.
\end{equation}
Since $\Sigma_\beta(\theta)>0$, the residual \eqref{eq:bandit_residual} is nonpositive if and only if
\begin{equation}\label{eq:bandit_sign_condition}
    (1-\bar\phi_\theta)\,b_\beta(\theta)-(1-J_1)\,\Sigma_\beta(\theta)\ge0 .
\end{equation}

The denominators in \eqref{eq:bandit_sign_condition} are powers of $Z_\theta$, and \eqref{eq:bandit_moments} gives
\begin{equation}\label{eq:bandit_cleared}
    Z_\theta(1-\bar\phi_\theta)=1+\frac34q+\frac12q^2,
    \qquad
    Z_\theta(1-J_1)=\frac34+q,
    \qquad
    16Z_\theta\Big(\frac{7}{16}-\bar\phi_\theta\Big)=7+3q-q^2-9q^4 .
\end{equation}
Multiplying \eqref{eq:bandit_sigma} by $256Z_\theta^2$ and using the last identity in \eqref{eq:bandit_cleared} gives the polynomial
\[
    \Pi_\Sigma(q)=256Z_\theta^2\Sigma_\beta(\theta)=35Z_\theta^2+(7+3q-q^2-9q^4)^2
    =116q^8+88q^6+16q^5-20q^4+64q^3+100q^2+112q+84 .
\]
Multiplying \eqref{eq:bandit_b} by $256Z_\theta^2$ and using $Z_\theta\bar\phi_\theta=q/4+q^2/2+q^4$, $Z_\theta J_1=1/4+q^2+q^4$ and \eqref{eq:bandit_cleared} gives
\begin{align*}
    \Pi_b(q)=256Z_\theta^2b_\beta(\theta)
    &=96Z_\theta^2-144Z_\theta\Big(\frac q4+\frac{q^2}{2}+q^4\Big)-16\Big(\frac14+q^2+q^4\Big)(7+3q-q^2-9q^4)\\
    &=96q^8+136q^6-36q^5+12q^4+36q^3+72q^2+144q+68 .
\end{align*}
Multiplying the left side of \eqref{eq:bandit_sign_condition} by $256Z_\theta^3$ and using the first two identities in \eqref{eq:bandit_cleared} gives
\begin{equation}\label{eq:bandit_polynomial}
    256Z_\theta^3\big[(1-\bar\phi_\theta)b_\beta(\theta)-(1-J_1)\Sigma_\beta(\theta)\big]
    =\Big(1+\frac34q+\frac12q^2\Big)\Pi_b(q)-\Big(\frac34+q\Big)\Pi_\Sigma(q)
    =4Z_\theta\,\Pi(q),
\end{equation}
where the last identity follows by expanding both products and dividing by $4Z_\theta$, and
\[
    \Pi(q)=12q^6-11q^5+\frac{29}{4}q^4-2q^3+\frac{11}{2}q+\frac54 .
\]

For $q\ge1$ we group the terms as
\[
    \Pi(q)=q^5(12q-11)+q^3\Big(\frac{29}{4}q-2\Big)+\frac{11}{2}q+\frac54 ,
\]
and each group is positive. For $0<q<1$ we group them as
\[
    \Pi(q)=q^4\Big(12q^2-11q+\frac{29}{4}\Big)+q\Big(\frac{11}{2}-2q^2\Big)+\frac54 .
\]
The quadratic $12q^2-11q+29/4$ has discriminant $121-348<0$ and positive leading coefficient, so it is positive. The factor $11/2-2q^2$ is positive for $q<1$. Hence $\Pi(q)>0$ for every $q>0$. By \eqref{eq:bandit_polynomial} the condition \eqref{eq:bandit_sign_condition} holds at every $\theta$, and the residual \eqref{eq:bandit_residual} is nonpositive. This is \eqref{eq:one_sided_compatibility} on $\Theta=\R$ with $c_0=1$ and $\delta=0$.
\end{proof}

\begin{proof}[\textbf{Proof of part (iv)}]
At $\theta=0$ we have $q=1$ and $Z_0=4$. By \eqref{eq:bandit_moments}, $\bar\phi_0=7/16$ and $J_1(0)=9/16$. By \eqref{eq:bandit_sigma} and \eqref{eq:bandit_b},
\[
    \Sigma_\beta(0)=\frac{35}{256},
    \qquad
    b_\beta(0)=\frac38-\frac{9}{16}\cdot\frac{7}{16}=\frac{96-63}{256}=\frac{33}{256},
    \qquad
    w_0^\beta=\frac{b_\beta(0)}{\Sigma_\beta(0)}=\frac{33}{35}.
\]
By \eqref{eq:bandit_residual}, the residual at the fourth action is
\[
    \frac{7}{16}-\frac{9}{16}\cdot\frac{33}{35}=\frac{245-297}{560}=-\frac{13}{140}.
\]
The comparator is concentrated on this action, so the squared residual under $\nub$ is $(13/140)^2=169/19600$.
\end{proof}

\subsection{\texorpdfstring{Proof of \cref{prop:circle_example}}{Proof of the example with continuous states and actions}}
\label{app:examples_circle}

All quantities depend on the action only through the scalar $y=1-\phi(x,a)\in[0,1]$. Under the uniform exploratory policy the fractional part $u=\{a-x\}$ is uniform on $[0,1)$ for every state $x$. For $u\in[1/4,3/4]$ we have $\min(u,1-u)\ge1/4$, so $\phi=1$ and $y=0$. For $u\in[0,1/4)$ we have $y=1-4u$, and for $u\in(3/4,1)$ we have $y=1-4(1-u)$, and in both cases $y$ is uniform on $(0,1]$. Under exploration, $y$ therefore equals zero with probability $1/2$ and is uniform on $[0,1]$ otherwise, so
\begin{equation}\label{eq:circle_exploration_moments}
    \E_\beta y^k=\frac12\int_0^1y^k\,dy=\frac{1}{2(k+1)}
    \qquad\text{for }k\ge1 .
\end{equation}
Hence $\E_\beta y=1/4$, $\E_\beta y^2=1/6$, $\E_\beta y^3=1/8$ and $\E_\beta y^4=1/10$. The policy density is proportional to $e^{\theta\phi}=e^\theta e^{-\theta y}$, so under $\pi_\theta$ the law of $y$ is the exploration law tilted by $e^{-\theta y}$. Write $\bar y_\theta=\E_{\pi_\theta}y$ and $\overline{y^2}_\theta=\E_{\pi_\theta}y^2$ for the tilted moments, which do not depend on the state.

The states are drawn independently of the actions, so both criteria give $A^{\pi_\theta}=r-\E_{\pi_\theta}[r\mid x]$. The reward is $r=2\phi-\phi^2=1-(1-\phi)^2=1-y^2$, and the score is $\psi_\theta=\phi-\E_{\pi_\theta}[\phi\mid x]=\bar y_\theta-y$. Hence
\begin{equation}\label{eq:circle_advantage_score}
    A^{\pi_\theta}=\overline{y^2}_\theta-y^2,
    \qquad
    \psi_\theta=\bar y_\theta-y .
\end{equation}
Expanding the products in $\Sigma_\beta(\theta)=\E_\beta[(\bar y_\theta-y)^2]$ and $b_\beta(\theta)=\E_\beta[(\bar y_\theta-y)(\overline{y^2}_\theta-y^2)]$ and inserting the moments \eqref{eq:circle_exploration_moments} gives
\begin{equation}\label{eq:circle_quantities}
    \Sigma_\beta(\theta)=\bar y_\theta^2-\frac{\bar y_\theta}{2}+\frac16=\Big(\bar y_\theta-\frac14\Big)^2+\frac{5}{48},
    \qquad
    b_\beta(\theta)=\bar y_\theta\overline{y^2}_\theta-\frac{\bar y_\theta}{6}-\frac{\overline{y^2}_\theta}{4}+\frac18 .
\end{equation}

\begin{proof}[\textbf{Proof of part (i)}]
The first identity in \eqref{eq:circle_quantities} gives $\Sigma_\beta(\theta)\ge5/48$, because the squared term is nonnegative.
\end{proof}

\begin{proof}[\textbf{Proof of part (ii)}]
The comparator draws actions with $\phi=1$, that is, with $y=0$. By \eqref{eq:circle_advantage_score}, these actions have $A^{\pi_\theta}=\overline{y^2}_\theta$ and $\psi_\theta=\bar y_\theta$. With $w^\beta_\theta=b_\beta(\theta)/\Sigma_\beta(\theta)$, the left side of \eqref{eq:one_sided_compatibility} with $c_0=1$ is $\overline{y^2}_\theta-\bar y_\theta b_\beta(\theta)/\Sigma_\beta(\theta)$. Since $\Sigma_\beta(\theta)>0$, it is nonpositive if and only if $\bar y_\theta b_\beta(\theta)-\overline{y^2}_\theta\Sigma_\beta(\theta)\ge0$. Multiplying by $24$ and inserting \eqref{eq:circle_quantities} gives
\begin{equation}\label{eq:circle_condition}
    24\big(\bar y_\theta b_\beta(\theta)-\overline{y^2}_\theta\Sigma_\beta(\theta)\big)=(6\bar y_\theta-4)\overline{y^2}_\theta-4\bar y_\theta^2+3\bar y_\theta .
\end{equation}
It suffices to show that the right side of \eqref{eq:circle_condition} is nonnegative for every $\theta$.

Two monotonicity facts determine the sign. The law of $y$ under $\pi_\theta$ is an exponential family with sufficient statistic $-y$, so
\begin{equation}\label{eq:circle_mean_monotone}
    \frac{d\bar y_\theta}{d\theta}=-\Var_{\pi_\theta}(y)<0 .
\end{equation}
For the second fact, the atom at $y=0$ contributes nothing to $\bar y_\theta$ or $\overline{y^2}_\theta$. Hence
\begin{equation}\label{eq:circle_ratio}
    \frac{\overline{y^2}_\theta}{\bar y_\theta}=\frac{\int_0^1y^2e^{-\theta y}\,dy}{\int_0^1ye^{-\theta y}\,dy},
\end{equation}
which is the mean of $y$ under the density proportional to $ye^{-\theta y}$ on $[0,1]$. This is again an exponential family with sufficient statistic $-y$, so the ratio \eqref{eq:circle_ratio} is nonincreasing in $\theta$. We evaluate both quantities at $\theta=0$ and $\theta=-2$. At $\theta=0$ the policy is uniform, so $\bar y_0=1/4$ and $\overline{y^2}_0/\bar y_0=(1/6)/(1/4)=2/3$. At $\theta=-2$, the integrals $\int_0^1ye^{2y}dy=(e^2+1)/4$ and $\int_0^1y^2e^{2y}dy=(e^2-1)/4$, together with the atom of weight $1/2$ at zero, give
\[
    \bar y_{-2}=\frac{(e^2+1)/8}{1/2+(e^2-1)/4}=\frac12,
    \qquad
    \frac{\overline{y^2}_{-2}}{\bar y_{-2}}=\frac{e^2-1}{e^2+1}=\tanh(1)<\frac45 .
\]
By \eqref{eq:circle_mean_monotone}, $\bar y_\theta\le1/4$ holds exactly when $\theta\ge0$, and $\bar y_\theta\in[1/4,1/2]$ holds exactly when $\theta\in[-2,0]$.

Write $\bar y=\bar y_\theta$ and $\overline{y^2}=\overline{y^2}_\theta$, and split the range of $\bar y$ into four intervals. In each range we replace $\overline{y^2}$ by a bound in the direction that decreases the right side of \eqref{eq:circle_condition}.
\begin{itemize}
\item If $\bar y\le1/4$, then $\theta\ge0$, so the ratio \eqref{eq:circle_ratio} is at most its value $2/3$ at $\theta=0$, and $\overline{y^2}\le2\bar y/3$. The coefficient $6\bar y-4$ is negative, so the right side of \eqref{eq:circle_condition} is at least $(6\bar y-4)(2\bar y/3)-4\bar y^2+3\bar y=\bar y/3>0$.
\item If $1/4\le\bar y\le1/2$, then $\theta\in[-2,0]$, so the ratio is at most its value $\tanh(1)<4/5$ at $\theta=-2$, and $\overline{y^2}\le4\bar y/5$. The coefficient $6\bar y-4$ is negative, so the right side is at least $(6\bar y-4)(4\bar y/5)-4\bar y^2+3\bar y=\bar y(4\bar y-1)/5\ge0$.
\item If $1/2\le\bar y\le2/3$, then $y^2\le y$ on $[0,1]$ gives $\overline{y^2}\le\bar y$. The coefficient $6\bar y-4$ is nonpositive, so the right side is at least $(6\bar y-4)\bar y-4\bar y^2+3\bar y=\bar y(2\bar y-1)\ge0$.
\item If $\bar y\ge2/3$, the coefficient $6\bar y-4$ is nonnegative and Jensen's inequality gives $\overline{y^2}\ge\bar y^2$. The right side is at least $(6\bar y-4)\bar y^2-4\bar y^2+3\bar y=\bar y(6\bar y^2-8\bar y+3)$. The quadratic $6\bar y^2-8\bar y+3$ has discriminant $64-72<0$, so this is positive.
\end{itemize}
The four ranges cover $[0,1]$, so \eqref{eq:circle_condition} is nonnegative for every $\theta$, which proves \eqref{eq:one_sided_compatibility} on $\Theta=\R$ with $c_0=1$ and $\delta=0$.
\end{proof}

\begin{proof}[\textbf{Proof of part (iii)}]
At $\theta=0$ the policy is uniform, so $\bar y_0=1/4$ and $\overline{y^2}_0=1/6$. By \eqref{eq:circle_quantities},
\[
    \Sigma_\beta(0)=\frac{5}{48},
    \qquad
    b_\beta(0)=\frac{1}{24}-\frac{1}{24}-\frac{1}{24}+\frac18=\frac{1}{12},
    \qquad
    w^\beta_0=\frac{1/12}{5/48}=\frac45 .
\]
By \eqref{eq:circle_advantage_score}, the residual of the fit is
\[
    \overline{y^2}_0-y^2-(\bar y_0-y)w_0^\beta=\frac16-y^2-\frac45\Big(\frac14-y\Big)=-\frac{1}{30}+\frac45y-y^2 .
\]
Squaring and inserting the moments \eqref{eq:circle_exploration_moments} for $k=1,\ldots,4$ gives the exploratory mean-square residual
\[
    \mathcal{L}^\beta_0(w^\beta_0)=\frac{1}{900}-\frac{8}{150}\cdot\frac14+\Big(\frac{16}{25}+\frac{1}{15}\Big)\frac16-\frac85\cdot\frac18+\frac{1}{10}=\frac{1+96+10+90-12-180}{900}=\frac{1}{180}.
\]
The comparator draws actions with $y=0$, where the residual equals $-1/30$. The squared residual under $\nub$ is therefore $1/900$.
\end{proof}

\subsection{\texorpdfstring{Proof of \cref{lem:exact_fit}}{Proof of the exact-fit lemma}}
\label{app:exact_fit}

Order $\Sset\times\Aset$ by states and regard functions on it as vectors in $\R^{\abs{\Sset}\abs{\Aset}}$. For each state $s$ let $C_s=I-\mathbf{1}\pi_\theta(\cdot\mid s)^\top\in\R^{\abs{\Aset}\times\abs{\Aset}}$, and let $C_\theta$ be the block-diagonal matrix with blocks $C_s$. The row of $C_s$ indexed by $a$ is $e_a^\top-\pi_\theta(\cdot\mid s)^\top$. Since $\log\pi_\theta(a\mid s)=f_\theta(s,a)-\log\sum_be^{f_\theta(s,b)}$, the score is
\[
    \psi_\theta(s,a)=\nabla_\theta f_\theta(s,a)-\sum_b\pi_\theta(b\mid s)\nabla_\theta f_\theta(s,b),
\]
which is the row of $C_\theta Df_\theta$ indexed by $(s,a)$. Equivalently,
\begin{equation}\label{eq:score_matrix}
    \psi_\theta(s,a)^\top v=(C_\theta Df_\theta v)_{(s,a)}
    \qquad\text{for every }v\in\R^d .
\end{equation}
For a vector $x$, the same computation gives $(C_\theta x)_{(s,a)}=x_{(s,a)}-\sum_b\pi_\theta(b\mid s)x_{(s,b)}$.

Two properties of $\Lambda$ are used below. First, each block of $C_\theta\Lambda$ equals $(I-\mathbf{1}\pi^\top)(I-\mathbf{1}\mathbf{1}^\top/\abs{\Aset})=I-\mathbf{1}\pi^\top-\mathbf{1}\mathbf{1}^\top/\abs{\Aset}+\mathbf{1}(\pi^\top\mathbf{1})\mathbf{1}^\top/\abs{\Aset}=I-\mathbf{1}\pi^\top$, with $\pi=\pi_\theta(\cdot\mid s)$, so
\begin{equation}\label{eq:centering_projection}
    C_\theta\Lambda=C_\theta,
    \qquad
    \Lambda C_\theta^\top=C_\theta^\top .
\end{equation}
Second, let $M=\Lambda Df_\theta$. The range of $M$ lies in the range of $\Lambda$, because $\Lambda M=M$. Conversely, for $x$ in the range of $\Lambda$ with $x\ne0$, the hypothesis gives $x^\top MM^\top x=x^\top\Lambda Df_\theta(Df_\theta)^\top\Lambda x\ge\lambda_f\norm{x}^2>0$, so $x$ is not orthogonal to the range of $MM^\top$. The range of $MM^\top$ is contained in the range of $\Lambda$, and a subspace of the range of $\Lambda$ that no nonzero vector of the range of $\Lambda$ is orthogonal to equals it. Hence
\begin{equation}\label{eq:contrast_range}
    \range(\Lambda Df_\theta)=\range\Lambda .
\end{equation}

\begin{proof}[\textbf{Proof of part (i)}]
Let $Q^{\pi_\theta}$ denote the vector of action values. By \eqref{eq:contrast_range} there is $v\in\R^d$ with $\Lambda Df_\theta v=\Lambda Q^{\pi_\theta}$. By \eqref{eq:score_matrix} and \eqref{eq:centering_projection}, $\psi_\theta(s,a)^\top v=(C_\theta Df_\theta v)_{(s,a)}=(C_\theta\Lambda Df_\theta v)_{(s,a)}=(C_\theta\Lambda Q^{\pi_\theta})_{(s,a)}=(C_\theta Q^{\pi_\theta})_{(s,a)}$. The formula for $C_\theta x$ and \eqref{eq:advantage_centering} then give
\[
    \psi_\theta(s,a)^\top v=(C_\theta Q^{\pi_\theta})_{(s,a)}=Q^{\pi_\theta}(s,a)-\sum_b\pi_\theta(b\mid s)Q^{\pi_\theta}(s,b)=A^{\pi_\theta}(s,a).
\]
Hence $\mathcal{L}^\beta_\theta(v)=0$. The loss is nonnegative, so its minimum value is zero. The minimum-norm minimizer $w^\beta_\theta$ from \eqref{eq:exploratory_closed_form} therefore also has zero loss, that is,
\[
    \sum_{s,a}\sigma_\theta(s,a)\big(A^{\pi_\theta}(s,a)-\psi_\theta(s,a)^\top w^\beta_\theta\big)^2=0 .
\]
Every weight satisfies $\sigma_\theta(s,a)\ge\underline\sigma>0$, so every term vanishes and $\psi_\theta(s,a)^\top w^\beta_\theta=A^{\pi_\theta}(s,a)$ for every pair. The residual in \eqref{eq:one_sided_compatibility} with $c_0=1$ is then zero at every pair, and its mean under any comparator is zero.
\end{proof}

\begin{proof}[\textbf{Proof of part (ii)}]
Let $\operatorname{diag}(\sigma_\theta)$ be the diagonal matrix with entries $\sigma_\theta(s,a)$, and let
\[
    \Omega_\sigma=C_\theta^\top\operatorname{diag}(\sigma_\theta)C_\theta .
\]
By \eqref{eq:score_matrix}, the vector $(\psi_\theta(s,a)^\top v)_{(s,a)}$ equals $C_\theta Df_\theta v$, so
\begin{equation}\label{eq:exact_fit_factor}
    v^\top\Sigma_\beta(\theta)v=\sum_{s,a}\sigma_\theta(s,a)\big(\psi_\theta(s,a)^\top v\big)^2=v^\top(Df_\theta)^\top\Omega_\sigma Df_\theta v
\end{equation}
for every $v$, and $\Sigma_\beta(\theta)=(Df_\theta)^\top\Omega_\sigma Df_\theta$. By \eqref{eq:centering_projection}, $\Omega_\sigma=\Lambda\Omega_\sigma\Lambda$, so $\Sigma_\beta(\theta)=M^\top\Omega_\sigma M$ with $M=\Lambda Df_\theta$. The range of $\Omega_\sigma$ is contained in the range of $\Lambda$, so $\Omega_\sigma^{1/2}\Lambda=\Omega_\sigma^{1/2}$. Let $X=\Omega_\sigma^{1/2}M$. Then $\Sigma_\beta(\theta)=X^\top X$, and $X^\top X$ and $XX^\top$ have the same positive eigenvalues by the singular value decomposition of $X$. It therefore suffices to bound the positive eigenvalues of
\[
    XX^\top=\Omega_\sigma^{1/2}MM^\top\Omega_\sigma^{1/2}\succeq\lambda_f\,\Omega_\sigma^{1/2}\Lambda\Omega_\sigma^{1/2}=\lambda_f\,\Omega_\sigma ,
\]
where the inequality uses $MM^\top\succeq\lambda_f\Lambda$. The eigenvectors of $XX^\top$ for positive eigenvalues lie in its range. By \eqref{eq:contrast_range}, the range of $X$ is $\Omega_\sigma^{1/2}\range\Lambda$, which equals the range of $\Omega_\sigma^{1/2}\Lambda=\Omega_\sigma^{1/2}$. Hence the range of $XX^\top$, which equals the range of $X$, is the range of $\Omega_\sigma^{1/2}$, which equals the range of $\Omega_\sigma$. Let $\mu_\Omega$ be the smallest positive eigenvalue of $\Omega_\sigma$. For $x$ in the range of $\Omega_\sigma$,
\begin{equation}\label{eq:exact_fit_eigen}
    x^\top XX^\top x\ge\lambda_f\,x^\top\Omega_\sigma x\ge\lambda_f\mu_\Omega\norm{x}^2 ,
\end{equation}
so every positive eigenvalue of $\Sigma_\beta(\theta)$ is at least $\lambda_f\mu_\Omega$.

The bound $\mu_\Omega\ge\underline\sigma$ comes from the diagonal weights. Since $\operatorname{diag}(\sigma_\theta)\succeq\underline\sigma I$, we have $x^\top\Omega_\sigma x=\sum_{s,a}\sigma_\theta(s,a)(C_\theta x)_{(s,a)}^2\ge\underline\sigma\norm{C_\theta x}^2$. Thus $\Omega_\sigma x=0$ holds exactly when $C_\theta x=0$, so $\ker\Omega_\sigma=\ker C_\theta$ and the range of $\Omega_\sigma$ is the orthogonal complement of $\ker C_\theta$. A block satisfies $C_sx_s=x_s-(\pi_\theta(\cdot\mid s)^\top x_s)\mathbf{1}=0$ exactly when $x_s$ is a constant vector. Hence $\ker C_\theta$ consists of the vectors that are constant on every block, and the range of $\Omega_\sigma$ consists of the vectors whose blocks satisfy $\mathbf{1}^\top x_s=0$. For such a block, with $\pi=\pi_\theta(\cdot\mid s)$,
\[
    \norm{C_sx_s}^2=\norm{x_s}^2-2(\pi^\top x_s)(\mathbf{1}^\top x_s)+\abs{\Aset}(\pi^\top x_s)^2=\norm{x_s}^2+\abs{\Aset}(\pi^\top x_s)^2\ge\norm{x_s}^2 .
\]
Summing over the blocks gives $\norm{C_\theta x}^2\ge\norm{x}^2$, and therefore $x^\top\Omega_\sigma x\ge\underline\sigma\norm{x}^2$ for every $x$ in the range of $\Omega_\sigma$. This shows $\mu_\Omega\ge\underline\sigma$, and \eqref{eq:exact_fit_eigen} gives the claim.
\end{proof}

\begin{proof}[\textbf{Proof of part (iii)}]
Suppose $\nabla J(\theta)=0$. By \eqref{eq:policy_gradient_identity}, $\E_{\nu^{\pi_\theta}}[A^{\pi_\theta}\psi_\theta]=0$. Take the inner product with the vector $v$ from the proof of part (i), which satisfies $\psi_\theta^\top v=A^{\pi_\theta}$ at every pair. This gives
\[
    0=v^\top\E_{\nu^{\pi_\theta}}\big[A^{\pi_\theta}\psi_\theta\big]=\E_{\nu^{\pi_\theta}}\big[A^{\pi_\theta}\psi_\theta^\top v\big]=\E_{\nu^{\pi_\theta}}\big[(A^{\pi_\theta})^2\big].
\]
The bound $\sigma_\theta(s,a)=d^{\pi_\theta}(s)\beta_\theta(a\mid s)>0$ forces $d^{\pi_\theta}(s)>0$ for every $s$, and the softmax policy $\pi_\theta$ gives positive probability to every action. Hence $\nu^{\pi_\theta}$ charges every pair, and $A^{\pi_\theta}=0$ at every pair. By \eqref{eq:performance_difference}, $J(\pi')-J(\theta)=\kappa\E_{\nu^{\pi'}}[A^{\pi_\theta}]=0$ for every policy $\pi'$. Taking the supremum over $\pi'$ gives $J(\theta)=J^*$.
\end{proof}

\subsection{\texorpdfstring{Proof of \cref{cor:visited_support}}{Proof of exact fits on the visited states}}
\label{app:visited_support}

Write $\Sset_\theta=\{s:d^{\pi_\theta}(s)>0\}$. The proof of part (i) of \cref{lem:exact_fit} applies block by block, so we repeat it on $\Sset_\theta$. The identities \eqref{eq:score_matrix} and \eqref{eq:centering_projection} hold for the rows and blocks of the states in $\Sset_\theta$, and the argument for \eqref{eq:contrast_range} with $Df_{\theta,\Sset_\theta}$ and $\Lambda_{\Sset_\theta}$ in place of $Df_\theta$ and $\Lambda$ gives a vector $v$ with $\Lambda_{\Sset_\theta}Df_{\theta,\Sset_\theta}v=\Lambda_{\Sset_\theta}Q^{\pi_\theta}_{\Sset_\theta}$, where $Q^{\pi_\theta}_{\Sset_\theta}$ is the restriction of the action values to $\Sset_\theta\times\Aset$. As in that proof, $\psi_\theta(s,a)^\top v=A^{\pi_\theta}(s,a)$ for every $s\in\Sset_\theta$ and $a\in\Aset$.

The regression distribution $\sigma_\theta(s,a)=d^{\pi_\theta}(s)\beta_\theta(a\mid s)$ vanishes outside $\Sset_\theta\times\Aset$, so $\mathcal{L}^\beta_\theta(v)=0$. The minimum-norm minimizer $w^\beta_\theta$ therefore also has zero loss. Every weight $\sigma_\theta(s,a)$ with $s\in\Sset_\theta$ is positive, because $\beta_\theta(a\mid s)>0$, so $\psi_\theta(s,a)^\top w^\beta_\theta=A^{\pi_\theta}(s,a)$ for every $s\in\Sset_\theta$ and $a\in\Aset$. A comparator with $d^{\pib}(\Sset_\theta)=1$ satisfies $\nub(\Sset_\theta\times\Aset)=1$, so the residual in \eqref{eq:one_sided_compatibility} with $c_0=1$ vanishes $\nub$-almost surely and its mean is zero.

Finally we check $d^{\pib}(\Sset_\theta)=1$ under the standing assumptions. The softmax policy $\pi_\theta$ gives positive probability to every action. In the discounted setting, $d^{\pib}_\gamma(s)>0$ means that some path $s_0,a_0,\ldots,s_t=s$ with $\rho(s_0)>0$ has positive probability under $\pib$. Every action on this path has positive probability under $\pi_\theta$ and every transition on it has positive probability, so the same path has positive probability under $\pi_\theta$ and $d^{\pi_\theta}_\gamma(s)>0$. In the average-reward setting, $\pi_\theta$ has a unique stationary distribution, whose support $\Sset_\theta$ is its recurrent class and is closed under $P_{\pi_\theta}$. Since every action has positive probability under $\pi_\theta$, the set $\Sset_\theta$ is closed under $P(\cdot\mid s,a)$ for every $s\in\Sset_\theta$ and $a\in\Aset$. The chain of $\pib$ started in $\Sset_\theta$ therefore stays in $\Sset_\theta$, so $\Sset_\theta$ contains a recurrent class of $\pib$. The comparator has a unique stationary distribution, hence a single recurrent class, which is the support of $d^{\pib}_{\av}$. This class lies in $\Sset_\theta$, so $d^{\pib}(\Sset_\theta)=1$.

\subsection{\texorpdfstring{Proof of \cref{thm:neural_actor}}{Proof of the two-layer tanh result}}
\label{app:neural_actor}

For $\theta=(U,W)$ write $h_s=\tanh(Ux_s)\in\R^m$, so that $f_\theta(s,a)=W_a^\top h_s/\sqrt m$ by \eqref{eq:neural_logits}. Every entry of $h_s$ lies in $[-1,1]$, so $\norm{h_s}\le\sqrt m$. On $\Theta_{\textnormal{net}}$ we have $\norm{U-U_0}_F\le\varrho_{\textnormal{net}}\sqrt m$ and $\norm{W}_F\le\varrho_{\textnormal{net}}\sqrt m\le\sqrt m$, because $\varrho_{\textnormal{net}}\le1$.

\begin{proof}[\textbf{Proof of part (i)}]
Fix $\theta\in\Theta_{\textnormal{net}}$. The function $\tanh$ is $1$-Lipschitz and acts entrywise, and $\norm{x_s}\le1$. The row of $\Upsilon_U-\Upsilon_{U_0}$ for state $s$ therefore satisfies
\[
    \frac{\norm{\tanh(Ux_s)-\tanh(U_0x_s)}}{\sqrt m}\le\frac{\norm{(U-U_0)x_s}}{\sqrt m}\le\frac{\norm{U-U_0}_F}{\sqrt m}\le\varrho_{\textnormal{net}} .
\]
The matrix has $\abs{\Sset}$ rows, so its operator norm is at most its Frobenius norm, and
\begin{equation}\label{eq:neural_feature_perturbation}
    \norm{\Upsilon_U-\Upsilon_{U_0}}\le\sqrt{\abs{\Sset}}\,\varrho_{\textnormal{net}}\le\frac{\sqrt{\lambda_{\textnormal{net}}}}{2},
\end{equation}
where the last step uses the definition of $\varrho_{\textnormal{net}}$. The matrix $\Upsilon_{U_0}$ has $\abs{\Sset}\le m$ rows, and $\Upsilon_{U_0}\Upsilon_{U_0}^\top\succeq\lambda_{\textnormal{net}}I$ means that its $\abs{\Sset}$-th singular value is at least $\sqrt{\lambda_{\textnormal{net}}}$. By Weyl's inequality for singular values, a perturbation changes each singular value by at most its operator norm. With \eqref{eq:neural_feature_perturbation}, the $\abs{\Sset}$-th singular value of $\Upsilon_U$ is at least $\sqrt{\lambda_{\textnormal{net}}}/2$, so
\begin{equation}\label{eq:neural_feature_gram}
    \Upsilon_U\Upsilon_U^\top\succeq\frac{\lambda_{\textnormal{net}}}{4}I .
\end{equation}

By \eqref{eq:neural_logits}, the derivative of $f_\theta(s,a)$ with respect to the row $W_{a'}$ is $h_s/\sqrt m$ if $a'=a$ and zero otherwise. Order the rows of $Df_\theta$ by action and split its columns into those for $U$ and those for $W$, so that $Df_\theta=[D_U\;D_W]$. The rows of $D_W$ for a fixed action $a$ form $\Upsilon_U$ in the columns of $W_a$ and vanish elsewhere, so $D_W$ is block diagonal with $\abs{\Aset}$ copies of $\Upsilon_U$. Hence
\[
    Df_\theta(Df_\theta)^\top=D_UD_U^\top+D_WD_W^\top\succeq D_WD_W^\top=I_{\abs{\Aset}}\otimes\Upsilon_U\Upsilon_U^\top\succeq\frac{\lambda_{\textnormal{net}}}{4}I
\]
by \eqref{eq:neural_feature_gram}. Reordering the rows by states, as in \cref{lem:exact_fit}, is a permutation and preserves this bound, and $\Lambda^2=\Lambda$ then gives the hypothesis of \cref{lem:exact_fit}. Finally, $\sigma_\theta(s,a)=d^{\pi_\theta}(s)\beta_\theta(a\mid s)\ge\underline d\,\underline\beta$. \cref{lem:exact_fit}(i) and (ii) with $\lambda_f=\lambda_{\textnormal{net}}/4$ and $\underline\sigma=\underline d\,\underline\beta$ give \eqref{eq:one_sided_compatibility} at $\theta$ with $c_0=1$ and $\delta=0$, and the eigenvalue bound $\mu_\beta=\lambda_{\textnormal{net}}\underline d\,\underline\beta/4$. Since $\theta\in\Theta_{\textnormal{net}}$ was arbitrary, both assumptions hold on $\Theta_{\textnormal{net}}$.
\end{proof}

\begin{proof}[\textbf{Proof of part (ii)}]
Fix $\theta\in\Theta_{\textnormal{net}}$, a pair $(s,a)$ and a direction $\tilde\theta=(\tilde U,\tilde W)$ with $\norm{\tilde U}_F^2+\norm{\tilde W}_F^2=1$. Let $\tilde x_s=\tilde Ux_s$, so that $\norm{\tilde x_s}\le\norm{\tilde U}_F$. Let $h'_s$ and $h''_s$ be the vectors of first and second derivatives of $\tanh$ at $Ux_s$, whose entries lie in $[-1,1]$. Differentiating $t\mapsto f_{\theta+t\tilde\theta}(s,b)=(W_b+t\tilde W_b)^\top\tanh((U+t\tilde U)x_s)/\sqrt m$ once and twice at $t=0$ gives
\begin{equation}\label{eq:neural_directional}
    (f'_s)_b=\frac{\tilde W_b^\top h_s+W_b^\top(h'_s\odot\tilde x_s)}{\sqrt m},
    \qquad
    (f''_s)_b=\frac{2\tilde W_b^\top(h'_s\odot\tilde x_s)+W_b^\top(h''_s\odot\tilde x_s\odot\tilde x_s)}{\sqrt m},
\end{equation}
where $f'_s$ and $f''_s$ are the vectors indexed by $b\in\Aset$. We bound their norms. In the first vector, the part $\tilde Wh_s/\sqrt m$ has norm at most $\norm{\tilde W}_F\norm{h_s}/\sqrt m\le\norm{\tilde W}_F$. The part $W(h'_s\odot\tilde x_s)/\sqrt m$ has norm at most $\norm{W}_F\norm{\tilde x_s}/\sqrt m\le\norm{\tilde U}_F$. In the second vector, the first part has norm at most $2\norm{\tilde W}_F\norm{\tilde U}_F/\sqrt m$, and the second part has norm at most $\norm{W}_F\norm{\tilde x_s\odot\tilde x_s}/\sqrt m\le\norm{\tilde x_s}^2\le\norm{\tilde U}_F^2$. Using $\norm{\tilde W}_F+\norm{\tilde U}_F\le\sqrt2$, $\norm{\tilde W}_F\norm{\tilde U}_F\le1/2$ and $m\ge1$, we obtain
\begin{equation}\label{eq:neural_directional_bounds}
    \norm{f'_s}\le\sqrt2,
    \qquad
    \norm{f''_s}\le1+1=2 .
\end{equation}
Write $\pi=\pi_\theta(\cdot\mid s)$. Since $\log\pi_\theta(a\mid s)=f_\theta(s,a)-\log\sum_be^{f_\theta(s,b)}$, the first two directional derivatives of $\log\pi_\theta(a\mid s)$ are
\begin{equation}\label{eq:neural_log_policy}
    \psi_\theta(s,a)^\top\tilde\theta=(e_a-\pi)^\top f'_s,
    \qquad
    \tilde\theta^\top\nabla_\theta\psi_\theta(s,a)\,\tilde\theta=(e_a-\pi)^\top f''_s-\Var_{b\sim\pi}\big((f'_s)_b\big),
\end{equation}
where the variance arises from differentiating the weights $\pi_b$ inside $\sum_b\pi_b(f'_s)_b$. The vector $e_a-\pi$ has squared norm $(1-\pi_a)^2+\sum_{b\ne a}\pi_b^2\le2$, as in the proof of \cref{cor:tabular}. The first identity in \eqref{eq:neural_log_policy}, the Cauchy--Schwarz inequality and \eqref{eq:neural_directional_bounds} give $\abs{\psi_\theta(s,a)^\top\tilde\theta}\le\sqrt2\cdot\sqrt2=2$. Taking the supremum over unit directions gives $\norm{\psi_\theta(s,a)}\le2$. In the second identity, the variance is at most $\max_b(f'_s)_b^2\le\norm{f'_s}^2\le2$, so
\[
    \abs{\tilde\theta^\top\nabla_\theta\psi_\theta(s,a)\,\tilde\theta}\le\sqrt2\cdot2+2<5 .
\]
The matrix $\nabla_\theta\psi_\theta(s,a)$ is the Hessian of $\log\pi_\theta(a\mid s)$ and hence symmetric, so its operator norm equals the supremum of the left side over unit directions and is below $5$. For $\theta,\theta'\in\Theta_{\textnormal{net}}$ the segment between them lies in the convex set $\Theta_{\textnormal{net}}$, and
\[
    \norm{\psi_\theta(s,a)-\psi_{\theta'}(s,a)}=\Big\|\int_0^1\nabla_\theta\psi_{\theta'+t(\theta-\theta')}(s,a)\,(\theta-\theta')\,dt\Big\|\le5\norm{\theta-\theta'} ,
\]
which is the pointwise Lipschitz bound with $L_\psi=5$. Together with $\norm{\psi_\theta(s,a)}\le2$, \cref{rem:bounded_scores} gives \cref{ass:score_moments} with $G=R=2$ and $L_\psi=5$. At $\theta_0$ the readout $W$ is zero, so all logits vanish and $\pi_{\theta_0}(\cdot\mid s)$ is uniform. As in the proof of \cref{cor:tabular}, this gives $\Dpot(\theta_0)\le\log\abs{\Aset}$ for every comparator.
\end{proof}

\begin{proof}[\textbf{Proof of part (iii)}]
The constants $G=R=2$, $L_\psi=5$, $\mu_\beta$ and $D_0=\log\abs{\Aset}$ from parts (i) and (ii) do not depend on $K$, so the parameters $H$, $N$, $\eta$ and $\alpha$ of \cref{thm:main_algorithm} are well defined. We show by induction on $k$ that $\theta_k\in\Theta_{\textnormal{net}}$ for $0\le k\le K$ on every sample path. The case $k=0$ holds because $\theta_0$ is the center of the ball.

Suppose $\theta_0,\ldots,\theta_k\in\Theta_{\textnormal{net}}$ for some $k<K$. In each outer iteration $i\le k$, part (ii) gives $\norm{\psi_j}\le2=G$ for every sampled score, and $\eta\le\eta_0=1/(8R^2)=1/32$. The targets $c_j=2\omega_jY_j$ satisfy $\abs{c_j}\le C_H$, because $\abs{Y_j}\le R_{\max}/(1-\gamma)$ for discounted reward and $\abs{Y_j}\le HR_{\max}$ for average reward. Let $y_j=\psi_j^\top w_j$ and $e_j=c_j-y_j$, so that \eqref{eq:exploratory_inner_update} reads $w_{j+1}=w_j+\eta e_j\psi_j$. Expanding the square and using $\psi_j^\top w_j=c_j-e_j$,
\[
    \norm{w_{j+1}}^2-\norm{w_j}^2=2\eta e_j(c_j-e_j)+\eta^2\norm{\psi_j}^2e_j^2=2\eta c_je_j-\eta\big(2-\eta\norm{\psi_j}^2\big)e_j^2 .
\]
The coefficient $\kappa_j=2-\eta\norm{\psi_j}^2$ satisfies $\kappa_j\ge2-4/32=15/8$. As a function of $e_j$, the right side is a concave quadratic with maximum $\eta c_j^2/\kappa_j$, so $\norm{w_{j+1}}^2-\norm{w_j}^2\le8\eta C_H^2/15$. Summing over $j<N$ from $w_0=0$,
\begin{equation}\label{eq:neural_estimate_bound}
    \norm{\widehat w_i}=\norm{w_N}\le\Big(\frac{8N\eta C_H^2}{15}\Big)^{1/2}
    \qquad\text{for }i\le k .
\end{equation}
Since $W_0=0$, the Euclidean distance on parameters is $\norm{\theta-\theta_0}^2=\norm{U-U_0}_F^2+\norm{W}_F^2$, and $\Theta_{\textnormal{net}}$ is the ball of radius $\varrho_{\textnormal{net}}\sqrt m$ around $\theta_0$. By the update $\theta_{i+1}=\theta_i+\alpha\widehat w_i$, the triangle inequality and \eqref{eq:neural_estimate_bound},
\[
    \norm{\theta_{k+1}-\theta_0}\le\sum_{i=0}^{k}\alpha\norm{\widehat w_i}\le K\alpha\Big(\frac{8N\eta C_H^2}{15}\Big)^{1/2}=\alpha_0\Big(\frac{8KN\eta C_H^2}{15}\Big)^{1/2} .
\]
The width condition $m\ge8\alpha_0^2KN\eta C_H^2/(15\varrho_{\textnormal{net}}^2)$ is equivalent to $\alpha_0(8KN\eta C_H^2/15)^{1/2}\le\varrho_{\textnormal{net}}\sqrt m$, so $\theta_{k+1}\in\Theta_{\textnormal{net}}$. This completes the induction.

All iterates therefore lie in the convex set $\Theta_{\textnormal{net}}$, which contains $\theta_0$. Part (i) supplies \cref{ass:one_sided_compatibility,ass:exploratory_conditioning} on $\Theta_{\textnormal{net}}$ with $c_0=1$ and $\delta=0$. Part (ii) supplies \cref{ass:score_moments} and $\Dpot(\theta_0)\le\log\abs{\Aset}$. For average reward, \cref{ass:mixing} holds on $\Theta_{\textnormal{net}}$ by hypothesis. These are all the hypotheses of \cref{thm:main_algorithm} with $\Theta=\Theta_{\textnormal{net}}$, which gives the conclusion.
\end{proof}

\subsection{\texorpdfstring{Proof of \cref{prop:linear_mixture}}{Proof of the linear MDP example}}
\label{app:linear_mixture}

Three consequences of the model \eqref{eq:linear_mixture} are used in all parts. For every bounded function $V$ on $\Sset$,
\begin{equation}\label{eq:mixture_transition}
    P_aV(s)=\int V(s')\,P(ds'\mid s,a)=\sum_{j=1}^d\phi_j(s,a)\int V\,dP_j .
\end{equation}
The policy has density $\exp(\theta^\top\phi(s,a))/Z_\theta(s)$ with respect to $\beta(\cdot\mid s)$, where $Z_\theta(s)=\E_{a\sim\beta(\cdot\mid s)}[\exp(\theta^\top\phi(s,a))]$, and $\beta$ does not depend on $\theta$. Differentiating the logarithm of this density gives
\begin{equation}\label{eq:mixture_score}
    \psi_\theta(s,a)=\phi(s,a)-\bar\phi_\theta(s),
    \qquad
    \bar\phi_\theta(s)=\nabla_\theta\log Z_\theta(s)=\E_{\pi_\theta}[\phi\mid s].
\end{equation}
For every policy $\pi$, integrating \eqref{eq:linear_mixture} over $a\sim\pi(\cdot\mid s)$ gives $P_\pi(\cdot\mid s)=\sum_j\E_\pi[\phi_j\mid s]P_j$. The weights $\E_\pi[\phi_j\mid s]$ are nonnegative and sum to one, because $\phi$ takes values in the probability simplex. Each $P_j$ lies between $\ell_-\rho_{\textnormal{ref}}$ and $\ell_+\rho_{\textnormal{ref}}$, and therefore so does the convex combination,
\begin{equation}\label{eq:mixture_kernel_bounds}
    \ell_-\rho_{\textnormal{ref}}\le P_\pi(\cdot\mid s)\le\ell_+\rho_{\textnormal{ref}}
    \qquad\text{for every }s .
\end{equation}
For average reward, stationarity gives $d^\pi_{\av}(E)=\int P_\pi(E\mid s)\,d^\pi_{\av}(ds)$, and \eqref{eq:mixture_kernel_bounds} gives $\ell_-\rho_{\textnormal{ref}}\le d^\pi_{\av}\le\ell_+\rho_{\textnormal{ref}}$. For discounted reward, the definition of $d^\pi_\gamma$ gives $d^\pi_\gamma=(1-\gamma)\rho+\gamma d^\pi_\gamma P_\pi$, and \eqref{eq:mixture_kernel_bounds} gives $(1-\gamma)\rho+\gamma\ell_-\rho_{\textnormal{ref}}\le d^\pi_\gamma\le(1-\gamma)\rho+\gamma\ell_+\rho_{\textnormal{ref}}$. Since $\ell_-\le1\le\ell_+$, both settings give
\begin{equation}\label{eq:mixture_state_bounds}
    \ell_-m_\chi\le d^\pi\le\ell_+m_\chi
    \qquad\text{for every policy }\pi ,
\end{equation}
so all state distributions $d^\pi$ have the same null sets as $m_\chi$.

\begin{proof}[\textbf{Proof of part (i)}]
Let $V=V^{\pi_\theta}$. In the discounted setting, the definition of $Q^{\pi_\theta}$, the reward model \eqref{eq:linear_mixture} and \eqref{eq:mixture_transition} give
\[
    Q^{\pi_\theta}(s,a)=r(s,a)+\gamma P_aV(s)=\sum_j\phi_j(s,a)\Big(r_j+\gamma\int V\,dP_j\Big)=\phi(s,a)^\top\vartheta_\theta .
\]
In the average-reward setting, the same computation gives $Q^{\pi_\theta}(s,a)=r(s,a)-J_{\av}(\theta)+P_aV(s)=\phi(s,a)^\top\vartheta_\theta-J_{\av}(\theta)$. In both settings \eqref{eq:advantage_centering} removes the constant $J_{\av}(\theta)$, and \eqref{eq:mixture_score} gives
\begin{equation}\label{eq:mixture_advantage}
    A^{\pi_\theta}(s,a)=\phi(s,a)^\top\vartheta_\theta-\E_{\pi_\theta}[\phi\mid s]^\top\vartheta_\theta=\psi_\theta(s,a)^\top\vartheta_\theta .
\end{equation}
Hence $\mathcal{L}^\beta_\theta(\vartheta_\theta)=0$. The loss is nonnegative, so every minimizer has zero loss, and in particular $w^\beta_\theta$ satisfies $\psi_\theta^\top w^\beta_\theta=A^{\pi_\theta}$ almost surely under $\sigma_\theta$.

The comparator distribution is absolutely continuous with respect to $\sigma_\theta$. Let $\pib$ satisfy $\Dpot(\theta_0)<\infty$. Then $\KL(\pib(\cdot\mid s)\,\|\,\pi_{\theta_0}(\cdot\mid s))<\infty$ for $d^{\pib}$-almost every $s$, which forces $\pib(\cdot\mid s)\ll\pi_{\theta_0}(\cdot\mid s)$. The policy $\pi_{\theta_0}(\cdot\mid s)$ has a density with respect to $\beta(\cdot\mid s)$, so $\pib(\cdot\mid s)\ll\beta(\cdot\mid s)$ for $d^{\pib}$-almost every $s$. For the states, let $E$ be a set with $d^{\pi_\theta}(E)=0$. The lower bound in \eqref{eq:mixture_state_bounds} gives $m_\chi(E)=0$, and the upper bound applied to $\pib$ gives $d^{\pib}(E)=0$. Hence $d^{\pib}\ll d^{\pi_\theta}$. Now let $F$ be a set of pairs with $\sigma_\theta(F)=0$, and let $F_s=\{a:(s,a)\in F\}$. Then $\beta(F_s\mid s)=0$ for $d^{\pi_\theta}$-almost every $s$, hence for $d^{\pib}$-almost every $s$, hence $\pib(F_s\mid s)=0$ for $d^{\pib}$-almost every $s$. Integrating over $d^{\pib}$ gives $\nub(F)=0$, so $\nub\ll\sigma_\theta$.

The residual $A^{\pi_\theta}-\psi_\theta^\top w^\beta_\theta$ vanishes outside a $\sigma_\theta$-null set, which is also $\nub$-null. Therefore $\E_{\nub}[A^{\pi_\theta}-\psi_\theta^\top w_\theta^\beta]=0$, which is \eqref{eq:one_sided_compatibility} with $c_0=1$ and $\delta=0$.
\end{proof}

\begin{proof}[\textbf{Proof of part (ii)}]
Fix $s$ and write $\bar\phi_\beta(s)=\E_\beta[\phi\mid s]$. By \eqref{eq:mixture_score}, expanding $\phi-\bar\phi_\theta=(\phi-\bar\phi_\beta)+(\bar\phi_\beta-\bar\phi_\theta)$ and using $\E_\beta[\phi-\bar\phi_\beta\mid s]=0$ gives
\[
    \E_{a\sim\beta(\cdot\mid s)}\big[\psi_\theta\psi_\theta^\top\big]
    =\Cov_\beta(\phi\mid s)+(\bar\phi_\beta(s)-\bar\phi_\theta(s))(\bar\phi_\beta(s)-\bar\phi_\theta(s))^\top
    \succeq\Cov_\beta(\phi\mid s).
\]
Integrating over $s\sim d^{\pi_\theta}$ and using $d^{\pi_\theta}\ge\ell_-m_\chi$ from \eqref{eq:mixture_state_bounds} together with $\Cov_\beta(\phi\mid s)\succeq0$ gives
\begin{equation}\label{eq:mixture_sigma_lower}
    \Sigma_\beta(\theta)\succeq\int\Cov_\beta(\phi\mid s)\,d^{\pi_\theta}(ds)\succeq\ell_-\int\Cov_\beta(\phi\mid s)\,m_\chi(ds)=\ell_-C_\phi .
\end{equation}

The matrices $\Sigma_\beta(\theta)$ and $C_\phi$ have the same kernel. If $v\in\ker\Sigma_\beta(\theta)$, then \eqref{eq:mixture_sigma_lower} gives $0=v^\top\Sigma_\beta(\theta)v\ge\ell_-v^\top C_\phi v\ge0$, so $v^\top C_\phi v=0$ and $v\in\ker C_\phi$ because $C_\phi$ is positive semidefinite. Conversely, let $v\in\ker C_\phi$. Then $\int\Var_\beta(v^\top\phi\mid s)\,m_\chi(ds)=v^\top C_\phi v=0$, so for $m_\chi$-almost every $s$ the function $v^\top\phi(s,\cdot)$ equals a constant $c(s)$ almost surely under $\beta(\cdot\mid s)$. Since $\pi_\theta(\cdot\mid s)\ll\beta(\cdot\mid s)$, the same holds under $\pi_\theta(\cdot\mid s)$, so $v^\top\bar\phi_\theta(s)=c(s)$ and $v^\top\psi_\theta(s,\cdot)=0$ almost surely under $\beta(\cdot\mid s)$. The upper bound in \eqref{eq:mixture_state_bounds} gives $d^{\pi_\theta}\ll m_\chi$. Hence $v^\top\psi_\theta=0$ almost surely under $\sigma_\theta$, so $v^\top\Sigma_\beta(\theta)v=0$ and $v\in\ker\Sigma_\beta(\theta)$.

The two symmetric matrices have the same kernel and therefore the same range. For $v$ in this range, \eqref{eq:mixture_sigma_lower} and the definition of $\lambda_\phi$ give $v^\top\Sigma_\beta(\theta)v\ge\ell_-v^\top C_\phi v\ge\ell_-\lambda_\phi\norm{v}^2$, which is \cref{ass:exploratory_conditioning} with $\mu_\beta=\ell_-\lambda_\phi$.
\end{proof}

\begin{proof}[\textbf{Proof of part (iii)}]
The features and their mean $\bar\phi_\theta(s)$ lie in the probability simplex. For two points $x,y$ of the simplex, $\norm{x-y}^2=\sum_j(x_j-y_j)^2\le\max_j\abs{x_j-y_j}\sum_j\abs{x_j-y_j}\le1\cdot2$, so \eqref{eq:mixture_score} gives $\norm{\psi_\theta}\le\sqrt2$. For the Lipschitz constant, the policy is an exponential family in $\theta$, so the Jacobian of $\psi_\theta(s,a)$ is $-\nabla_\theta\bar\phi_\theta(s)=-\Cov_{\pi_\theta}(\phi\mid s)$. For a unit vector $v$, $v^\top\Cov_{\pi_\theta}(\phi\mid s)v$ is the variance of $v^\top\phi$, which is a convex combination of the entries of $v$ and hence lies in an interval of length $\max_jv_j-\min_jv_j\le\sqrt2$. Its variance is at most $2/4=1/2$, so the operator norm of the Jacobian is at most $1/2$. The mean value theorem along segments then gives a pointwise Lipschitz bound with $L_\psi=1/2$, and \cref{rem:bounded_scores} gives \cref{ass:score_moments} with $G=R=\sqrt2$.
\end{proof}

\begin{proof}[\textbf{Proof of part (iv)}]
By \eqref{eq:mixture_score}, $\psi_\theta(s,a)-\psi_\theta(s,a^*(s))=\phi(s,a)-\phi(s,a^*(s))$, because $\bar\phi_\theta(s)$ does not depend on the action. The Lipschitz property of $\phi(s,\cdot)$ therefore gives \cref{ass:action_lipschitz} with $L_a=L_\phi$ for every $\theta$. Part (iii) bounds the score by $\sqrt2$ and its Lipschitz constant in $\theta$ by $1/2$ at every pair. Averaging these pointwise bounds under the probability measure $d^{\pi^*}\otimes\pib_\epsilon$, as in \cref{rem:bounded_scores}, gives part (i) of \cref{ass:score_moments} under that measure with $G=\sqrt2$ and $L_\psi=1/2$.

For the initial policy, $\norm{\phi}\le1$ gives $e^{-\norm{\theta_0}}\le\exp(\theta_0^\top\phi(s,a))\le e^{\norm{\theta_0}}$, and hence $Z_{\theta_0}(s)\le e^{\norm{\theta_0}}$. The density of $\pi_{\theta_0}(\cdot\mid s)$ with respect to $\varpi$ is $\exp(\theta_0^\top\phi(s,a))\beta(a\mid s)/Z_{\theta_0}(s)$, which is at least $b_0e^{-2\norm{\theta_0}}$ on $\Aset_{\bar\epsilon_a}(s)$.

For compatibility at $\pi^*$, fix $\theta\in\R^d$, let $v=w^\beta_\theta-\vartheta_\theta$ and $u(s,a)=\psi_\theta(s,a)^\top v$. By \eqref{eq:mixture_advantage},
\begin{equation}\label{eq:mixture_residual_u}
    A^{\pi_\theta}(s,a)-\psi_\theta(s,a)^\top w^\beta_\theta=-u(s,a)
    \qquad\text{for every pair }(s,a).
\end{equation}
The proof of part (i) shows that this residual vanishes almost surely under $\sigma_\theta=d^{\pi_\theta}\otimes\beta$. By Fubini's theorem, the set $\Sset_0$ of states $s$ at which $u(s,\cdot)=0$ almost surely under $\beta(\cdot\mid s)$ has full $d^{\pi_\theta}$-measure. For $s\in\Sset_0$, the function $u(s,\cdot)=(\phi(s,\cdot)-\bar\phi_\theta(s))^\top v$ is continuous on $\Aset$ because $\phi(s,\cdot)$ is Lipschitz. For every $\epsilon\in(0,\bar\epsilon_a]$ the lower bounds on $\beta$ and on $\varpi(\Aset_\epsilon(s))$ give
\[
    \beta\big(\Aset_\epsilon(s)\mid s\big)\ge b_0\,\varpi\big(\Aset_\epsilon(s)\big)\ge b_0c_\Aset\epsilon^{d_\Aset}>0,
\]
so $\Aset_\epsilon(s)$ contains a point $a_\epsilon$ with $u(s,a_\epsilon)=0$. Since $\norm{a_\epsilon-a^*(s)}\le\epsilon$, continuity gives $u(s,a^*(s))=\lim_{\epsilon\to0}u(s,a_\epsilon)=0$ for every $s\in\Sset_0$.

The set $\Sset_0$ also has full $d^{\pi^*}$-measure. The policy $\pi^*$ is a Markov kernel whose weights $\phi_j(s,a^*(s))$ are nonnegative and sum to one, so \eqref{eq:mixture_kernel_bounds} and the bounds on the state distribution that follow it hold for $\pi^*$. The argument in the proof of part (i) that gives $d^{\pib}\ll d^{\pi_\theta}$ uses only these bounds, and it gives $d^{\pi^*}\ll d^{\pi_\theta}$. The complement of $\Sset_0$ is therefore $d^{\pi^*}$-null, and \eqref{eq:mixture_residual_u} gives
\[
    \E_{s\sim d^{\pi^*}}\big[A^{\pi_\theta}(s,a^*(s))-\psi_\theta(s,a^*(s))^\top w^\beta_\theta\big]=-\E_{s\sim d^{\pi^*}}\big[u(s,a^*(s))\big]=0,
\]
which is \eqref{eq:one_sided_compatibility} for $\pib=\pi^*$ with $c_0=1$ and $\delta^*=0$.
\end{proof}

\section{\texorpdfstring{Proofs for Section~\ref{sec:experiments}}{Proofs for the experiments}}
\label{app:experiment_proofs}

\subsection{\texorpdfstring{Proof of \cref{prop:experiment_certificate}}{Proof of the certificate for the two-state problem}}
\label{app:experiment_certificate}

The regression quantities depend on $\theta$ only through three policy probabilities. Write
\[
    \bar\phi_1=\pi_\theta(a_3\mid s_1),
    \qquad
    p_2=\pi_\theta(a_2\mid s_2),
    \qquad
    \bar\phi_2=2\big(\pi_\theta(a_3\mid s_2)-\pi_\theta(a_1\mid s_2)\big).
\]
By \eqref{eq:experiment_logits}, the derivatives of the logits with respect to $\theta$ are $(0,0,1)$ at $s_1$ and $(-2,0,2)$ at $s_2$. Their means under $\pi_\theta$ are $\bar\phi_1$ and $\bar\phi_2$. The score of a softmax policy is the logit derivative minus its mean, so
\begin{equation}\label{eq:experiment_score}
    \psi_\theta(s_1,\cdot)=(-\bar\phi_1,\,-\bar\phi_1,\,1-\bar\phi_1),
    \qquad
    \psi_\theta(s_2,\cdot)=(-2-\bar\phi_2,\,-\bar\phi_2,\,2-\bar\phi_2).
\end{equation}
The transitions do not depend on the action, so $A^{\pi_\theta}(s,a)=r(s,a)-\sum_{a'}\pi_\theta(a'\mid s)r(s,a')$ for both criteria. The mean rewards under $\pi_\theta$ are $5\bar\phi_1$ at $s_1$ and $\pi_\theta(a_1\mid s_2)+\pi_\theta(a_3\mid s_2)=1-p_2$ at $s_2$, so
\begin{equation}\label{eq:experiment_advantage}
    A^{\pi_\theta}(s_1,\cdot)=(-5\bar\phi_1,\,-5\bar\phi_1,\,5-5\bar\phi_1),
    \qquad
    A^{\pi_\theta}(s_2,\cdot)=(p_2,\,-(1-p_2),\,p_2).
\end{equation}
Under $\sigma_\theta$ the state is uniform on $\{s_1,s_2\}$ and the action is uniform on the three actions. We average $\psi_\theta^2$ and $\psi_\theta A^{\pi_\theta}$ over the actions at each state. At $s_1$, \eqref{eq:experiment_score} and \eqref{eq:experiment_advantage} give
\[
    \frac13\sum_a\psi_\theta(s_1,a)^2=\frac{2\bar\phi_1^2+(1-\bar\phi_1)^2}{3},
    \qquad
    \frac13\sum_a\psi_\theta(s_1,a)A^{\pi_\theta}(s_1,a)=\frac{5\big(2\bar\phi_1^2+(1-\bar\phi_1)^2\big)}{3}.
\]
At $s_2$ they give
\[
    \frac13\sum_a\psi_\theta(s_2,a)^2=\frac{(2+\bar\phi_2)^2+\bar\phi_2^2+(2-\bar\phi_2)^2}{3}=\frac83+\bar\phi_2^2
\]
and
\[
    \frac13\sum_a\psi_\theta(s_2,a)A^{\pi_\theta}(s_2,a)=\frac{-(2+\bar\phi_2)p_2+\bar\phi_2(1-p_2)+(2-\bar\phi_2)p_2}{3}=\bar\phi_2\Big(\frac13-p_2\Big).
\]
With $\Xi=(2\bar\phi_1^2+(1-\bar\phi_1)^2)/3$, averaging over the two states gives
\begin{equation}\label{eq:experiment_regression}
    2\Sigma_\beta(\theta)=\Xi+\frac83+\bar\phi_2^2,
    \qquad
    2b_\beta(\theta)=5\Xi+\bar\phi_2\Big(\frac13-p_2\Big).
\end{equation}
The comparator takes $a_3$ at both states, and its state distribution is uniform. By \eqref{eq:experiment_score} and \eqref{eq:experiment_advantage}, the comparator score $g_\theta$ and the comparator advantage $\Gamma_\theta=\E_{\nub}[A^{\pi_\theta}]$ are
\begin{equation}\label{eq:experiment_comparator}
    2g_\theta=(1-\bar\phi_1)+(2-\bar\phi_2),
    \qquad
    2\Gamma_\theta=5(1-\bar\phi_1)+p_2 .
\end{equation}
Two elementary bounds are used repeatedly. Since $\bar\phi_1\in[0,1]$ and the probabilities at $s_2$ sum to one,
\begin{equation}\label{eq:experiment_ranges}
    \Xi=\Big(\bar\phi_1-\frac13\Big)^2+\frac29\in\Big[\frac29,\frac23\Big],
    \qquad
    \abs{\bar\phi_2}\le2\big(\pi_\theta(a_1\mid s_2)+\pi_\theta(a_3\mid s_2)\big)=2(1-p_2)\le2 .
\end{equation}

\begin{proof}[\textbf{Proof of part (i)}]
By \eqref{eq:experiment_regression} and \eqref{eq:experiment_ranges}, $2\Sigma_\beta(\theta)\ge2/9+8/3=26/9$ and $2\Sigma_\beta(\theta)\le2/3+8/3+4=22/3$. Hence $13/9\le\Sigma_\beta(\theta)\le11/3$.

For $b_\beta(\theta)$ we bound the term $\bar\phi_2(1/3-p_2)$ from below, using $\abs{\bar\phi_2}\le2(1-p_2)$ from \eqref{eq:experiment_ranges}. If $p_2\le1/3$, then
\[
    \bar\phi_2\Big(\frac13-p_2\Big)\ge-2(1-p_2)\Big(\frac13-p_2\Big)\ge-\frac23 ,
\]
because both factors on the right are nonnegative and decrease in $p_2$, so their product is at most its value $1/3$ at $p_2=0$. If $p_2\ge1/3$, then
\[
    \bar\phi_2\Big(\frac13-p_2\Big)\ge-2(1-p_2)\Big(p_2-\frac13\Big)\ge-\frac29 ,
\]
because the quadratic $(1-p_2)(p_2-1/3)$ is at most its value $1/9$ at $p_2=2/3$. In both cases the term is at least $-2/3$. By \eqref{eq:experiment_regression} and $\Xi\ge2/9$, $2b_\beta(\theta)\ge10/9-2/3=4/9$, so $b_\beta(\theta)\ge2/9$. The fit is the scalar $w^\beta_\theta=b_\beta(\theta)/\Sigma_\beta(\theta)$, and the two bounds give $w^\beta_\theta\ge(2/9)/(11/3)=2/33$.
\end{proof}

\begin{proof}[\textbf{Proof of part (ii)}]
By \eqref{eq:experiment_ranges}, $2-\bar\phi_2\ge2-2(1-p_2)=2p_2$. Inserting this into \eqref{eq:experiment_comparator} gives
\begin{equation}\label{eq:experiment_g_lower}
    2g_\theta\ge(1-\bar\phi_1)+2p_2\ge0,
    \qquad
    10g_\theta=5(1-\bar\phi_1)+5(2-\bar\phi_2)\ge5(1-\bar\phi_1)+10p_2\ge5(1-\bar\phi_1)+p_2=2\Gamma_\theta .
\end{equation}
Hence $g_\theta\ge0$ and $\Gamma_\theta\le5g_\theta$. The score is scalar, so $\E_{\nub}[\psi_\theta w^\beta_\theta]=g_\theta w^\beta_\theta$. Part (i) gives $w^\beta_\theta\ge2/33$, and $g_\theta\ge0$, so
\[
    \frac{165}{2}\,g_\theta w^\beta_\theta\ge\frac{165}{2}\cdot\frac{2}{33}\,g_\theta=5g_\theta\ge\Gamma_\theta .
\]
The left side of \eqref{eq:one_sided_compatibility} with $c_0=165/2$ is $\Gamma_\theta-(165/2)g_\theta w^\beta_\theta$, which is therefore nonpositive for every $\theta$.
\end{proof}

\begin{proof}[\textbf{Proof of part (iii)}]
At $s_1$ the third logit $\theta-2+\log2$ tends to $-\infty$ while the other two stay at zero, so $\bar\phi_1\to0$. At $s_2$ the first logit $-2\theta$ tends to $+\infty$ and dominates, so $\pi_\theta(a_1\mid s_2)\to1$, $p_2\to0$ and $\bar\phi_2\to-2$. Then $\Xi\to1/3$, and \eqref{eq:experiment_regression} and \eqref{eq:experiment_comparator} give
\[
    \Sigma_\beta(\theta)\to\frac12\Big(\frac13+\frac83+4\Big)=\frac72,
    \quad
    b_\beta(\theta)\to\frac12\Big(\frac53-\frac23\Big)=\frac12,
    \quad
    w^\beta_\theta\to\frac17,
    \quad
    g_\theta\to\frac52,
    \quad
    \Gamma_\theta\to\frac52 .
\]
Hence $\Gamma_\theta-g_\theta w^\beta_\theta\to5/2-5/14=15/7$. If \cref{ass:one_sided_compatibility} holds on $\R$ with $c_0=1$, then $\Gamma_\theta-g_\theta w^\beta_\theta\le\delta$ for every $\theta$, and letting $\theta\to-\infty$ gives $\delta\ge15/7$.
\end{proof}

\begin{proof}[\textbf{Proof of part (iv)}]
By part (i), each exact update satisfies $\theta_{k+1}-\theta_k=\alpha w^\beta_{\theta_k}\ge2\alpha/33$. Summing over the first $k$ updates gives $\theta_k\ge\theta_0+2\alpha k/33$, which tends to $\infty$. As $\theta\to\infty$, the third logit at $s_1$ and the third logit at $s_2$ dominate, so $\pi_\theta(a_3\mid s_1)\to1$ and $\pi_\theta(a_3\mid s_2)\to1$. By \eqref{eq:experiment_objective}, $\bar J(\theta_k)\to\frac12(5+0+1)=3$. For the on-policy coefficient, the Fisher matrix is the scalar $F(\theta)=\E_{\nu^{\pi_\theta}}[\psi_\theta^2]$. It is positive because $\psi_\theta(s_2,\cdot)$ takes three distinct values by \eqref{eq:experiment_score} and every action has positive probability. Both criteria satisfy $J=\kappa\bar J$, so \eqref{eq:compatible_direction_gradient} gives $w^\pi_\theta=\bar J'(\theta)/F(\theta)$, which vanishes wherever $\bar J'(\theta)=0$.
\end{proof}

\subsection{\texorpdfstring{Proof of \cref{prop:controlled_certificate}}{Proof of the certificate for action-dependent transitions}}
\label{app:controlled_certificate}

We use the notation of Appendix~\ref{app:experiment_certificate}, with $\bar\phi_1=\pi_\theta(a_3\mid s_1)$, $p_2=\pi_\theta(a_2\mid s_2)$, $\bar\phi_2=2(\pi_\theta(a_3\mid s_2)-\pi_\theta(a_1\mid s_2))$ and $\Xi=(2\bar\phi_1^2+(1-\bar\phi_1)^2)/3$, and in addition $q_2=\pi_\theta(a_3\mid s_2)$. The policy class is that of \cref{prop:experiment_certificate}, so the scores are still given by \eqref{eq:experiment_score}, and \eqref{eq:experiment_ranges} still holds.

Under \eqref{eq:controlled_transitions} the chain moves to $s_1$ with probability $1/2+\tau\pi_\theta(a_3\mid s)$ from state $s$, which is $1/2+\tau\bar\phi_1$ at $s_1$ and $1/2+\tau q_2$ at $s_2$. Let $d$ be the mass of $s_1$ under $d^{\pi_\theta}$. For discounted reward, $d^{\pi_\theta}_\gamma=(1-\gamma)\rho+\gamma d^{\pi_\theta}_\gamma P_{\pi_\theta}$ with $\rho$ uniform gives $d=(1-\gamma)/2+\gamma\big(d(1/2+\tau\bar\phi_1)+(1-d)(1/2+\tau q_2)\big)$. For average reward, stationarity gives the same identity with $\gamma=1$ and without the first term. In both settings,
\begin{equation}\label{eq:controlled_state_identity}
    d=\frac12+c\big(d\bar\phi_1+(1-d)q_2\big),
    \qquad\text{hence}\qquad
    d=\frac{1/2+cq_2}{1-c(\bar\phi_1-q_2)} .
\end{equation}
The denominator lies in $[9/10,11/10]$ because $c\le1/10$. The first identity and $d\bar\phi_1+(1-d)q_2\in[0,1]$ give $1/2\le d\le1/2+c$.

Let $V_i=V^{\pi_\theta}(s_i)$ and $\Delta=V_1-V_2$. Since $P_aV(s)=V_2+P(s_1\mid s,a)\Delta$, the definitions in \cref{subsec:existing_assumptions} give, for both criteria, $Q^{\pi_\theta}(s,a)=r(s,a)+\chi\tau\Delta\mathbf{1}\{a=a_3\}+k(s)$ for a number $k(s)$ that does not depend on $a$. Centering by \eqref{eq:advantage_centering} removes $k(s)$, and with $B=c\Delta$,
\begin{equation}\label{eq:controlled_advantage}
    A^{\pi_\theta}(s,a)=r(s,a)-r_{\pi_\theta}(s)+B\big(\mathbf{1}\{a=a_3\}-\pi_\theta(a_3\mid s)\big).
\end{equation}
Subtracting the Bellman equations of the two states, or the two Poisson equations for average reward, gives $\Delta=r_{\pi_\theta}(s_1)-r_{\pi_\theta}(s_2)+c(\bar\phi_1-q_2)\Delta$, where $r_{\pi_\theta}(s_1)=5\bar\phi_1$ and $r_{\pi_\theta}(s_2)=1-p_2$. Hence
\[
    B=\frac{c(5\bar\phi_1-1+p_2)}{1-c(\bar\phi_1-q_2)} .
\]
The numerator lies in $[-c,5c]$ and the denominator in $[1-c,1+c]$, so $B\in[-c/(1-c),5c/(1-c)]\subseteq[-1/9,5/9]$.

By \eqref{eq:controlled_advantage}, the advantage at $s_1$ is $(5+B)(\mathbf{1}\{a=a_3\}-\bar\phi_1)=(5+B)\psi_\theta(s_1,a)$. Averaging over the uniform action as in Appendix~\ref{app:experiment_certificate} gives $\frac13\sum_a\psi_\theta(s_1,a)A^{\pi_\theta}(s_1,a)=(5+B)\Xi$. At $s_2$ the advantage is the advantage \eqref{eq:experiment_advantage} plus $B(\mathbf{1}\{a=a_3\}-q_2)$. The first part contributes $\bar\phi_2(1/3-p_2)$ as before. For the second, \eqref{eq:experiment_score} gives
\[
    \frac13\sum_a\psi_\theta(s_2,a)\big(\mathbf{1}\{a=a_3\}-q_2\big)
    =\frac{(2+\bar\phi_2)q_2+\bar\phi_2q_2+(2-\bar\phi_2)(1-q_2)}{3}
    =\frac{2-\bar\phi_2}{3}+\bar\phi_2q_2 .
\]
The state $s_1$ has mass $d$ under $\sigma_\theta$, so
\begin{equation}\label{eq:controlled_regression}
\begin{aligned}
    \Sigma_\beta(\theta)&=d\,\Xi+(1-d)\Big(\frac83+\bar\phi_2^2\Big),\\
    b_\beta(\theta)&=d\,(5+B)\Xi+(1-d)\Big(\bar\phi_2\Big(\frac13-p_2\Big)+B\Big(\frac{2-\bar\phi_2}{3}+\bar\phi_2q_2\Big)\Big).
\end{aligned}
\end{equation}
The comparator takes $a_3$ at both states, so by \eqref{eq:controlled_state_identity} with $\bar\phi_1=q_2=1$ its mass at $s_1$ is $\bar d=1/2+c$. By \eqref{eq:experiment_score} and \eqref{eq:controlled_advantage},
\begin{equation}\label{eq:controlled_comparator}
    g_\theta=\bar d(1-\bar\phi_1)+(1-\bar d)(2-\bar\phi_2),
    \qquad
    \Gamma_\theta=\E_{\nub}[A^{\pi_\theta}]=\bar d(5+B)(1-\bar\phi_1)+(1-\bar d)\big(p_2+B(1-q_2)\big).
\end{equation}

\begin{proof}[\textbf{Proof of part (i)}]
The mean rewards under $\pi_\theta$ are $5\bar\phi_1$ at $s_1$ and $1-p_2$ at $s_2$. For discounted reward, $J_\gamma(\theta)=\kappa\sum_sd^{\pi_\theta}_\gamma(s)r_{\pi_\theta}(s)$, and for average reward $J_{\av}(\theta)=\sum_sd^{\pi_\theta}_{\av}(s)r_{\pi_\theta}(s)$. In both cases $J(\theta)/\kappa=5\bar\phi_1d+(1-p_2)(1-d)$, and \eqref{eq:controlled_state_identity} gives the formula and the range of $d$. The same identity holds for every stationary policy, so every policy puts mass at most $1/2+c$ on $s_1$. The mean rewards are at most $5$ at $s_1$ and $1$ at $s_2$, so every policy has normalized value at most $5d+(1-d)=1+4d\le3+4c$. The comparator has $d=1/2+c$ and mean rewards $5$ and $1$, so it attains $3+4c$.
\end{proof}

\begin{proof}[\textbf{Proof of part (ii)}]
Fix $\theta$. By \eqref{eq:controlled_state_identity}, $d$ is a ratio of two affine functions of $c$ with a positive denominator on $[0,1/10]$, and by part (i) $\bar J(\theta)$ is affine in $d$. Hence $\bar J(\theta)$, as a function of $c\in[0,1/10]$, is a ratio of two affine functions with a positive denominator. Such a function is monotone, so its values on $[0,1/10]$ lie between its values at $c=0$ and $c=1/10$. Evaluating part (i) numerically at these two values of $c$ and rounding outwards gives
\[
    \bar J(-4)\in[0.50482,0.50495],
    \qquad
    \bar J(-3)\in[0.50742,0.50774],
    \qquad
    \bar J(-2)\in[0.48465,0.48539]
\]
for every $c\in[0,1/10]$. Hence $\bar J(-3)>\max\{\bar J(-4),\bar J(-2)\}$. The continuous function $\bar J$ attains its maximum over $[-4,-2]$ at some point, and this point is not an endpoint. It is therefore a local maximum $\theta_{\textnormal{loc}}\in(-4,-2)$. On $[-4,-2]$, the logits \eqref{eq:experiment_logits} give $\bar\phi_1=e^\theta/(e^2+e^\theta)\le e^{-2}/(e^2+e^{-2})<0.02$. Since $d\le1$ and $1-p_2\le1$, part (i) gives $\bar J(\theta_{\textnormal{loc}})\le5\bar\phi_1+1<1.1$.
\end{proof}

\begin{proof}[\textbf{Proof of part (iii)}]
By \eqref{eq:experiment_ranges}, $\Xi\le2/3<8/3\le8/3+\bar\phi_2^2$. The first line of \eqref{eq:controlled_regression} is therefore a weighted average whose smaller term carries the weight $d$. With $d\le1/2+c\le3/5$ and $\Xi\ge2/9$,
\[
    \Sigma_\beta(\theta)\ge\frac35\cdot\frac29+\frac25\cdot\frac83=\frac{2}{15}+\frac{16}{15}=\frac65 .
\]
With $d\ge1/2$, $\Xi\le2/3$ and $\bar\phi_2^2\le4$, the larger term carries weight at most $1/2$, so $\Sigma_\beta(\theta)\le\frac12\cdot\frac23+\frac12(\frac83+4)=\frac{11}{3}$.

For $b_\beta(\theta)$ we bound the two state terms from below. At $s_1$, $B\ge-1/9$ and $\Xi\ge2/9$ give $(5+B)\Xi\ge\frac{44}{9}\cdot\frac29=\frac{88}{81}$. At $s_2$, the proof of part (i) of \cref{prop:experiment_certificate} gives $\bar\phi_2(1/3-p_2)\ge-2/3$. The factor $(2-\bar\phi_2)/3+\bar\phi_2q_2$ lies in $[0,2]$. If $\bar\phi_2\ge0$, both of its terms are nonnegative, and $q_2\le1$ and $\bar\phi_2\le2$ give the upper bound $(2-\bar\phi_2)/3+\bar\phi_2=2/3+2\bar\phi_2/3\le2$. If $\bar\phi_2<0$, then $q_2<\pi_\theta(a_1\mid s_2)$, so $q_2<1/2$ and $\bar\phi_2q_2\ge\bar\phi_2/2$, which gives the lower bound $2/3+\bar\phi_2/6\ge1/3$, and $\bar\phi_2q_2\le0$ gives the upper bound $(2+2)/3$. With $B\ge-1/9$ the $s_2$ term is therefore at least $-2/3-2/9=-8/9$. Since $88/81>-8/9$, the lower bound $d\cdot88/81+(1-d)(-8/9)$ increases with $d$, and $d\ge1/2$ gives
\[
    b_\beta(\theta)\ge\frac12\cdot\frac{88}{81}+\frac12\Big(-\frac89\Big)=\frac{8}{81} .
\]
The fit is the scalar $w^\beta_\theta=b_\beta(\theta)/\Sigma_\beta(\theta)$, and the two bounds give $w^\beta_\theta\ge(8/81)/(11/3)=8/297$.
\end{proof}

\begin{proof}[\textbf{Proof of part (iv)}]
By \eqref{eq:experiment_ranges}, $2-\bar\phi_2\ge2(1-p_2)\ge0$, and since $\bar\phi_2\le2q_2$ also $2-\bar\phi_2\ge2(1-q_2)$. Both terms of $g_\theta$ in \eqref{eq:controlled_comparator} are therefore nonnegative. We compare the two terms of $\Gamma_\theta$ with those of $g_\theta$. At $s_1$, $B\le5/9$ gives $(5+B)(1-\bar\phi_1)\le\frac{50}{9}(1-\bar\phi_1)$. At $s_2$, the bounds $p_2\le1-q_2\le(2-\bar\phi_2)/2$ give $p_2+B(1-q_2)\le\frac12(1+\frac59)(2-\bar\phi_2)\le\frac{50}{9}(2-\bar\phi_2)$ when $B\ge0$, and $p_2+B(1-q_2)\le p_2\le\frac{50}{9}(2-\bar\phi_2)$ when $B<0$. Adding the two comparisons with weights $\bar d$ and $1-\bar d$ gives $\Gamma_\theta\le\frac{50}{9}g_\theta$. Since $g_\theta\ge0$ and part (iii) gives $w^\beta_\theta\ge8/297$,
\[
    207\,g_\theta w^\beta_\theta\ge207\cdot\frac{8}{297}\,g_\theta=\frac{184}{33}\,g_\theta\ge\frac{50}{9}\,g_\theta\ge\Gamma_\theta ,
\]
where $184/33>50/9$ because $184\cdot9=1656>1650=50\cdot33$. The score is scalar, so the left side of \eqref{eq:one_sided_compatibility} with $c_0=207$ is $\Gamma_\theta-207g_\theta w^\beta_\theta\le0$.
\end{proof}

\begin{proof}[\textbf{Proof of part (v)}]
By part (iii), each exact update satisfies $\theta_{k+1}-\theta_k=\alpha w^\beta_{\theta_k}\ge8\alpha/297$, and summing gives $\theta_k\ge\theta_0+8\alpha k/297\to\infty$. As $\theta\to\infty$, the logits \eqref{eq:experiment_logits} give $\bar\phi_1\to1$, $q_2\to1$ and $p_2\to0$, so $d\to1/2+c$ by \eqref{eq:controlled_state_identity} and $\bar J(\theta_k)\to5(1/2+c)+(1/2-c)=3+4c$ by part (i). The MDP is finite, so \eqref{eq:policy_gradient_identity} holds. The Fisher scalar is positive because $\psi_\theta(s_2,\cdot)$ takes three distinct values and every action and state has positive probability, so \eqref{eq:compatible_direction_gradient} gives $w^\pi_\theta=\bar J'(\theta)/F(\theta)$, which vanishes at the stationary point $\theta_{\textnormal{loc}}$.
\end{proof}

\section{\texorpdfstring{Experimental Details for Section~\ref{sec:experiments}}{Experimental details}}
\label{app:experiments}

This appendix gives the environment, the sampling distributions, the estimators and the evaluation protocol behind \cref{sec:experiments}. It also reports the hitting times of exploratory NPG.

\subsection{Environment and Objective}
\label{app:experiment_environment}

The state space is $\{s_1,s_2\}$ and the action space is $\{a_1,a_2,a_3\}$. The initial distribution is $\rho=(1/2,1/2)$, and $P(s'\mid s,a)=1/2$ for all $s$, $a$ and $s'$. The chain therefore mixes in one step, and under every policy both the normalized discounted state visitation and the stationary state distribution equal $(1/2,1/2)$. \cref{tab:experiment_rewards} lists the rewards.

\begin{table}[htbp]
\centering
\caption{Rewards $r(s,a)$ of the experiment MDP.}
\label{tab:experiment_rewards}
\small
\begin{tabular}{lrrr}
\toprule
 & $a_1$ & $a_2$ & $a_3$ \\
\midrule
$s_1$ & 0 & 0 & 5 \\
$s_2$ & 1 & 0 & 1 \\
\bottomrule
\end{tabular}
\end{table}

The policy is $\pi_\theta(a_j\mid s)=\exp(z_j(s))/\sum_{\ell=1}^3\exp(z_\ell(s))$ with the logits \eqref{eq:experiment_logits}. With $\gamma=0.99$, the two performance measures are
\begin{equation}\label{eq:experiment_criteria}
    (1-\gamma)J_\gamma(\theta)=(1-\gamma)\E_{\rho,\pi_\theta}\Big[\sum_{t=0}^{\infty}\gamma^tr_t\Big],
    \qquad
    J_{\av}(\theta)=\lim_{T\to\infty}\frac1T\E_{\rho,\pi_\theta}\Big[\sum_{t=0}^{T-1}r_t\Big].
\end{equation}
The state at every time is uniform on $\{s_1,s_2\}$, so the expected reward at every time equals the right side of \eqref{eq:experiment_objective}, and both measures in \eqref{eq:experiment_criteria} equal $\bar J(\theta)$. The exact objective, its critical points and the exact advantages describe the construction. The learning updates use only sampled states, actions and rewards.

\subsection{Regression and Sampling Distributions}
\label{app:experiment_updates}

At each iteration both methods compute the empirical least-squares fit \eqref{eq:experimental_scalar_regression} and do not run the stochastic recursion of \cref{alg:exploratory_npg}. Standard NPG uses the behavior policy $\beta=\pi_\theta$, and exploratory NPG uses $\beta(a\mid s)=1/3$. The state--action pairs are drawn from the normalized discounted occupancy of the behavior policy for discounted reward and from its stationary distribution for average reward. In this MDP the state visitation does not depend on the policy, so the two methods differ only in how the actions are drawn. The advantage estimate and the score always belong to the target policy $\pi_\theta$. Neither method uses importance weighting, entropy regularization, momentum, Adam, gradient clipping or line search, and no factor $1-\gamma$ multiplies the advantage estimate. The update is skipped when $\sum_{i}\psi_\theta(s_i,a_i)^2=0$, which can happen once the sampled target policy is numerically deterministic. Skipping does not bound the ratio when the denominator is small but positive, as \cref{subsec:experiments_batch} explains.

\subsection{Advantage Estimators and Evaluation}
\label{app:experiment_estimators}

For discounted reward, a behavior trajectory starts at $s_0\sim\rho$ and stops at each step with probability $1-\gamma$. The state at which it stops has the normalized discounted visitation of the behavior policy, and the action is then drawn from $\beta$. For each sampled pair $(s,a)$, an independent baseline action $a'\sim\pi_\theta(\cdot\mid s)$ is drawn, and the advantage estimate is
\begin{equation}\label{eq:experiment_advantage_estimate}
    \widehat A(s,a)=\widehat G(s,a)-\widehat G(s,a'),
\end{equation}
where $\widehat G(s,a)$ is the discounted return of an independent rollout of $1000$ steps that starts at $s$, takes the action $a$ and then follows $\pi_\theta$. The learning curves estimate the normalized discounted return every $10$ updates from $100$ independent episodes truncated at $1000$ steps, and the final evaluation uses $1000$ episodes.

For average reward, the states come from eight continuing behavior chains. Each chain runs a burn-in of $10$ steps and then contributes consecutive states, and the actions are drawn from $\beta$. The advantage estimate is \eqref{eq:experiment_advantage_estimate} with $\widehat G$ the sum of $10$ undiscounted rewards, so the gain $J_{\av}(\theta)$ cancels in the difference. Performance is estimated every $10$ updates from $100$ chains, each run for $1000$ steps after the burn-in, and the final evaluation uses $1000$ chains. Evaluation draws from its own stream of random numbers and does not affect learning.

For each method and criterion, the grid has two initializations, four batch sizes and $30$ seeds. This gives $240$ runs per method and criterion, or $480$ per method over both criteria, and each run performs $500$ updates. The curves in \cref{fig:discounted_rollout_results,fig:average_rollout_results} average the Monte Carlo performance over the $30$ seeds of each configuration.

\subsection{Hitting Times of Exploratory NPG}
\label{app:experiment_hitting}

\cref{tab:experiment_hitting} reports the median number of updates after which exploratory NPG first reaches $0.95\bar J^*=2.85$. These hitting times evaluate the exact objective \eqref{eq:experiment_objective} at the logged parameters and serve only as a diagnostic. Exact objective values never enter an update or the plotted curves. Starting from $\theta_{\textnormal{loc}}$ takes $70$ to $110$ more updates than starting from $\theta_0=-1$, because the iterates start farther from the local minimum at $\theta\approx-0.541$ that they must cross.

\begin{table}[htbp]
\centering
\caption{Median number of updates for exploratory NPG to reach $0.95\bar J^*$, computed from exact objective values at the logged parameters.}
\label{tab:experiment_hitting}
\small
\begin{tabular}{llrrrr}
\toprule
Criterion & $\theta_0$ & $B=32$ & $B=128$ & $B=512$ & $B=2048$ \\
\midrule
Discounted & $-1$ & 116 & 157 & 159 & 160 \\
Discounted & $\theta_{\textnormal{loc}}$ & 224 & 242 & 257 & 259 \\
Average & $-1$ & 147 & 162 & 162 & 164 \\
Average & $\theta_{\textnormal{loc}}$ & 219 & 250 & 263 & 264 \\
\bottomrule
\end{tabular}
\end{table}

\end{document}